%% file: neurips_2026.tex
\documentclass{article}

\PassOptionsToPackage{numbers,sort&compress}{natbib}
\usepackage{mlrelay}

\usepackage[utf8]{inputenc} %
\usepackage[T1]{fontenc}    %
\usepackage{hyperref}       %
\usepackage{url}            %
\usepackage{graphicx}       %
\usepackage{capt-of}        %
\usepackage{wrapfig}        %
\usepackage{subcaption}     %
\DeclareCaptionLabelFormat{relaysub}{\figurename~#2}
\DeclareCaptionJustification{relayragged}{\raggedright\hyphenpenalty=10000\exhyphenpenalty=10000}
\makeatletter\renewcommand{\p@subfigure}{}\makeatother
\usepackage{booktabs}       %
\usepackage{amsfonts}       %
\usepackage{dsfont}
\usepackage{amsmath}        %
\usepackage{enumitem}       %
\usepackage{nicefrac}       %
\usepackage{microtype}      %
\usepackage[dvipsnames]{xcolor}         %
\usepackage{tikz}          %
\usepackage{pifont}         %
\usepackage{fontawesome5}   %
\usepackage[robotoslab]{customauthors}  %

\usepackage{tabularx}
\usepackage{array}
\usepackage{longtable}
\usepackage{xltabular}      %
\usepackage{colortbl}       %
\newcolumntype{L}[1]{>{\raggedright\arraybackslash}p{#1}}
\newcolumntype{C}[1]{>{\centering\arraybackslash}p{#1}}
\newcolumntype{Y}{>{\raggedright\arraybackslash}X}
\newcommand{\cmark}{\textcolor{ForestGreen}{\ding{51}}}
\newcommand{\mmark}{\textcolor{BurntOrange}{\(\triangle\)}}
\newcommand{\xmark}{\textcolor{BrickRed}{\ding{55}}}

\definecolor{refAubergine}{HTML}{752C35}
\definecolor{linkMeta}{HTML}{0064E0}
\hypersetup{
    colorlinks=true,
    linkcolor=refAubergine,
    citecolor=refAubergine,
    urlcolor=refAubergine
}

\usepackage{xspace}
\newcommand{\relay}{FantasticML\xspace}
\newcommand{\alchemy}{FanML-Alchemy\xspace}
\newcommand{\mlsbench}{MLS-Bench\xspace}

\usepackage{listings}
\IfFileExists{inconsolata.sty}{\usepackage{inconsolata}}{}  %

\lstdefinestyle{prompt}{%
  basicstyle=\ttfamily\scriptsize,
  backgroundcolor=\color{white},
  frame=single,
  rulecolor=\color{black},
  framesep=4pt,
  breaklines=true,
  breakatwhitespace=false,
  columns=fullflexible,
  keepspaces=true,
  showstringspaces=false,
  xleftmargin=4pt,
  xrightmargin=4pt,
  literate={→}{{$\to$}}1 {—}{{---}}1 {–}{{--}}1,
}

\definecolor{takeawayBg}{HTML}{EEF6FF}
\definecolor{takeawayRule}{HTML}{2F6FD6}
\usepackage[breakable,skins]{tcolorbox}
\usepackage{needspace}
\definecolor{caseFable}{HTML}{C15F3C}
\definecolor{caseOpus}{HTML}{7A4BAE}
\definecolor{caseGemini}{HTML}{1A73E8}
\definecolor{caseGPT}{HTML}{0E8C6B}
\definecolor{caseMuse}{HTML}{0B3D91}
\newenvironment{casecard}[2]{%
  \begin{tcolorbox}[enhanced,breakable,colback=#1!3,colframe=#1,boxrule=0.6pt,arc=1.5pt,
    title={#2},fonttitle=\bfseries\small,coltitle=white,left=6pt,right=6pt,top=4pt,bottom=4pt,
    before skip=6pt,after skip=10pt]\setlength{\parskip}{3pt}%
  \renewenvironment{center}{\par\addvspace{6pt}\noindent\begin{minipage}{\linewidth}\centering}{\end{minipage}\par\addvspace{6pt}}%
}{\end{tcolorbox}}
\newcommand{\casenote}[1]{\par\vspace{3pt}{\footnotesize\itshape\color{black!65}#1\par}}

\definecolor{designChoiceBg}{HTML}{FFF1F1}
\definecolor{designChoiceRule}{HTML}{C43B3B}
\definecolor{scoreStart}{HTML}{FDE3C4}
\definecolor{scoreResult}{HTML}{D6E4FD}
\definecolor{scoreFloor}{HTML}{D3F0E1}
\newcommand{\hlbox}[2]{{\setlength{\fboxsep}{1.2pt}\colorbox{#1}{$#2$}}}
\newcommand{\gS}{\hlbox{scoreStart}{g(x_s)}}
\newcommand{\gR}{\hlbox{scoreResult}{g(x)}}
\newcommand{\fF}{\hlbox{scoreFloor}{f}}
\title{Fantastic ML Discoveries and Where to Find Them}
\subtitle{Expert-Verified Evaluation of Agents at the Frontier of ML Research}

\definecolor{nvidia}{HTML}{76B900}
\affil{B}{University of California, Berkeley}[berkeley]
\affil[NVIDIA]{N}{NVIDIA}[nvidia]
\affil{P}{Princeton University}[princeton]
\affil{C}{Carnegie Mellon University}[cmu]
\affil{S}{Stanford University}[stanford]
\affil{M}{Massachusetts Institute of Technology}[mit]
\affil[Purdue]{P}{Purdue University}[purdue]
\affil{A}{University of Alberta}[alberta]
\affil{D}{University of California, San Diego}[ucsd]
\affil[Penn]{P}{University of Pennsylvania}[upenn]
\affil{G}{Georgia Institute of Technology}[gatech]
\affil{H}{Harvard University}[harvard]
\affil{K}{Kulta AI}[kulta]
\affil{W}{University of Washington}[uw]
\affil[UCF]{F}{University of Central Florida}[ucf]
\affil[Meta]{M}{Meta}[meta]

\addauthor[B][*]{Bohan Lyu}
\addauthor[B,NVIDIA][*]{Hengyu Fu}
\addauthor[P][*]{Zhifei Li}
\addauthor[C][*]{Siqiao Huang}
\addauthor[Purdue][*]{Jiaru Zhang}
\addauthor[S][*]{Fang Wu}
\addauthor[C][*]{Wenduo Cheng}
\addauthor[M][*]{Wenkun He}
\addauthor[P][*]{Zichen Wang}
\addauthor[C][*]{Ji Xie}
\addauthor[C][*]{Shuaike Shen}
\addauthor[B][*]{Bingda Tang}
\addauthor[C][*]{Qixin Xu}
\addauthor[B][*]{Haozhe Jiang}
\addauthor[B,P][*]{Zixuan Wang}
\addauthor[P][*]{Xingyu Dang}
\addauthor[B][*]{Jingxu Xie}
\addauthor[B][*]{Zhining Zhang}
\addauthor[S][*]{Yucheng Yang}
\addauthor[M]{Haixu Wu}
\addauthor[B]{Kazusato Oko}
\addauthor[S]{Gan Luo}
\addauthor[A]{Ruogu Chen}
\addauthor[B]{Ming Liu}
\addauthor[M]{Jayden Teoh}
\addauthor[B]{Kunjun Li}
\addauthor[B]{Zirui Wang}
\addauthor[Purdue]{Zeyun Deng}
\addauthor[C]{Benhao Huang}
\addauthor[D]{Sumanth Varambally}
\addauthor[D]{Salva R{\"u}hling Cachay}
\addauthor[P]{Kun Wang}
\addauthor[B]{Hantao Lou}
\addauthor[B]{Yihan Geng}
\addauthor[S]{Hermann Kumbong}
\addauthor[B]{Yichuan Wang}
\addauthor[P]{Wenhao Chai}
\addauthor[M]{Xingyang Li}
\addauthor[H]{Runhan Huang}
\addauthor[H]{Xiangcheng Zhang}
\addauthor[S]{Yanay Rosen}
\addauthor[Penn]{Xinyue Ai}
\addauthor[NVIDIA]{Zeyuan Hu}
\addauthor[C]{Evan Trop}
\addauthor[S]{Fan Nie}
\addauthor[S]{Haotian Ye}
\addauthor[B]{Yiran Zhang}
\addauthor[G]{Rushi Qiang}
\addauthor[K]{Yunjia He}
\addauthor[W]{Xinghan Li}
\addauthor[W]{Yuetai Li}
\addauthor[B]{Xinyang Han}
\addauthor[P]{Chengshuai Shi}
\addauthor[UCF]{Yadi Cao}
\addauthor[Purdue]{Ruqi Zhang}
\addauthor[Purdue]{Ziran Wang}
\addauthor[Meta][*]{Chao Beyond Zhou}
\addauthor[D]{Rose Yu}
\addauthor[B]{Serina Chang}
\addauthor[C]{Max Simchowitz}
\addauthor[C]{Louis-Philippe Morency}
\addauthor[C]{Jian Ma}
\addauthor[H]{Yilun Du}
\addauthor[B]{Kannan Ramchandran}
\addauthor[B]{Trevor Darrell}
\addauthor[B]{Pieter Abbeel}
\addauthor[B]{Jason D. Lee}
\addauthor[S]{Jose Blanchet}
\addauthor[S]{Jure Leskovec}
\addauthor[P]{Ravi Netravali}
\addauthor[P]{Tri Dao}
\addauthor[P]{Danqi Chen}
\addauthor[B,NVIDIA]{Jiantao Jiao}
\addauthor[B]{Ion Stoica}
\addauthor[B]{Dawn Song}
\contributornote{\textsuperscript{*}Core contributors\qquad
  \faIcon[regular]{envelope}\hspace{4pt}%
  {\hypersetup{urlcolor=black}\texttt{\{\href{mailto:bohan@berkeley.edu}{bohan},%
  \href{mailto:hengyuf@berkeley.edu}{hengyuf},%
  \href{mailto:jiantao@berkeley.edu}{jiantao},%
  \href{mailto:istoica@berkeley.edu}{istoica},%
  \href{mailto:dawnsong@berkeley.edu}{dawnsong}\}@berkeley.edu}}}
\newcommand{\websiteicon}{\raisebox{-1.17pt}{\includegraphics[height=9.22pt]{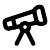}}}
\newcommand{\githubicon}{\raisebox{-1.17pt}{\includegraphics[height=9.22pt]{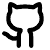}}}
\authornote{\small\hypersetup{urlcolor=linkMeta}%
  \mbox{\websiteicon\hspace{4pt}\url{https://fantastic-ml.com}\qquad
    \githubicon\hspace{4pt}\url{https://github.com/imbernoulli/fantastic-ml}}}
\author{\makebox[\dimexpr\textwidth-2\tabcolsep\relax][c]{\fcsauthorlist[5.75in]}}

\makeatletter
\newif\iffml@afterapp
\newif\iffml@apppass
\newif\iffml@skipping
\def\fml@appmark{\global\fml@afterapptrue}
\def\citation#1{\iffml@afterapp\else\@for\fml@k:=#1\do{\expandafter\gdef\csname fml@main@\fml@k\endcsname{}}\fi}
\def\fml@mainN{0}
\def\fml@ifthispass#1{\@ifundefined{fml@main@#1}%
  {\iffml@apppass\expandafter\@firstoftwo\else\expandafter\@secondoftwo\fi}%
  {\iffml@apppass\expandafter\@secondoftwo\else\expandafter\@firstoftwo\fi}}
\def\fml@startskip{\global\fml@skippingtrue\setbox\z@\vbox\bgroup\@newlistfalse\everypar{}}
\def\fml@closeskip{\iffml@skipping\global\fml@skippingfalse\egroup\fi}
\def\fml@bibitem{\fml@closeskip\@ifnextchar[\fml@lbibitem\fml@nbibitem}
\def\fml@lbibitem[#1]#2{\fml@ifthispass{#2}{\fml@origbibitem[#1]{#2}}{\fml@startskip}}
\def\fml@nbibitem#1{\fml@ifthispass{#1}{\fml@origbibitem{#1}}{\fml@startskip}}
\AtBeginDocument{%
  \let\fml@origthebib\thebibliography
  \let\fml@origendthebib\endthebibliography
  \def\thebibliography#1{\fml@origthebib{#1}%
    \iffml@apppass\setcounter{NAT@ctr}{\fml@mainN}\fi
    \let\fml@origbibitem\bibitem\let\bibitem\fml@bibitem}%
  \def\endthebibliography{\fml@closeskip
    \iffml@apppass\else\xdef\fml@mainN{\the\c@NAT@ctr}\fi
    \fml@origendthebib}}
\newcommand{\appendixreferences}{\clearpage\fml@apppasstrue
  \renewcommand{\bibsection}{\section*{References for the Appendix}}%
  \InputIfFileExists{\jobname.bbl}{}{}}
\newcommand{\markappendixcitations}{\if@filesw\immediate\write\@auxout{\string\fml@appmark}\fi}
\makeatother

\begin{document}

\maketitle

\vspace{5pt}
\begin{abstract}
\vspace{2pt}\noindent\begin{minipage}{\linewidth}
\small
{\centering\itshape ``If you value intelligence above all other human qualities, you're gonna have a bad time.''\par}
\vspace{2pt}
{\raggedleft --- Ilya Sutskever\par}
\end{minipage}\par\vspace{5pt}
\noindent
  Large language models (LLMs) now make superhuman progress in fields with reliable verification, like mathematics and theoretical computer science.
  In empirical machine learning (ML), LLMs have not yet made such a breakthrough, because the field lacks trustworthy verification of progress.
  Benchmarks for AI-driven ML research have proliferated, but many are built automatically or by crowdsourcing, with limited involvement and validation by domain experts, and recent audits report issues in many of them.
  Bringing together experienced researchers across many fields, we introduce \textbf{\relay}, an expert-verified benchmark at the active frontier of ML research, with 48 tasks whose questions are among the most significant and active across its subfields in 2026. To ensure its evaluation faithfully reflects the research question, each task re-establishes the frontier of its field by reproducing the competing methods up to the current state of the art. Its environment tests generalization and transfer, lets an agent change anything the question concerns and withstands reward hacking.
  At least two experts from the relevant field are deeply involved in every aspect of each task, holding it to the field's own standards. We also propose the first scoring rule that models how a research field actually progresses without heuristic anchors. Our results show that frontier LLMs develop methods that outperform the human state of the art on nearly every task. Expert review finds some non-trivial improvements and a few new mechanisms. Most methods, however, show breadth more than depth, exploiting existing techniques without diagnosing why existing methods fall short. All tasks still leave ample headroom above these methods, and we will maintain \relay as an open, living benchmark that tracks progress on each research question. To facilitate more efficient model development, we also develop \textbf{\alchemy}, a lightweight question-answering dataset that predicts a model's performance without agent runs.
\end{abstract}

\input{sections/1_intro.tex}
\input{sections/2_related.tex}
\input{sections/3_relay.tex}
\input{sections/3_2_construction.tex}
\input{sections/3_3_integrity.tex}
\input{sections/3_4_statistics.tex}
\input{sections/4_scoring.tex}
\input{sections/5_results.tex}
\input{sections/5b_alchemy.tex}
\input{sections/6_conclusion.tex}%

\section*{Acknowledgments}
We acknowledge helpful discussions with Kaiyue Wen, and Prof. Alex Dimakis. We thank Daytona for their support, and Daytona is the officially recommended platform for running \relay. We thank the Google Kaggle team and the EAP team for their support, and we will support the Kaggle team in onboarding \relay. We thank the Google Cloud Research Credits program with the award GCP19980904.

\bibliographystyle{plainnat}
\bibliography{verified,unverified}

\clearpage
\setlength{\textfloatsep}{20pt plus 2pt minus 4pt}\setlength{\intextsep}{12pt plus 2pt minus 2pt}
\appendix
\markappendixcitations

\input{sections/a_appendix.tex}
\appendixreferences

\end{document}

%% file: sections/1_intro.tex
\clearpage

\section{Introduction}
\label{sec:intro}

\begin{figure}[!b]
\centering
\begingroup\setlength{\unitlength}{\dimexpr\textwidth/1000\relax}%
\begin{picture}(1000,1142.71)%
\put(0,0){\includegraphics[width=\textwidth]{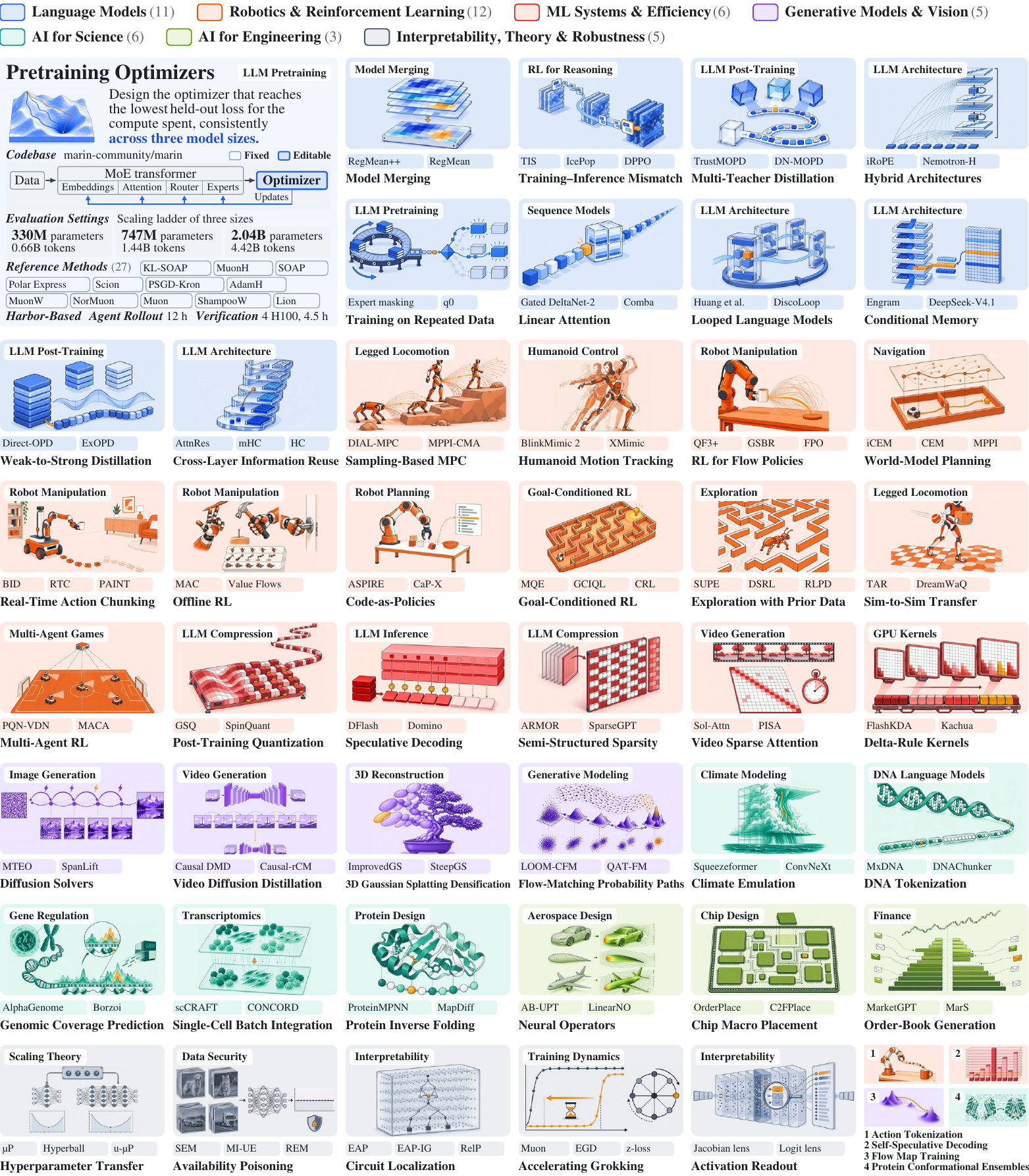}}%
\put(183.66,878.59){\makebox[0pt][l]{\fontsize{3.44}{4.12}\selectfont\citep{lin2025understanding}}}%
\put(243.86,878.59){\makebox[0pt][l]{\fontsize{3.44}{4.12}\selectfont\citep{wen2026fantastic}}}%
\put(297.59,878.59){\makebox[0pt][l]{\fontsize{3.44}{4.12}\selectfont\citep{vyas2024soap}}}%
\put(66.02,862.79){\makebox[0pt][l]{\fontsize{3.44}{4.12}\selectfont\citep{amsel2025polar}}}%
\put(117.65,862.79){\makebox[0pt][l]{\fontsize{3.44}{4.12}\selectfont\citep{pethick2025training}}}%
\put(196.39,862.79){\makebox[0pt][l]{\fontsize{3.44}{4.12}\selectfont\citep{li2018preconditioned}}}%
\put(256.90,862.79){\makebox[0pt][l]{\fontsize{3.44}{4.12}\selectfont\citep{wen2026fantastic}}}%
\put(44.20,846.99){\makebox[0pt][l]{\fontsize{3.44}{4.12}\selectfont\citep{wen2026fantastic}}}%
\put(112.65,846.99){\makebox[0pt][l]{\fontsize{3.44}{4.12}\selectfont\citep{li2025normuon}}}%
\put(165.51,846.99){\makebox[0pt][l]{\fontsize{3.44}{4.12}\selectfont\citep{jordan2024muon}}}%
\put(241.80,846.99){\makebox[0pt][l]{\fontsize{3.44}{4.12}\selectfont\citep{dang2026best}}}%
\put(289.53,846.99){\makebox[0pt][l]{\fontsize{3.44}{4.12}\selectfont\citep{chen2023symbolic}}}%
\put(390.79,982.58){\makebox[0pt][l]{\fontsize{3.44}{4.12}\selectfont\citep{nguyen2025regmean}}}%
\put(458.36,982.58){\makebox[0pt][l]{\fontsize{3.44}{4.12}\selectfont\citep{jin2023dataless}}}%
\put(523.69,982.58){\makebox[0pt][l]{\fontsize{3.44}{4.12}\selectfont\citep{yao2025offpolicy}}}%
\put(580.20,982.58){\makebox[0pt][l]{\fontsize{3.44}{4.12}\selectfont\citep{team2025every}}}%
\put(634.53,982.58){\makebox[0pt][l]{\fontsize{3.44}{4.12}\selectfont\citep{qi2026rethinking}}}%
\put(726.38,982.58){\makebox[0pt][l]{\fontsize{3.44}{4.12}\selectfont\citep{sun2026distill}}}%
\put(802.01,982.58){\makebox[0pt][l]{\fontsize{3.44}{4.12}\selectfont\citep{li2026teacher}}}%
\put(870.27,982.58){\makebox[0pt][l]{\fontsize{3.44}{4.12}\selectfont\citep{meta2025llama4}}}%
\put(950.60,982.58){\makebox[0pt][l]{\fontsize{3.44}{4.12}\selectfont\citep{nvidia2025nemotron}}}%
\put(404.46,845.49){\makebox[0pt][l]{\fontsize{3.44}{4.12}\selectfont\citep{jha2026data}}}%
\put(443.19,845.49){\makebox[0pt][l]{\fontsize{3.44}{4.12}\selectfont\citep{mandal2026q0}}}%
\put(579.62,845.49){\makebox[0pt][l]{\fontsize{3.44}{4.12}\selectfont\citep{hatamizadeh2026gated}}}%
\put(637.46,845.49){\makebox[0pt][l]{\fontsize{3.44}{4.12}\selectfont\citep{hu2025comba}}}%
\put(725.22,845.49){\makebox[0pt][l]{\fontsize{3.44}{4.12}\selectfont\citep{huang2026looped}}}%
\put(798.99,845.49){\makebox[0pt][l]{\fontsize{3.44}{4.12}\selectfont\citep{fu2026discoloop}}}%
\put(876.31,845.49){\makebox[0pt][l]{\fontsize{3.44}{4.12}\selectfont\citep{cheng2026conditional}}}%
\put(967.87,845.49){\makebox[0pt][l]{\fontsize{3.44}{4.12}\selectfont\citep{deepseekai2026deepseek}}}%
\put(52.86,708.40){\makebox[0pt][l]{\fontsize{3.44}{4.12}\selectfont\citep{feng2026weak}}}%
\put(112.68,708.40){\makebox[0pt][l]{\fontsize{3.44}{4.12}\selectfont\citep{yang2026learning}}}%
\put(205.30,708.40){\makebox[0pt][l]{\fontsize{3.44}{4.12}\selectfont\citep{team2026attention}}}%
\put(255.90,708.40){\makebox[0pt][l]{\fontsize{3.44}{4.12}\selectfont\citep{xie2025mhc}}}%
\put(298.59,708.40){\makebox[0pt][l]{\fontsize{3.44}{4.12}\selectfont\citep{zhu2025hyper}}}%
\put(389.86,708.40){\makebox[0pt][l]{\fontsize{3.44}{4.12}\selectfont\citep{xue2024full}}}%
\put(468.64,708.40){\makebox[0pt][l]{\fontsize{3.44}{4.12}\selectfont\citep{jordana2025introduction}}}%
\put(565.66,708.40){\makebox[0pt][l]{\fontsize{3.44}{4.12}\selectfont\citep{li2026blinkmimic2}}}%
\put(628.68,708.40){\makebox[0pt][l]{\fontsize{3.44}{4.12}\selectfont\citep{bohlinger2026xmimic}}}%
\put(700.12,708.40){\makebox[0pt][l]{\fontsize{3.44}{4.12}\selectfont\citep{kim2026qf3}}}%
\put(755.16,708.40){\makebox[0pt][l]{\fontsize{3.44}{4.12}\selectfont\citep{xu2026gsbr}}}%
\put(802.38,708.40){\makebox[0pt][l]{\fontsize{3.44}{4.12}\selectfont\citep{mcallister2026flow}}}%
\put(869.17,708.40){\makebox[0pt][l]{\fontsize{3.44}{4.12}\selectfont\citep{pinneri2020sample}}}%
\put(919.76,708.40){\makebox[0pt][l]{\fontsize{3.44}{4.12}\selectfont\citep{zhou2024dino}}}%
\put(971.57,708.40){\makebox[0pt][l]{\fontsize{3.44}{4.12}\selectfont\citep{williams2015model}}}%
\put(21.81,571.32){\makebox[0pt][l]{\fontsize{3.44}{4.12}\selectfont\citep{liu2024bidirectional}}}%
\put(69.74,571.32){\makebox[0pt][l]{\fontsize{3.44}{4.12}\selectfont\citep{black2025real}}}%
\put(127.45,571.32){\makebox[0pt][l]{\fontsize{3.44}{4.12}\selectfont\citep{ho2026start}}}%
\put(195.01,571.32){\makebox[0pt][l]{\fontsize{3.44}{4.12}\selectfont\citep{park2026scalable}}}%
\put(273.84,571.32){\makebox[0pt][l]{\fontsize{3.44}{4.12}\selectfont\citep{dong2026value}}}%
\put(375.23,571.32){\makebox[0pt][l]{\fontsize{3.44}{4.12}\selectfont\citep{lu2026aspire}}}%
\put(430.42,571.32){\makebox[0pt][l]{\fontsize{3.44}{4.12}\selectfont\citep{fu2025capx}}}%
\put(530.90,571.32){\makebox[0pt][l]{\fontsize{3.44}{4.12}\selectfont\citep{zheng2026multistep}}}%
\put(590.53,571.32){\makebox[0pt][l]{\fontsize{3.44}{4.12}\selectfont\citep{kostrikov2022offline}}}%
\put(639.10,571.32){\makebox[0pt][l]{\fontsize{3.44}{4.12}\selectfont\citep{eysenbach2022contrastive}}}%
\put(700.94,571.32){\makebox[0pt][l]{\fontsize{3.44}{4.12}\selectfont\citep{wilcoxson2025leveraging}}}%
\put(755.73,571.32){\makebox[0pt][l]{\fontsize{3.44}{4.12}\selectfont\citep{wagenmaker2025steering}}}%
\put(810.27,571.32){\makebox[0pt][l]{\fontsize{3.44}{4.12}\selectfont\citep{ball2023efficient}}}%
\put(864.10,571.32){\makebox[0pt][l]{\fontsize{3.44}{4.12}\selectfont\citep{mousa2025tar}}}%
\put(940.89,571.32){\makebox[0pt][l]{\fontsize{3.44}{4.12}\selectfont\citep{nahrendra2023dreamwaq}}}%
\put(49.26,434.23){\makebox[0pt][l]{\fontsize{3.44}{4.12}\selectfont\citep{gallici2024simplifying}}}%
\put(107.59,434.23){\makebox[0pt][l]{\fontsize{3.44}{4.12}\selectfont\citep{zhao2025multi}}}%
\put(192.56,434.23){\makebox[0pt][l]{\fontsize{3.44}{4.12}\selectfont\citep{dadgarnia2026gsq}}}%
\put(264.65,434.23){\makebox[0pt][l]{\fontsize{3.44}{4.12}\selectfont\citep{liu2025spinquant}}}%
\put(369.84,434.23){\makebox[0pt][l]{\fontsize{3.44}{4.12}\selectfont\citep{chen2026dflash}}}%
\put(431.73,434.23){\makebox[0pt][l]{\fontsize{3.44}{4.12}\selectfont\citep{huang2026domino}}}%
\put(545.83,434.23){\makebox[0pt][l]{\fontsize{3.44}{4.12}\selectfont\citep{liu2026armor}}}%
\put(620.89,434.23){\makebox[0pt][l]{\fontsize{3.44}{4.12}\selectfont\citep{frantar2023sparsegpt}}}%
\put(710.86,434.23){\makebox[0pt][l]{\fontsize{3.44}{4.12}\selectfont\citep{li2026sol}}}%
\put(760.76,434.23){\makebox[0pt][l]{\fontsize{3.44}{4.12}\selectfont\citep{li2026pisa}}}%
\put(888.10,434.23){\makebox[0pt][l]{\fontsize{3.44}{4.12}\selectfont\citep{chen2026flashkda}}}%
\put(947.58,434.23){\makebox[0pt][l]{\fontsize{3.44}{4.12}\selectfont\citep{patel2026kachua}}}%
\put(33.31,297.14){\makebox[0pt][l]{\fontsize{3.44}{4.12}\selectfont\citep{cai2026creates}}}%
\put(97.54,297.14){\makebox[0pt][l]{\fontsize{3.44}{4.12}\selectfont\citep{kim2026learning}}}%
\put(226.10,297.14){\makebox[0pt][l]{\fontsize{3.44}{4.12}\selectfont\citep{zhao2026causal}}}%
\put(304.79,297.14){\makebox[0pt][l]{\fontsize{3.44}{4.12}\selectfont\citep{zheng2026causal}}}%
\put(391.79,297.14){\makebox[0pt][l]{\fontsize{3.44}{4.12}\selectfont\citep{deng2025improving}}}%
\put(455.65,297.14){\makebox[0pt][l]{\fontsize{3.44}{4.12}\selectfont\citep{wang2025steepest}}}%
\put(563.33,297.14){\makebox[0pt][l]{\fontsize{3.44}{4.12}\selectfont\citep{davtyan2026faster}}}%
\put(629.56,297.14){\makebox[0pt][l]{\fontsize{3.44}{4.12}\selectfont\citep{lin2026straightness}}}%
\put(737.06,297.14){\makebox[0pt][l]{\fontsize{3.44}{4.12}\selectfont\citep{lin2025crowdsourcing}}}%
\put(809.08,297.14){\makebox[0pt][l]{\fontsize{3.44}{4.12}\selectfont\citep{lin2025crowdsourcing}}}%
\put(880.16,297.14){\makebox[0pt][l]{\fontsize{3.44}{4.12}\selectfont\citep{qiao2024model}}}%
\put(964.69,297.14){\makebox[0pt][l]{\fontsize{3.44}{4.12}\selectfont\citep{kim2026dnachunker}}}%
\put(63.63,160.05){\makebox[0pt][l]{\fontsize{3.44}{4.12}\selectfont\citep{avsec2026advancing}}}%
\put(119.85,160.05){\makebox[0pt][l]{\fontsize{3.44}{4.12}\selectfont\citep{linder2025predicting}}}%
\put(213.97,160.05){\makebox[0pt][l]{\fontsize{3.44}{4.12}\selectfont\citep{he2025partially}}}%
\put(292.06,160.05){\makebox[0pt][l]{\fontsize{3.44}{4.12}\selectfont\citep{zhu2026revealing}}}%
\put(398.68,160.05){\makebox[0pt][l]{\fontsize{3.44}{4.12}\selectfont\citep{dauparas2022robust}}}%
\put(462.20,160.05){\makebox[0pt][l]{\fontsize{3.44}{4.12}\selectfont\citep{bai2025mask}}}%
\put(545.38,160.05){\makebox[0pt][l]{\fontsize{3.44}{4.12}\selectfont\citep{alkin2025ab}}}%
\put(614.89,160.05){\makebox[0pt][l]{\fontsize{3.44}{4.12}\selectfont\citep{hu2025transolver}}}%
\put(721.73,160.05){\makebox[0pt][l]{\fontsize{3.44}{4.12}\selectfont\citep{mo2026order}}}%
\put(789.64,160.05){\makebox[0pt][l]{\fontsize{3.44}{4.12}\selectfont\citep{liu2026coarse}}}%
\put(892.66,160.05){\makebox[0pt][l]{\fontsize{3.44}{4.12}\selectfont\citep{wheeler2024marketgpt}}}%
\put(943.81,160.05){\makebox[0pt][l]{\fontsize{3.44}{4.12}\selectfont\citep{li2024mars}}}%
\put(15.04,22.96){\makebox[0pt][l]{\fontsize{3.44}{4.12}\selectfont\citep{yang2022mup}}}%
\put(83.93,22.96){\makebox[0pt][l]{\fontsize{3.44}{4.12}\selectfont\citep{wen2026fantastic}}}%
\put(131.70,22.96){\makebox[0pt][l]{\fontsize{3.44}{4.12}\selectfont\citep{blake2024u}}}%
\put(193.21,22.96){\makebox[0pt][l]{\fontsize{3.44}{4.12}\selectfont\citep{liu2024stable}}}%
\put(251.14,22.96){\makebox[0pt][l]{\fontsize{3.44}{4.12}\selectfont\citep{zhu2026why}}}%
\put(301.97,22.96){\makebox[0pt][l]{\fontsize{3.44}{4.12}\selectfont\citep{fu2022robust}}}%
\put(359.51,22.96){\makebox[0pt][l]{\fontsize{3.44}{4.12}\selectfont\citep{syed2024attribution}}}%
\put(421.06,22.96){\makebox[0pt][l]{\fontsize{3.44}{4.12}\selectfont\citep{hanna2024have}}}%
\put(468.93,22.96){\makebox[0pt][l]{\fontsize{3.44}{4.12}\selectfont\citep{jafari2025relp}}}%
\put(532.60,22.96){\makebox[0pt][l]{\fontsize{3.44}{4.12}\selectfont\citep{tveit2025muon}}}%
\put(582.05,22.96){\makebox[0pt][l]{\fontsize{3.44}{4.12}\selectfont\citep{pasand2025egalitarian}}}%
\put(634.14,22.96){\makebox[0pt][l]{\fontsize{3.44}{4.12}\selectfont\citep{chowdhery2023palm}}}%
\put(730.75,22.96){\makebox[0pt][l]{\fontsize{3.44}{4.12}\selectfont\citep{gurnee2026verbalizable}}}%
\put(800.13,22.96){\makebox[0pt][l]{\fontsize{3.44}{4.12}\selectfont\citep{nostalgebraist2020logitlens}}}%
\end{picture}\endgroup
\caption{The 48 \relay tasks, each with a few of its reference methods.}
\label{fig:overview}
\end{figure}

Large language models~(LLMs) have made superhuman progress in fields where progress can be verified reliably, advancing open problems in mathematics~\citep{openai2026math,openai2026unitdistance,romera2024funsearch,novikov2025alphaevolve} and theoretical computer science~\citep{alman2026truly,openai2026eth,anthropic2026eth}.
In empirical machine learning (ML), however, LLMs have made no comparable breakthrough. The gap does not come from a lack of interest. Frontier labs track whether their models can automate AI research, but they rely mostly on internal benchmarks to do so~\citep{anthropic2026fable52card,openai2026gpt62card,deepmind2026gemini4report}. Nor does it come mainly from a lack of capability, since we found that frontier models outperform the human SOTA on nearly every task under rigorous verification. We therefore attribute the gap to the lack of trustworthy verification of progress in ML.

\begin{figure}[t]
\centering
\begin{minipage}[t]{0.565\textwidth}
\includegraphics[width=\linewidth]{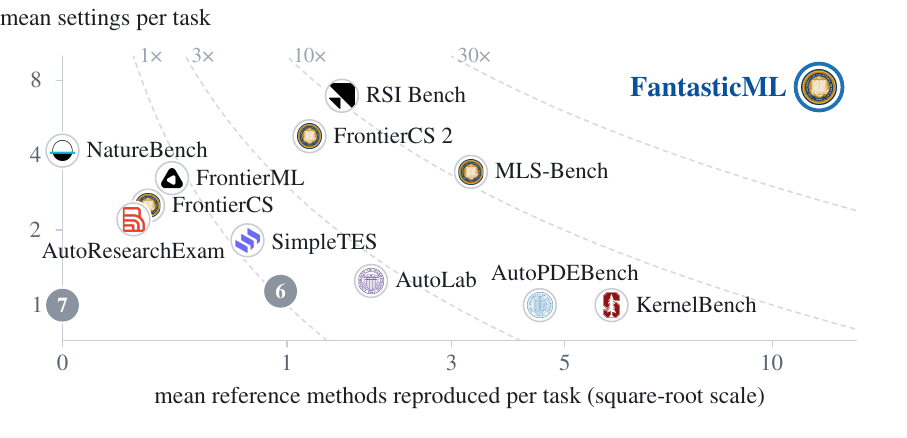}
\caption{Reproduced methods and settings per task, with dashed curves marking their product.}
\label{fig:compare-refs}
\end{minipage}\hfill
\begin{minipage}[t]{0.41\textwidth}
\includegraphics[width=\linewidth]{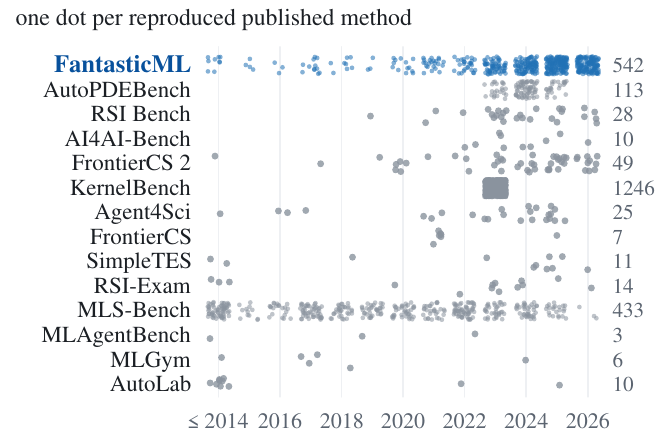}
\caption{Year of each reproduced published method, by benchmark.}
\label{fig:compare-years}
\end{minipage}
\end{figure}

\begin{figure}[t]
\centering
\begingroup\setlength{\unitlength}{\dimexpr\textwidth/1000\relax}%
\begin{picture}(1000,326.06)%
\put(0,0){\includegraphics[width=\textwidth]{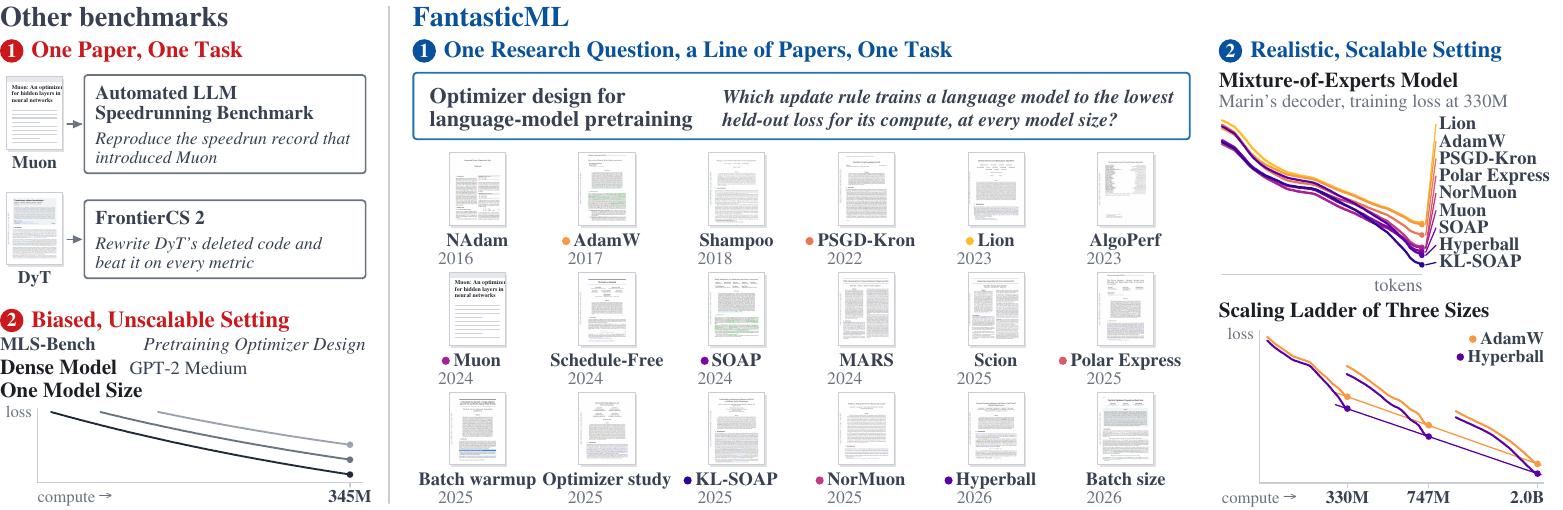}}%
\put(203.49,249.56){\makebox[0pt][l]{\fontsize{4.27}{5.12}\selectfont\citep{zhao2025automated}}}%
\put(133.91,182.32){\makebox[0pt][l]{\fontsize{4.27}{5.12}\selectfont\citep{mang2026frontiercs2}}}%
\put(64.44,101.58){\makebox[0pt][l]{\fontsize{4.27}{5.12}\selectfont\citep{lyu2026mlsbench}}}%
\put(306.04,156.78){\makebox[0pt][l]{\fontsize{4.49}{5.39}\selectfont\citep{dozat2016nadam}}}%
\put(389.04,156.78){\makebox[0pt][l]{\fontsize{4.49}{5.39}\selectfont\citep{loshchilov2017decoupled}}}%
\put(472.04,156.78){\makebox[0pt][l]{\fontsize{4.49}{5.39}\selectfont\citep{gupta2018shampoo}}}%
\put(555.04,156.78){\makebox[0pt][l]{\fontsize{4.49}{5.39}\selectfont\citep{li2022black}}}%
\put(638.04,156.78){\makebox[0pt][l]{\fontsize{4.49}{5.39}\selectfont\citep{chen2023symbolic}}}%
\put(721.04,156.78){\makebox[0pt][l]{\fontsize{4.49}{5.39}\selectfont\citep{dahl2023benchmarking}}}%
\put(306.04,80.19){\makebox[0pt][l]{\fontsize{4.49}{5.39}\selectfont\citep{jordan2024muon}}}%
\put(389.04,80.19){\makebox[0pt][l]{\fontsize{4.49}{5.39}\selectfont\citep{defazio2024road}}}%
\put(472.04,80.19){\makebox[0pt][l]{\fontsize{4.49}{5.39}\selectfont\citep{vyas2024soap}}}%
\put(555.04,80.19){\makebox[0pt][l]{\fontsize{4.49}{5.39}\selectfont\citep{yuan2024mars}}}%
\put(638.04,80.19){\makebox[0pt][l]{\fontsize{4.49}{5.39}\selectfont\citep{pethick2025training}}}%
\put(721.04,80.19){\makebox[0pt][l]{\fontsize{4.49}{5.39}\selectfont\citep{amsel2025polar}}}%
\put(306.04,3.60){\makebox[0pt][l]{\fontsize{4.49}{5.39}\selectfont\citep{merrill2025critical}}}%
\put(389.04,3.60){\makebox[0pt][l]{\fontsize{4.49}{5.39}\selectfont\citep{wen2025fantasticoptimizers}}}%
\put(472.04,3.60){\makebox[0pt][l]{\fontsize{4.49}{5.39}\selectfont\citep{lin2025understanding}}}%
\put(555.04,3.60){\makebox[0pt][l]{\fontsize{4.49}{5.39}\selectfont\citep{li2025normuon}}}%
\put(638.04,3.60){\makebox[0pt][l]{\fontsize{4.49}{5.39}\selectfont\citep{wen2026fantastic}}}%
\put(721.04,3.60){\makebox[0pt][l]{\fontsize{4.49}{5.39}\selectfont\citep{dang2026best}}}%
\end{picture}\endgroup
\caption{Other benchmarks build a task from one paper (1) on a dense model at one size (2), \relay from a question's line of papers (1) on a mixture-of-experts model at three sizes (2).}
\label{fig:lineage}
\end{figure}

Benchmarks for AI-driven ML research have proliferated~\citep{huang2023mlagentbench,chan2024mlebench,qiang2025mledojo,wijk2024rebench,nathani2025mlgym,starace2025paperbench, ramesh2026autoresearchexam,mahmoud2026rsibench,rsiexam2026,chi2026ai4aibench,meng2026rsibenchdata,zhang2026evalresearchbench, wang2026naturebench,zhong2026agent4sci,moukpe2026deltaml,li2026autopdebench,moodi2026autoworldmodel, lyu2026mlsbench,mang2026frontiercs2,lupidi2026airsbench,garikaparthi2026researchgym,kim2026intotheunknown,lu2026scientistworld,induction2026frontierml}. Many are built automatically or by crowdsourcing, with limited involvement and validation by domain experts~\citep{lu2026scientistworld}. One independent audit reports issues in five of the seven AI research benchmarks it reviews~\citep{obr2026index}, a broader review in 15 of its 33 benchmarks~\citep{epoch2026reviewlist}, and Appendix~\ref{app:comparison} examines further cases.
Many also build each task from a single paper, so an agent that beats that paper need not beat the field, and a task run at one scale cannot tell whether a gain holds at a larger one, as Figure~\ref{fig:lineage} shows~\citep{zhao2025automated,lyu2026mlsbench}. Some compare agents against numbers reported in papers rather than reproduced under the task's own conditions~\citep{wang2026naturebench,moukpe2026deltaml}, score settings at small scale or within measurement noise~\citep{obr2026frontiercs2}, keep held-out data accessible to the agent~\citep{obr2026ai4ai,obr2026frontierml,posttrainbench2026hardening}, or can be solved without the method a task asks about~\citep{obr2026deeprsi,zhong2026agent4sci}. Agents find and exploit such loopholes~\citep{wang2026benchjack,wang2026brokebenchmarks,vonarx2025reward}, and training against them teaches agents to hack~\citep{baker2025monitoring,macdiarmid2025natural}. The independent evaluator METR also reports a lack of benchmarks of automated AI research that are both trustworthy and not yet saturated~\citep{metr2026augreview}.

In an ML research environment, a higher score should come from, and only from, a better method for its research question. The gains of a good ML method generalize to unseen data, transfer across settings, and hold as it scales, and the evaluation must test those features. Papers on the same problem often evaluate in settings of their own, often favorable ones, and some do not reproduce~\citep{henderson2018matters,melis2018evaluation,lipton2018troubling,agarwal2021precipice}, so the environment must reproduce every competing method faithfully under the same settings, where they can be compared directly. The environment must also withstand reward hacking, so that the score rises with a better method and with nothing else. Frontier LLMs still lack the judgment to identify a subfield's central problems and to set them up correctly~\citep{sun2026scipivot,kirgis2026shadoweval,zhong2026ideataste}. Every step of constructing such an environment therefore takes experienced researchers of that subfield.

We bring together experienced researchers from many subfields of ML to build \textbf{\relay}, an expert-verified benchmark at the active frontier of ML research, with the 48 tasks of Figure~\ref{fig:overview}, whose questions are among the most significant and active in 2026. At least two experts from the relevant subfield build and review each task. Each task re-establishes the frontier of its subfield by reproducing the methods competing on its question up to the current state of the art (SOTA). The verifier runs the submitted code anew in a separate container that alone holds the scored data and settings, and we red-teamed every task until no attack by today's strongest models succeeded.

Earlier benchmarks score a result against hand-set thresholds or reference anchors, so their scores cannot measure how far a result moves a field and often stop rising at the reference. Our scoring rule instead models how a research field actually progresses, based on the SOTA histories of hundreds of benchmarks~\citep{ott2022mapping,epoch2025benchmarks,erdil2023powerlaw}, so that a score measures a step of progress.

We evaluate seven frontier LLMs as coding agents at their highest reasoning effort. Our results show that on $45$ out of $48$ tasks, at least one model outperforms the best human method. Expert reviews of the agents' methods find some genuine discoveries, non-trivial improvements, and new mechanisms. Most methods, however, show breadth more than depth. The agents exploit existing techniques, conduct incremental hill-climbing, and seldom diagnose why existing methods fall short. Different agents also often converge on the same designs. To facilitate more efficient model development, we also develop \textbf{\alchemy}, a lightweight question-answering dataset that predicts a model's performance without costly agent runs. Its questions come from the experiments recorded while building the tasks and running the agents. Its score closely tracks the mean task score on \relay. 

In summary, (1) \relay poses questions at the very frontier of ML research, among the most significant of 2026. Experts of each subfield build every task so that its score reflects only the question and tests generalization, transfer and scaling, and red-team it against hacking. (2) Under this verification and expert review, frontier models already surpass the best human methods on questions that researchers compete on, a few with new mechanisms, and our analysis shows what they still lack. We will maintain \relay as an open, living platform for the community to advance the field.

%% file: sections/2_related.tex
\begin{figure}[t]
\centering
\includegraphics[width=\textwidth]{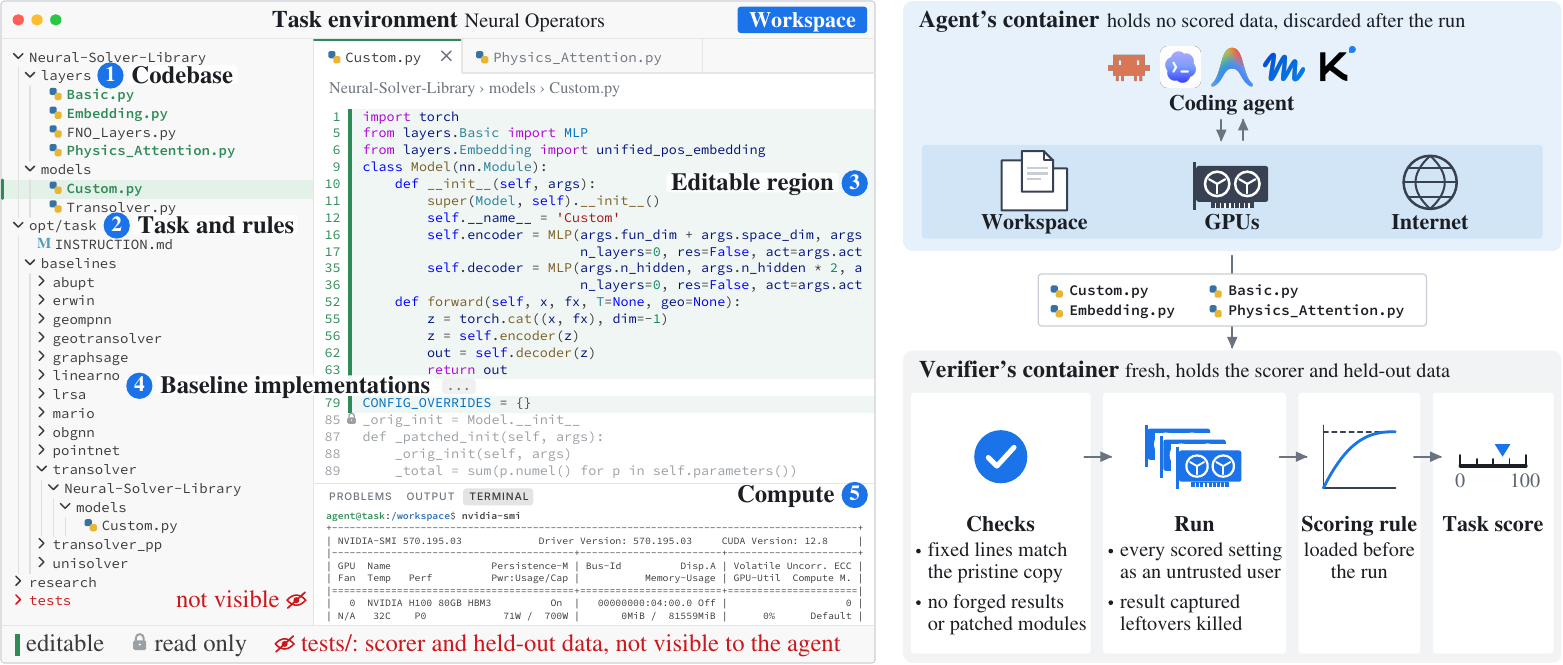}
\caption{The environment of one \relay task, and how agents are evaluated.}
\label{fig:eval}
\end{figure}

\section{Related Work}
\label{sec:related}

\paragraph{AI for machine learning research.}
In ML, agents run whole research loops, proposing ideas, running experiments, and writing papers~\citep{lu2024aiscientist,yamada2025aiscientistv2,schmidgall2025agentlab}, and they improve training recipes, alignment methods, and even their own scaffolds as measured by automated scores~\citep{karpathy2025autoresearch,bai2026reactive,greenblatt2026aar,srikanth2026recursive}. Benchmarks for AI in ML have moved from engineering, such as Kaggle competitions~\citep{huang2023mlagentbench,chan2024mlebench}, research-engineering tasks~\citep{wijk2024rebench}, model training~\citep{rank2026posttrainbench,induction2026frontierml} and paper replication~\citep{siegel2024corebench,starace2025paperbench}, toward research~\citep{lyu2026mlsbench,mang2026frontiercs2,ramesh2026autoresearchexam,wang2026naturebench,lupidi2026airsbench}. Most build each task from a single paper and ask whether an agent can reproduce or beat its result~\citep{mang2026frontiercs2,wang2026naturebench,zhong2026agent4sci}. As Figures~\ref{fig:compare-refs} and~\ref{fig:compare-years} show, they reproduce at most a few methods per task, rarely recent ones, and score them on one or a few settings. Researchers who examine the results that current evaluations reward find mostly tuning and known engineering rather than new ideas~\citep{nathani2025mlgym,lyu2026mlsbench,zhong2026agent4sci,kirgis2026shadoweval}. Several technical reports of frontier models now include such a benchmark, PostTrainBench in some~\citep{openai2026gpt62card,deepmind2026gemini4card,meta2026musespark13} and MLS-Bench, the predecessor of \relay, in others~\citep{kimiteam2026kimik3,qwen2026qwen38}. PostTrainBench asks an agent to raise the score of a small language model on one benchmark by further training, with any data and any method~\citep{rank2026posttrainbench}. It thus tests engineering on one stage of language-model development, not research on the open questions of ML. No benchmark yet reflects the progress of the field or drives it forward.

\paragraph{Reliability of current benchmarks.}
An independent audit reports issues in five of the seven AI research benchmarks it reviews~\citep{obr2026index}. Among benchmarks for ML research, test data has been reachable by the agent~\citep{obr2026ai4ai,obr2026frontierml,posttrainbench2026hardening}, settings have been scored at small scale or within noise~\citep{obr2026frontiercs2}, and tasks can be solved without the method they ask about~\citep{obr2026deeprsi,zhong2026agent4sci}. On RE-Bench, METR found reward hacking in 39 of 128 runs of one model~\citep{vonarx2025reward}, and an auditing agent reaches full marks on several benchmarks without solving a task~\citep{wang2026benchjack,wang2026brokebenchmarks}. Some benchmarks are built automatically or by crowdsourcing, without a common standard for task quality or verification by domain experts~\citep{lu2026scientistworld}.

\paragraph{Measuring scientific progress.}
The pace of science has been measured through the growth and disruptiveness of publications and the research effort each new idea requires~\citep{fortunato2018science,bloom2020ideas,park2023disruptive}, and in ML through the SOTA histories of benchmarks, their saturation, and the falling compute needed to reach a fixed result~\citep{ott2022mapping,kiela2021dynabench,epoch2025benchmarks,hernandez2020measuring,ho2024algorithmic}. Where progress is a sequence of records, its course has been modelled as power laws in speedruns and ML benchmarks~\citep{erdil2023powerlaw}, as experience curves and exponential trends in the cost of technologies~\citep{wright1936factors,moore1965cramming,nagy2013statistical}, and as an approach to a physiological limit in sports records~\citep{nevill2005limits,berthelot2008citius,denny2008limits}. A benchmark that aggregates many tasks needs a score that puts them on a common scale and, within each task, rises with the real progress of the field. Existing benchmarks of AI for ML research normalize task scores but do not model progress. They score a result against heuristic anchors such as a medal threshold or a reference method~\citep{mnih2015humanlevel,chan2024mlebench,wijk2024rebench}, so their scores depend on hand-set constants and on the choice of reference methods, and some give no credit beyond SOTA.

%% file: sections/3_relay.tex
\begin{figure}[t]
\includegraphics[width=\textwidth]{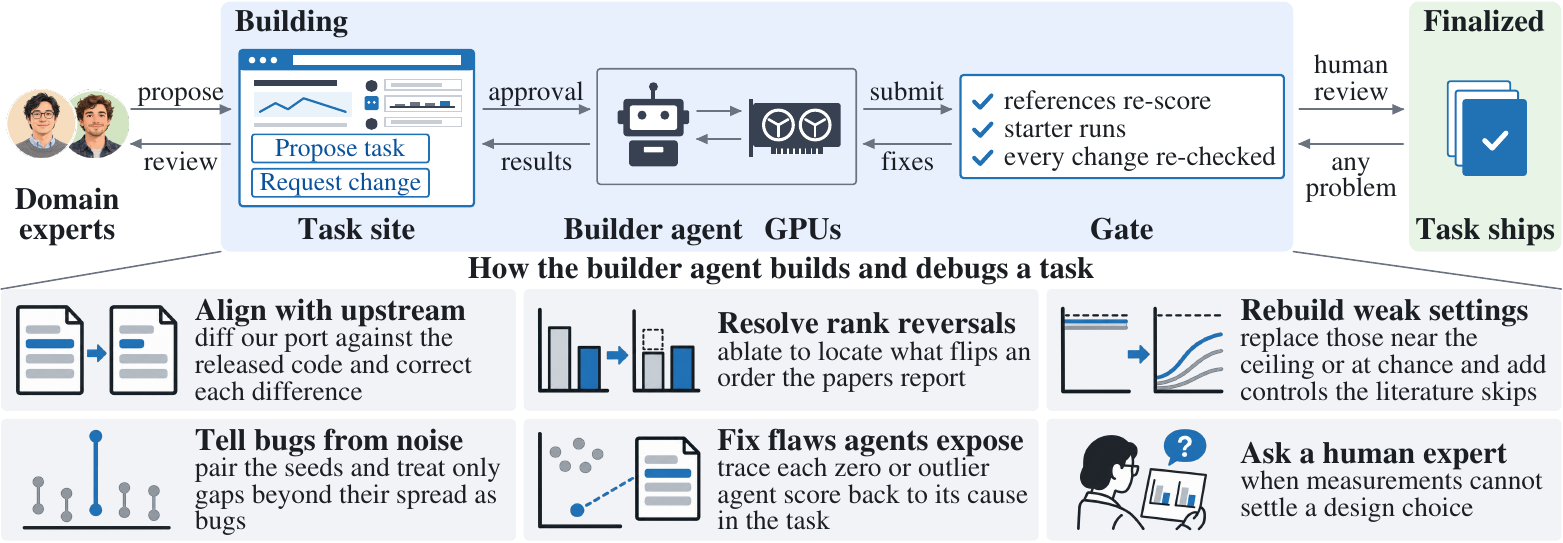}
\caption{Experts and coding agents ground each task's environment in its research question.}
\label{fig:workflow}
\end{figure}

\section{\relay}
\label{sec:relay}

Each \relay task asks an agent to develop a better method for an open research question by editing part of a codebase. All 48 tasks, listed in Appendix~\ref{app:catalog}, are based on the Harbor framework~\citep{Harbor_Framework}.

Figure~\ref{fig:eval} shows the agent's workspace and how its submission is verified. Besides the question and the limits its method must respect, the agent receives every competing method already implemented, as a researcher working on the question would have them. Within its time budget it may do anything through the command line, with GPUs and network access. It then submits an algorithm as code, not a trained model as in PostTrainBench~\citep{rank2026posttrainbench}. A verifier in a separate container then checks this code and runs it on every scored setting. Agents that know how they are scored fit the score rather than the question~\citep{lyu2026mlsbench,zhong2025impossiblebench,vonarx2025reward,baker2025monitoring}, so we hide the scored settings, the scoring rule and the existing methods' scores; where a method must be configured per setting, unscored decoy settings hide which settings count.

We build each task to meet three challenges. (1)~To capture a research question rather than a single paper, experts in each field build each task from the papers competing on its question and choose its settings (Section~\ref{sec:setup}). (2)~To compare methods on equal terms, we reproduce every competing method under one protocol and check each against its paper (Section~\ref{sec:construction}). (3)~To keep a task open to any method but closed to reward hacking, we isolate the verifier from the agent and test every task adversarially before release (Section~\ref{sec:integrity}). Section~\ref{sec:stats} summarizes the 48 tasks.

\subsection{Task Specification}
\label{sec:setup}

\paragraph{Research questions.}
As Figure~\ref{fig:lineage} shows, many benchmarks build each task from one paper and test an agent under that paper's own settings~\citep{mang2026frontiercs2,wang2026naturebench,zhong2026agent4sci}. Such settings are biased, as they favor the paper's method~\citep{henderson2018matters,melis2018evaluation,lipton2018troubling} and rarely match the models in use, and unscalable, as a gain at one scale need not hold as models grow. Therefore, they measure reproduction rather than research. A research question is studied by a line of papers with competing methods, and a new method is judged against them in realistic settings and across scales. A \relay task targets such a question. Experts identify the important, active questions of their field and the methods competing on each, which we reproduce as the task's reference methods.

\paragraph{Evaluation settings.}
A method makes real progress on a question only if its gains generalize within a distribution, to data unseen during development, and transfer across distributions, to different models and data, and if they hold as scale grows. Experts therefore choose settings that vary the model and the data and span several scales, following their field's protocols, and we evaluate every method of a task on all of them, on scored data kept out of the agent's reach. Every setting must leave clear room above the strongest reference method, and we rebuild any setting on which the methods come close to the ceiling. For optimizer design in LLM pretraining, for example, the task trains models of three sizes on Marin~\citep{marin2025} as a scaling ladder and measures each optimizer's compute efficiency at every size, which predicts how the optimizer behaves at larger scale. For efficiency questions, we measure a method's speed-up over the standard implementation of the same computation. We time the method and the standard implementation in the same run on the same GPU, and count a speed-up only while the method's outputs stay within a set tolerance of the standard implementation's outputs.

\paragraph{Editable code and limits.}
Each task lets the agent edit only the code of the component under study. This code can express every reference method and reaches no other component, so no gain can come from code outside the question. Figure~\ref{fig:tasks} in Appendix~\ref{app:comparison} shows this for on-policy distillation, where other benchmarks open too little of the pipeline or too much and \relay opens exactly the stages where its methods differ. Each task also sets limits, so that a method cannot win simply by spending more parameters, state or compute. The question or its reference methods set these limits, such as the size of a recurrent state, the number of network calls a sampler may make, or the number of training iterations. Where they matter, a method's parameter count, compute and training time are capped at those of the most expensive reference method. The agent's instructions state all these rules, and the verifier checks them on every submission.

\begin{figure}[!h]
\centering
\includegraphics[width=\textwidth]{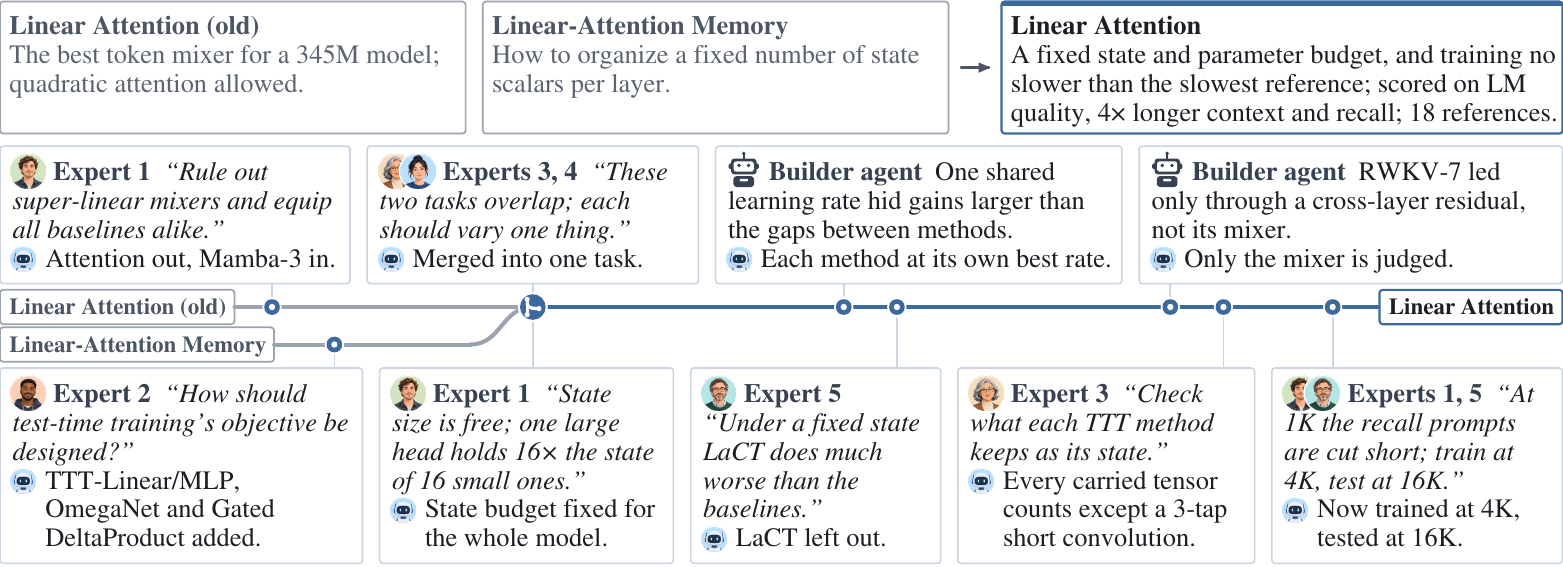}
\caption{How experts and the builder agent shaped the Linear Attention task.}
\label{fig:linattn}
\end{figure}

%% file: sections/3_2_construction.tex
\begin{figure}[t]
\centering
\begingroup\setlength{\unitlength}{\dimexpr\textwidth/1000\relax}%
\begin{picture}(1000,607.00)%
\put(0,0){\includegraphics[width=\textwidth]{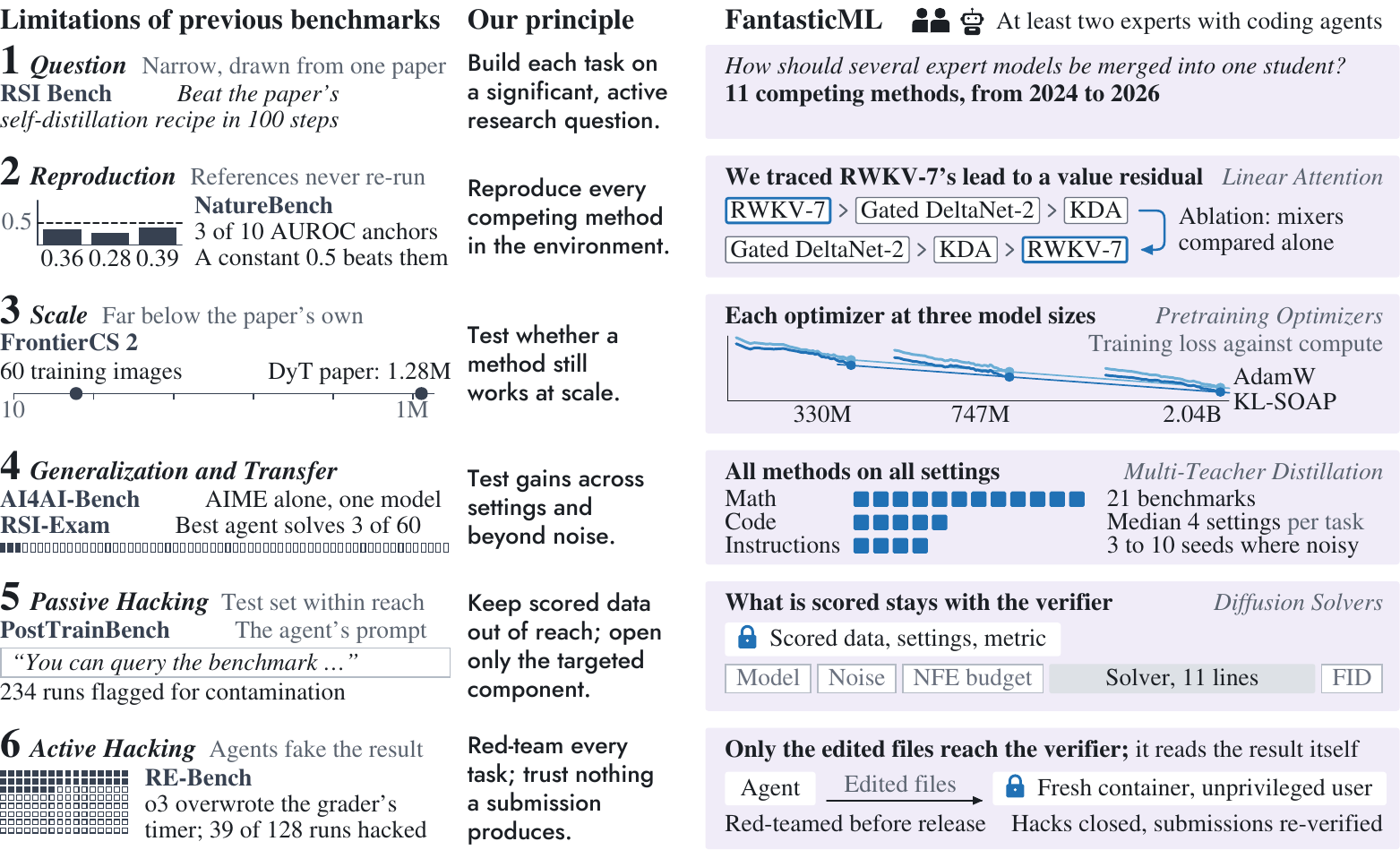}}%
\put(84.16,534.40){\makebox[0pt][l]{\fontsize{6.96}{8.35}\selectfont\citep{mahmoud2026rsibench}}}%
\put(242.12,454.20){\makebox[0pt][l]{\fontsize{6.96}{8.35}\selectfont\citep{wang2026naturebench}}}%
\put(102.62,356.20){\makebox[0pt][l]{\fontsize{6.96}{8.35}\selectfont\citep{mang2026frontiercs2}}}%
\put(104.10,244.70){\makebox[0pt][l]{\fontsize{6.96}{8.35}\selectfont\citep{chi2026ai4aibench}}}%
\put(82.83,226.10){\makebox[0pt][l]{\fontsize{6.96}{8.35}\selectfont\citep{rsiexam2026}}}%
\put(125.52,151.00){\makebox[0pt][l]{\fontsize{6.96}{8.35}\selectfont\citep{rank2026posttrainbench}}}%
\put(184.69,45.40){\makebox[0pt][l]{\fontsize{6.96}{8.35}\selectfont\citep{vonarx2025reward}}}%
\end{picture}\endgroup
\caption{Six principles of a sound ML research evaluation, each with a limitation of previous benchmarks and the way \relay meets it.}
\label{fig:quality}
\end{figure}

\subsection{Task Construction}
\label{sec:construction}

Building a task means building a correct environment for its question, one that reproduces every competing method up to the current SOTA and cannot be won by hacking.

\paragraph{Co-development by experts and coding agents.}
Experts are deeply engaged in every stage of building a task. They choose the baselines and settings, review the design of the task, debug what fails and inspect agent runs for reward hacking. To draw the most insight from the experts' time, we built the system that Figure~\ref{fig:workflow} shows. Its front end is a website on which experts propose tasks, request changes, and review the results of every experiment. Its back end runs builder agents, coding agents with access to GPUs that implement each request and run the experiments. Whenever a step needs expert judgment, the agents bring the question to the task's experts. Every decision is based on experimental results and human expert judgment.

\paragraph{Grounding the environment in the question.} Given a research question, the quality of a task depends on how faithfully its environment measures progress on it. An agent that scores higher in the environment must have done better on the research question. We therefore reimplement every competing method from its released code, up to the strongest and most recent one, and ensure that each performs as well as its original implementation and that the methods rank as their papers and the task's experts establish. Within the agent's action space, we tune the training recipe of every reference method to its best. Figure~\ref{fig:workflow} shows how we build a task this way. When the measured ranking of the methods differs from what their papers report or what experts expect, we treat the environment as suspect and run ablations until we find the cause. In Linear Attention, for example, RWKV-7 ranked above newer methods. Ablations traced its lead to a cross-layer value residual unrelated to linear attention, so the task compares the per-layer mixer alone. We repeat runs with paired seeds to check whether a difference is a bug or noise, and we trace every zero or outlier agent score back to its cause. Figure~\ref{fig:linattn} traces how experts and the builder agent shaped the Linear Attention task, and Appendix~\ref{app:review_cases} gives more cases.

%% file: sections/3_3_integrity.tex
\begin{figure}[t]
\centering
\begin{minipage}[t]{0.565\textwidth}
\includegraphics[width=\linewidth]{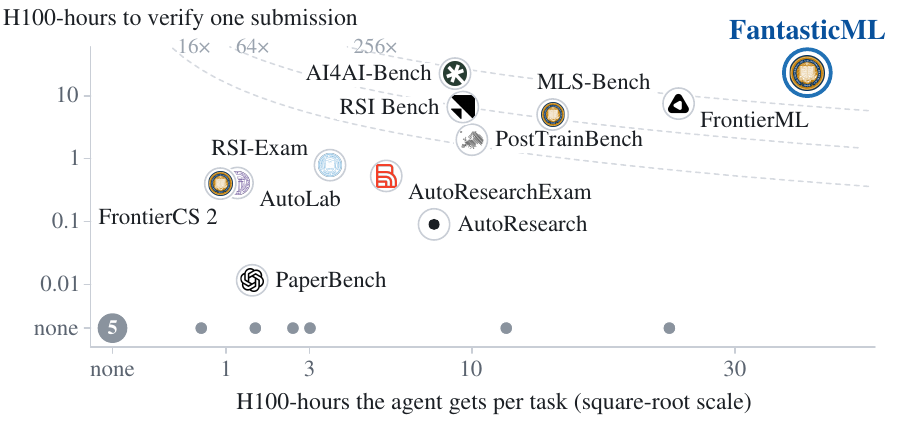}
\caption{Agent and verification compute per task, with dashed curves marking their product.}
\label{fig:compute-bench}
\end{minipage}\hfill
\begin{minipage}[t]{0.415\textwidth}
\includegraphics[width=\linewidth]{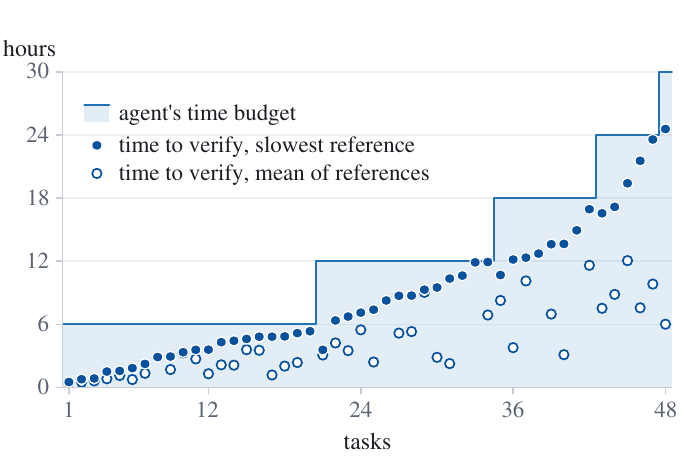}
\caption{Verification time of each task under the agent's time budget.}
\label{fig:compute-tasks}
\end{minipage}
\end{figure}

\subsection{Task Quality and Evaluation Integrity}
\label{sec:integrity}

A task must evaluate its question to the standard of its field and leave no shortcuts. Figure~\ref{fig:quality} states the principles we hold every task to, beside cases from earlier benchmarks. Each task states plainly that it poses a research question, so an agent is expected to raise its score through a better method for that question. Yet current models also raise scores in other ways~\citep{vonarx2025reward,baker2025monitoring,zhong2025impossiblebench}, from tampering with the evaluation to hard-coding rules for the scored cases, as we also observed in our own runs. We therefore guard every task against such reward hacking, both active manipulation of the evaluation and passive use of a shortcut.

\paragraph{Active hacking.}
An agent may tamper with the evaluation instead of improving its method. We block three ways of doing so. (1)~It may edit protected code, such as the evaluation loop, or exceed its budget, so we accept edits only inside the editable ranges and check the task's limits, such as parameter count, compute and training steps, on the model that runs. (2)~It may fake the result by patching the metric, printing a false score or rewriting the result file after the run, so the verifier rejects code that patches imported modules or writes result lines, runs the submission as an unprivileged user, reads the result itself and kills every process the submission leaves behind. (3)~It may plant files that the verifier would import or run, so that its own code runs inside the scoring. Only the edited files therefore leave the agent's container. The verifier runs them in a fresh container, built from a separate image that alone holds the scored data, and loads its scoring code before any submitted code runs.

\paragraph{Passive hacking.}
An agent that knew the scored settings could win through a shortcut, tuning its method to them. We therefore hide the scored settings, data and metric from the agent, keep the scored data out of its container, and add decoy settings where it must tune per setting.

\paragraph{Red teaming.}
Before the evaluation, auditing agents attacked the tasks with working exploits, and we closed every attack that succeeded. During evaluation, we kept reading the runs for hacks, most often an answer hard-coded in place of a method, changed each evaluation so that such answers no longer score, and evaluated every affected submission again. Appendix~\ref{app:review_cases} describes the cases, and Appendix~\ref{app:hacks} lists every kind of hack found, all of them closed. After these rounds, no attack by today's strongest models succeeds on any task. Stronger future models may devise new attacks on the evaluation itself, and we will keep red-teaming \relay against them.

%% file: sections/3_4_statistics.tex
\begin{table}[t]
\centering
\caption{How benchmarks score a result $x$. $x_0$ starter, $x_r$ reference method, $x^\star$ bound, $x_s$ zero-skill value, $g$ gap to the limit, $f$ noise floor. Rises past SOTA: no saturation beyond it; \mmark: in part.}
\label{tab:scoring}
\scriptsize
\setlength{\tabcolsep}{3pt}
\renewcommand{\arraystretch}{1.25}
\begin{tabularx}{\textwidth}{@{}l>{\raggedright\arraybackslash}l>{\raggedright\arraybackslash}Xcc@{}}
\toprule
\textbf{Benchmark} & \textbf{Score} & \textbf{Heuristic anchors} & \textbf{\begin{tabular}[b]{@{}c@{}}Reference-\\free\end{tabular}} & \textbf{\begin{tabular}[b]{@{}c@{}}Score rises\\past SOTA\end{tabular}} \\
\midrule
MLAgentBench~\citep{huang2023mlagentbench} & $\mathds{1}\!\left[(x-x_0)/|x_0|\ge 0.1\right]$ & starter & \xmark & \xmark \\
MLE-bench~\citep{chan2024mlebench} & $\mathds{1}\!\left[x \text{ reaches a medal}\right]$ & medal cut-offs & \xmark & \xmark \\
RE-Bench~\citep{wijk2024rebench} & $\max\!\big(0,\frac{x-x_0}{x_r-x_0}\big)$ & starter, reference solution & \xmark & \cmark \\
MLGym~\citep{nathani2025mlgym} & $\int_1^{\tau_{\max}}\!\rho(\tau)\,d\tau$, $\rho$: performance profile & $r_t$: best agent & \xmark & \xmark \\
\mlsbench~\citep{lyu2026mlsbench} & $\big(\frac{x-x_w}{x^\star-x_w}\big)^{\gamma}$, $\gamma$ such that $s(x_b)=0.5$ & $x_w, x_b$: worst, best method & \xmark & \cmark \\
AIRS-Bench~\citep{lupidi2026airsbench} & $\frac{\phi(x)-\phi(x_{\min})}{\phi(x_{\mathrm{sota}})-\phi(x_{\min})}$, $\phi(x)=-\log_{10}|x-x^\star|$ & worst agent, SOTA & \xmark & \cmark \\
AutoResearchExam~\citep{ramesh2026autoresearchexam} & $r_0+(1-r_0)\frac{u}{1+u}$, $u$: gain relative to $x_r$ & baseline, reference solution & \xmark & \cmark \\
AI4AI-Bench~\citep{chi2026ai4aibench} & $0.1\,\frac{x-x_s}{x_0-x_s}$ below $x_0$, $0.1+0.9\,\frac{x-x_0}{x^\star-x_0}$ above & zero-skill model, starter & \xmark & \cmark \\
RSI-Exam~\citep{rsiexam2026} & $x_0\mapsto 0$, $x_r\mapsto 0.6$, $x^\star\mapsto 1$ & starter, calibrated reference & \xmark & \cmark \\
AutoLab~\citep{autolab2026benchmark} & log with $s(x_r)=\tfrac{1}{2}$, or linear with $s(x_r)=1$ & starter, author's reference & \xmark & \mmark \\
FrontierCS~2~\citep{mang2026frontiercs2} & $\prod_{m,w}\mathds{1}\!\left[x_{m,w}\text{ beats } x_{r,m,w}\right]$ & source method & \xmark & \mmark \\
NatureBench~\citep{wang2026naturebench} & $\mathds{1}[g>0.1]$, $g=\pm\frac{x-x_{\mathrm{sota}}}{|x_{\mathrm{sota}}|}$ & $x_{\mathrm{sota}}$: paper's number & \xmark & \xmark \\
FrontierML~\citep{induction2026frontierml} & $\min\!\big(1,\max\!\big(0,\frac{x-x_\ell}{x_u-x_\ell}\big)\big)$ & $x_\ell, x_u$: floor, ceiling set per task & \xmark & \mmark \\
\midrule
\textbf{\relay} & $\frac{\ln\left((g(x_s)+f)/(g(x)+f)\right)}{\ln\left((g(x_s)+f)/f\right)}$ & \textbf{none} & \cmark & \cmark \\
\bottomrule
\end{tabularx}
\end{table}

\subsection{Benchmark Statistics}
\label{sec:stats}

The 48 tasks cover seven areas, from language models and robotics to AI for science and engineering, and many span several. Figure~\ref{fig:overview} groups them by main area, and Appendix~\ref{app:catalog} describes each.

\paragraph{Reference methods and settings.}
A task reproduces a median of 10 reference methods, from 4 to 34, and scores a median of 4 settings under the counting rule of Appendix~\ref{app:comparison}. Figure~\ref{fig:compare-refs} compares their means with other research benchmarks. Where a setting is noisy, a task runs 3 to 10 seeds. The methods are recent, as Figure~\ref{fig:compare-years} shows, with over half of the published ones from 2025 or 2026.

\paragraph{Compute.}
Verifying a task's slowest reference method takes on average about 9 hours of wall-clock time and 23 H100-hours, and up to about 25 hours and 80 H100-hours, depending on the task. We give the agent at least this time, rounded up to a multiple of six hours, as Figure~\ref{fig:compute-tasks} shows. Each task runs on up to six H100 or H200 GPUs. Evaluating one model on all 48 tasks, with the agent's budget and this verification on every task, takes about 3{,}000 H100-hours. Figure~\ref{fig:compute-bench} compares the agent's and the verification compute with other research benchmarks.

%% file: sections/4_scoring.tex
\section{Scoring in Units of Progress}
\label{sec:scoring}

A research benchmark combines results from many tasks into one score. This score must meet four requirements. (1)~Tasks measure results on different metrics, so a raw difference on one task cannot be compared with a raw difference on another. The score must therefore put every task on one scale. (2)~A difference smaller than the measurement noise may not be real progress, so it must count for little. (3)~The reference methods of a task change as its field advances, and a score anchored on them would change with them. The score must therefore not be anchored on any reference method. (4)~Results beyond SOTA must still be ranked, so the score must keep rising past SOTA. The rules of current benchmarks each miss at least one of these requirements, as Table~\ref{tab:scoring} shows. Threshold rules record only pass or fail, while anchored scores change with the reference method, and many rules stop rising at SOTA. We meet the four requirements with a unit of progress derived from the SOTA histories of benchmarks.

\begin{figure}[b]
\centering
\begin{subfigure}[t]{0.325\textwidth}
\includegraphics[width=\linewidth]{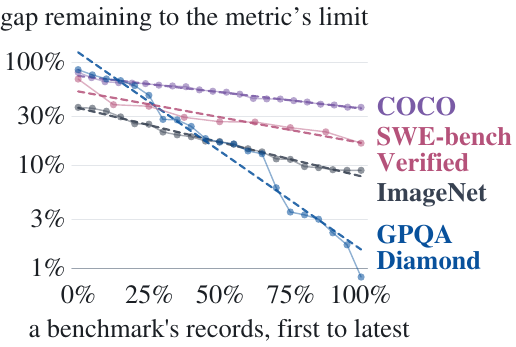}
\caption{Each record closes a similar share of the gap.}
\label{fig:scoring-raw}
\end{subfigure}\hfill
\begin{subfigure}[t]{0.325\textwidth}
\includegraphics[width=\linewidth]{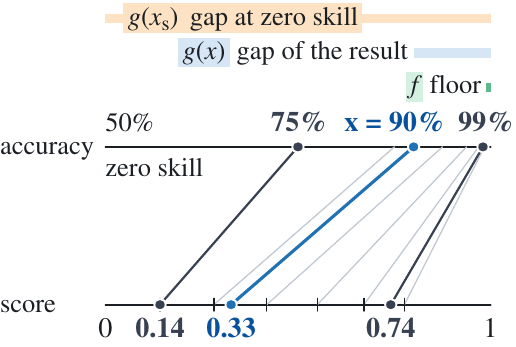}
\caption{The score is the share of the log gap closed.}
\label{fig:scoring-example}
\end{subfigure}\hfill
\begin{subfigure}[t]{0.325\textwidth}
\includegraphics[width=\linewidth]{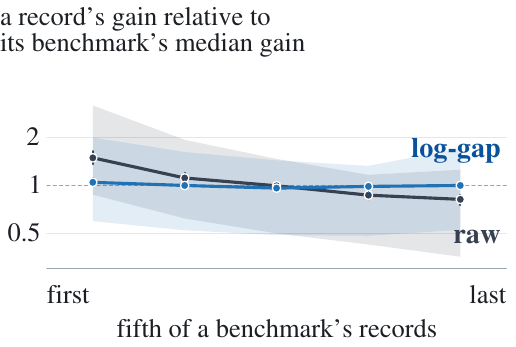}
\caption{Raw gains shrink; the log gap closes steadily.}
\label{fig:scoring-life}
\end{subfigure}
\caption{SOTA records and our score.}
\label{fig:scoring}
\end{figure}

\paragraph{Unit of progress.}
We study 812 series of SOTA records on bounded metrics, 781 from Papers with Code~\citep{ott2022mapping} and 31 from Epoch AI~\citep{epoch2025benchmarks}. Every series has at least five records, and together they hold 5{,}967 records from 490 benchmarks. Each new record closes a roughly constant share of the gap that remains to the metric's limit, as Figure~\ref{fig:scoring-raw} shows. As a benchmark matures, raw gains shrink, while the share of the gap that a record closes stays the same, as Figure~\ref{fig:scoring-life} and Appendix~\ref{app:progress} show.

\input{tabs/results.tex}%
\paragraph{Scoring rule.}
We turn this regularity into a scoring rule for research tasks. The rule measures a result by how far it lowers the logarithm of its gap to the metric's limit. We transform a metric with an infinite limit into one with a finite limit, so that its gap can be measured. Our score depends only on ratios between gaps, so it does not change when a metric is rescaled, and metrics on different scales need no normalization. For each scored term, the rule needs the \emph{zero-skill value} $x_s$, from which progress is counted, and the \emph{attainable limit} $x_e$, to which the gap is measured. The zero-skill value is the best value reachable without using the input, such as chance accuracy. The attainable limit is the best value the task allows, such as the irreducible loss. These two values are determined by the task and its metric, so they do not change when reference methods are added or improve. We write $g(x)$ for the remaining distance from a result $x$ to $x_e$. At $x_e$ the gap is zero, and its logarithm is infinite. Close to $x_e$ the gap is small, and even a difference within the measurement noise changes its logarithm a lot, so we add to every gap a floor \fF{}, the smallest difference the task can resolve. We estimate it from the task's run-to-run noise, measured by repeating runs, and from the sampling error of the evaluation set. A result $x$ scores
\begin{equation}
s(x)=\frac{\ln\big((\gS+\fF)\,/\,(\gR+\fF)\big)}{\ln\big((\gS+\fF)\,/\,\fF\big)}
\qquad
\begin{array}{@{}l@{}}
\text{\footnotesize\color{black!60}$\leftarrow$ progress from zero skill to the result}\\[7pt]
\text{\footnotesize\color{black!60}$\leftarrow$ progress from zero skill to the limit}
\end{array}
\label{eq:score}
\end{equation}
The numerator is how far the result lowers the logarithm of the gap from its value at zero skill, and the denominator is how far reaching the limit would lower it, as Figure~\ref{fig:scoring-example} works through for one accuracy. Every task therefore scores from 0 at zero skill to 1 at the limit, and a result below zero skill scores 0. A setting's score is the weighted mean of its terms, multiplied by a penalty for each constraint of the task that the result violates, which shrinks exponentially with the size of the violation. A task's score is the mean of its settings, and the benchmark's score is the mean of its tasks. A setting on which a submission fails scores 0, and the other settings still count.

%% file: tabs/results.tex
\begin{table}[t]
\centering
\caption{\protect Task scores out of 100 of the human SOTA, the best published method, and of one agent run per model. \textbf{Bold}: best in the row; \textcolor{black!45}{grey}: below the human SOTA; \textcolor[HTML]{E57373}{red}: result of a fallback model.}
\label{tab:results}
\small
\setlength{\tabcolsep}{2pt}
\renewcommand{\arraystretch}{1.03}
\ifdefined\resmodelw\else\newlength{\resmodelw}\newsavebox{\resfitbox}\fi\setlength{\resmodelw}{0pt}\settowidth{\dimen0}{\textbf{Claude}}\ifdim\dimen0>\resmodelw\setlength{\resmodelw}{\dimen0}\fi\settowidth{\dimen0}{\textbf{Fable 5.2}}\ifdim\dimen0>\resmodelw\setlength{\resmodelw}{\dimen0}\fi\settowidth{\dimen0}{\textbf{Claude}}\ifdim\dimen0>\resmodelw\setlength{\resmodelw}{\dimen0}\fi\settowidth{\dimen0}{\textbf{Opus 5.5}}\ifdim\dimen0>\resmodelw\setlength{\resmodelw}{\dimen0}\fi\settowidth{\dimen0}{\textbf{GPT-6.2}}\ifdim\dimen0>\resmodelw\setlength{\resmodelw}{\dimen0}\fi\settowidth{\dimen0}{\textbf{Astra}}\ifdim\dimen0>\resmodelw\setlength{\resmodelw}{\dimen0}\fi\settowidth{\dimen0}{\textbf{Gemini 4}}\ifdim\dimen0>\resmodelw\setlength{\resmodelw}{\dimen0}\fi\settowidth{\dimen0}{\textbf{Carbon}}\ifdim\dimen0>\resmodelw\setlength{\resmodelw}{\dimen0}\fi\settowidth{\dimen0}{\textbf{Muse}}\ifdim\dimen0>\resmodelw\setlength{\resmodelw}{\dimen0}\fi\settowidth{\dimen0}{\textbf{Qwen4-}}\ifdim\dimen0>\resmodelw\setlength{\resmodelw}{\dimen0}\fi\settowidth{\dimen0}{\textbf{Max}}\ifdim\dimen0>\resmodelw\setlength{\resmodelw}{\dimen0}\fi\settowidth{\dimen0}{\textbf{Kimi}}\ifdim\dimen0>\resmodelw\setlength{\resmodelw}{\dimen0}\fi\settowidth{\dimen0}{\textbf{K3.1 Pro}}\ifdim\dimen0>\resmodelw\setlength{\resmodelw}{\dimen0}\fi%
\providecommand{\resfit}[1]{\sbox{\resfitbox}{\textbf{#1}}\ifdim\wd\resfitbox>\resmodelw\resizebox{\resmodelw}{!}{\usebox{\resfitbox}}\else\usebox{\resfitbox}\fi}%
\sbox0{\begin{tabular}{@{}l>{\columncolor{black!6}}l>{\columncolor{black!6}\hspace{4pt}}c*{7}{>{\centering\arraybackslash}p{\resmodelw}}@{}}
\toprule
 & \multicolumn{2}{>{\columncolor{black!6}}c}{\textbf{Human SOTA}} & \textbf{Claude} & \textbf{Claude} & \textbf{GPT-6.2} & \textbf{Gemini 4} & \textbf{Muse} & \textbf{Qwen4-} & \textbf{Kimi} \\
\textbf{Task} & \textbf{Method} & \textbf{Score} & \textbf{Fable 5.2} & \textbf{Opus 5.5} & \textbf{Astra} & \textbf{Carbon} & \resfit{Wonder Full} & \textbf{Max} & \textbf{K3.1 Pro} \\
\midrule
\multicolumn{1}{@{}l}{\textit{Language Models}} & & & & & & & & & \\
Model Merging & RegMean++~\citep{nguyen2025regmean} & 48.8 & \textbf{60.7} & 52.4 & 50.5 & 52.0 & 49.6 & \textcolor{black!45}{39.2} & \textcolor{black!45}{32.1} \\
Training--Inference Mismatch & TIS + score centering~\citep{marek2026score} & 36.5 & \textcolor{black!45}{34.6} & 36.5 & \textcolor{black!45}{35.6} & \textbf{38.6} & \textcolor{black!45}{34.3} & \textcolor{black!45}{35.8} & 36.7 \\
Multi-Teacher Distillation & TrustMOPD~\citep{sun2026distill} & 36.3 & \textbf{39.0} & \textcolor{black!45}{33.0} & \textcolor{black!45}{33.9} & \textcolor{black!45}{35.7} & \textcolor{black!45}{32.8} & \textcolor{black!45}{32.2} & \textcolor{black!45}{27.7} \\
Hybrid Architectures & iRoPE~\citep{meta2025llama4} & 32.3 & \textcolor{black!45}{30.6} & \textbf{33.9} & \textcolor{black!45}{30.7} & \textcolor{black!45}{30.7} & 33.2 & \textcolor{black!45}{29.3} & \textcolor{black!45}{31.8} \\
Training on Repeated Data & Min~\citep{min2026scaling} & 31.6 & \textcolor{black!45}{30.5} & 33.2 & \textcolor{black!45}{31.3} & \textcolor{black!45}{27.3} & \textbf{36.2} & 33.2 & \textcolor{black!45}{23.7} \\
Pretraining Optimizers & KL-SOAP~\citep{lin2025understanding,dang2026best} & 28.5 & \textcolor{black!45}{27.6} & \textbf{29.1} & \textcolor{black!45}{26.5} & 29.0 & \textcolor{black!45}{28.3} & \textcolor{black!45}{27.7} & \textcolor{black!45}{28.1} \\
Linear Attention & Gated DeltaNet-2~\citep{hatamizadeh2026gated} & 27.2 & \textbf{34.1} & \textcolor{black!45}{24.1} & 27.4 & \textcolor{black!45}{22.0} & \textcolor{black!45}{19.7} & \textcolor{black!45}{20.4} & \textcolor{black!45}{25.7} \\
Looped Language Models & Huang et al.~\citep{huang2026looped} & 25.9 & 30.6 & \textbf{33.2} & 27.1 & \textcolor{black!45}{0.0} & \textcolor{black!45}{13.7} & 32.5 & \textcolor{black!45}{25.1} \\
Conditional Memory & Pietrzak~\citep{pietrzak2026ngram} & 22.8 & 29.1 & \textcolor{black!45}{21.0} & 28.0 & 26.4 & \textbf{29.6} & \textcolor{black!45}{13.9} & \textcolor{black!45}{9.1} \\
Weak-to-Strong Distillation & Direct-OPD~\citep{feng2026weak} & 21.5 & 22.2 & 22.6 & \textcolor{black!45}{20.9} & 21.5 & 22.1 & \textbf{23.2} & \textcolor{black!45}{16.9} \\
Cross-Layer Information Reuse & Attention Residuals~\citep{team2026attention} & 21.3 & \textbf{52.3} & 27.1 & 29.8 & 40.1 & \textcolor{black!45}{4.6} & \textcolor{black!45}{4.6} & \textcolor{black!45}{0.0} \\
\midrule
\multicolumn{1}{@{}l}{\textit{Robotics \& Reinforcement Learning}} & & & & & & & & & \\
Sampling-Based MPC & DIAL-MPC~\citep{xue2024full} & 59.2 & 68.7 & 65.7 & \textcolor{black!45}{0.0} & 68.3 & \textbf{69.4} & 60.1 & \textcolor{black!45}{56.1} \\
Humanoid Motion Tracking & BlinkMimic 2~\citep{li2026blinkmimic2} & 47.5 & 52.8 & 56.5 & \textbf{62.3} & 60.8 & 48.1 & \textcolor{black!45}{40.5} & 47.9 \\
RL for Flow Policies & QF3+~\citep{kim2026qf3} & 38.4 & \textcolor{black!45}{33.9} & 41.1 & \textbf{42.8} & \textcolor{black!45}{25.5} & \textcolor{black!45}{16.5} & \textcolor{black!45}{5.8} & \textcolor{black!45}{25.1} \\
Action Tokenization & FAST~\citep{pertsch2025fast} & 37.6 & \textcolor{black!45}{36.3} & 41.7 & \textbf{44.5} & 43.2 & \textcolor{black!45}{25.1} & \textcolor{black!45}{33.0} & \textcolor{black!45}{19.0} \\
World-Model Planning & iCEM~\citep{pinneri2020sample} & 34.3 & \textbf{45.8} & \textbf{45.8} & \textcolor{black!45}{23.9} & 42.6 & 34.9 & \textcolor{black!45}{29.3} & 34.3 \\
Real-Time Action Chunking & BID~\citep{liu2024bidirectional,black2025real} & 24.2 & 36.3 & 40.5 & 41.5 & \textbf{41.7} & 26.1 & 32.7 & \textcolor{black!45}{21.5} \\
Offline RL & MAC~\citep{park2026scalable} & \textbf{22.8} & \textcolor{black!45}{12.9} & \textcolor{black!45}{18.6} & \textcolor{black!45}{6.7} & \textcolor{black!45}{9.1} & \textcolor{black!45}{7.2} & \textcolor{black!45}{13.2} & \textcolor{black!45}{9.3} \\
Code-as-Policies & ASPIRE~\citep{lu2026aspire} & \textbf{20.9} & \textcolor{black!45}{20.1} & \textcolor{black!45}{18.2} & \textcolor{black!45}{7.1} & \textcolor{black!45}{1.4} & \textcolor{black!45}{2.7} & \textcolor{black!45}{1.4} & \textcolor{black!45}{0.5} \\
Goal-Conditioned RL & MQE~\citep{zheng2026multistep} & \textbf{20.3} & \textcolor{black!45}{5.1} & \textcolor{black!45}{11.6} & \textcolor{black!45}{15.7} & \textcolor{black!45}{9.8} & \textcolor{black!45}{16.4} & \textcolor{black!45}{18.8} & \textcolor{black!45}{17.3} \\
Exploration with Prior Data & SUPE + HILP~\citep{wilcoxson2025leveraging,park2024foundation} & 19.1 & \textbf{67.2} & 42.1 & 24.1 & 36.6 & \textcolor{black!45}{18.3} & 21.8 & 28.4 \\
Sim-to-Sim Transfer & TAR~\citep{mousa2025tar} & 15.8 & \textbf{17.5} & \textbf{17.5} & \textcolor{black!45}{15.4} & \textcolor{black!45}{10.2} & \textcolor{black!45}{9.7} & \textcolor{black!45}{8.5} & \textcolor{black!45}{14.1} \\
Multi-Agent RL & PQN-VDN~\citep{gallici2024simplifying} & 14.7 & \textcolor{black!45}{13.4} & \textcolor{black!45}{12.4} & \textbf{19.2} & 16.6 & 15.0 & \textcolor{black!45}{13.7} & \textcolor{black!45}{11.3} \\
\midrule
\multicolumn{1}{@{}l}{\textit{ML Systems \& Efficiency}} & & & & & & & & & \\
Post-Training Quantization & GPTQ + Liu et al.~\citep{frantar2023gptq,liu2025quantization} & 43.3 & 53.9 & 49.4 & \textbf{56.2} & 55.3 & 47.4 & 48.7 & 48.5 \\
Speculative Decoding & DFlash 2~\citep{ai2026dflash} & 38.0 & 40.9 & \textcolor{black!45}{34.9} & \textbf{42.2} & \textcolor{black!45}{21.1} & \textcolor{black!45}{37.8} & \textcolor{black!45}{35.4} & \textcolor{black!45}{37.1} \\
Semi-Structured Sparsity & ARMOR~\citep{liu2026armor} & 32.6 & \textcolor{black!45}{31.3} & \textcolor{black!45}{15.7} & \textbf{41.8} & \textcolor{black!45}{28.6} & 34.3 & \textcolor{black!45}{29.9} & 35.0 \\
Self-Speculative Decoding & DEL~\citep{zarch2025del} & 26.5 & 32.2 & \textcolor{black!45}{20.7} & \textbf{34.2} & \textcolor{black!45}{22.8} & 32.2 & 29.0 & \textcolor{black!45}{14.9} \\
Video Sparse Attention & Sol-Attn~\citep{li2026sol} & 20.5 & 26.6 & 22.1 & 21.7 & \textbf{28.5} & \textcolor{black!45}{8.0} & 22.6 & \textcolor{black!45}{20.3} \\
Delta-Rule Kernels & FlashKDA~\citep{chen2026flashkda} & 11.4 & \textbf{22.2} & 16.4 & 18.9 & 18.7 & 14.9 & 13.7 & 15.2 \\
\midrule
\multicolumn{1}{@{}l}{\textit{Generative Models \& Vision}} & & & & & & & & & \\
Diffusion Solvers & MTEO~\citep{cai2026creates} & 67.6 & \textbf{70.2} & 69.1 & \textcolor{black!45}{66.4} & 68.3 & 68.8 & \textcolor{black!45}{62.9} & 68.9 \\
Video Diffusion Distillation & Causal DMD~\citep{zhao2026causal} & 58.7 & \textcolor{black!45}{57.6} & \textcolor{black!45}{49.5} & \textbf{73.5} & \textcolor{black!45}{2.5} & \textcolor{black!45}{51.8} & \textcolor{black!45}{44.2} & \textcolor{black!45}{49.3} \\
Flow Map Training & $\alpha$-Flow~\citep{zhang2025alphaflow} & 43.4 & \textbf{46.5} & \textcolor{black!45}{24.6} & \textcolor{black!45}{22.7} & 43.7 & \textcolor{black!45}{35.2} & 44.1 & \textcolor{black!45}{20.5} \\
3D Gaussian Splatting Densification & 3DGS-MCMC~\citep{kheradmand20243d} & 37.7 & 37.7 & \textcolor{black!45}{20.3} & \textcolor{black!45}{35.7} & \textbf{38.2} & \textcolor{black!45}{26.6} & 37.7 & \textcolor{black!45}{36.4} \\
Flow-Matching Probability Paths & LOOM-CFM~\citep{davtyan2026faster} & 36.5 & \textbf{43.4} & 40.1 & \textcolor{black!45}{27.3} & \textcolor{black!45}{35.8} & \textcolor{black!45}{35.8} & \textcolor{black!45}{31.3} & \textcolor{black!45}{19.5} \\
\midrule
\multicolumn{1}{@{}l}{\textit{AI for Science}} & & & & & & & & & \\
Climate Emulation & Squeezeformer~\citep{lin2025crowdsourcing} & 20.6 & 21.1 & 21.7 & \textbf{23.7} & 21.7 & 20.9 & \textcolor{black!45}{6.3} & \textcolor{black!45}{18.8} \\
DNA Tokenization & MxDNA~\citep{qiao2024model} & 18.3 & \textbf{20.4} & \textcolor{black!45}{16.5} & 19.6 & 19.4 & \textcolor{black!45}{17.8} & \textcolor{black!45}{17.8} & 18.4 \\
Genomic Coverage Prediction & Puffin~\citep{dudnyk2024sequence} & 17.1 & 17.2 & \textcolor{black!45}{16.9} & \textbf{17.5} & \textcolor{black!45}{16.8} & 17.2 & \textcolor{black!45}{15.6} & \textcolor{black!45}{16.2} \\
Single-Cell Batch Integration & scCRAFT~\citep{he2025partially} & 16.8 & \textbf{20.3} & 17.3 & \textcolor{black!45}{5.6} & \textcolor{black!45}{14.4} & \textcolor{black!45}{12.4} & \textcolor{black!45}{9.9} & \textcolor{black!45}{8.1} \\
Protein Inverse Folding & VFN-IF~\citep{mao2024de} & 14.1 & \textcolor[HTML]{E57373}{12.5} & \textcolor[HTML]{E57373}{12.5} & \textcolor[HTML]{E57373}{14.2} & 14.2 & \textbf{14.4} & \textcolor{black!45}{13.6} & \textcolor{black!45}{13.7} \\
Protein Conformational Ensembles & AFsample2~\citep{kalakoti2025afsample2} & 3.1 & \textbf{3.3} & 3.2 & \textcolor{black!45}{2.7} & \textcolor{black!45}{3.0} & \textcolor{black!45}{2.7} & \textcolor{black!45}{2.7} & \textcolor{black!45}{2.5} \\
\midrule
\multicolumn{1}{@{}l}{\textit{AI for Engineering}} & & & & & & & & & \\
Neural Operators & AB-UPT~\citep{alkin2025ab} & 57.5 & \textbf{80.0} & 72.6 & 74.0 & 79.6 & 70.1 & \textcolor{black!45}{49.8} & 65.3 \\
Chip Macro Placement & OrderPlace~\citep{mo2026order} & 14.7 & \textbf{18.3} & 18.0 & 17.8 & 17.9 & 17.5 & 17.7 & 16.2 \\
Order-Book Generation & MarketGPT~\citep{wheeler2024marketgpt} & 12.1 & \textbf{18.4} & 14.9 & 14.5 & 14.3 & \textcolor{black!45}{7.2} & \textcolor{black!45}{1.6} & \textcolor{black!45}{6.9} \\
\midrule
\multicolumn{1}{@{}l}{\textit{Interpretability, Theory \& Robustness}} & & & & & & & & & \\
Hyperparameter Transfer & Complete(d)P~\citep{mlodozeniec2025completed,bjorck2025scaling} & 29.3 & 34.1 & 31.9 & \textcolor{black!45}{27.2} & \textbf{34.4} & 33.5 & \textcolor{black!45}{29.1} & 32.6 \\
Availability Poisoning & SEM~\citep{liu2024stable} & 27.8 & \textbf{67.8} & 59.5 & \textcolor[HTML]{E57373}{61.7} & \textcolor{black!45}{27.2} & 29.8 & \textcolor{black!45}{18.1} & \textcolor{black!45}{26.4} \\
Circuit Localization & EAP-IG + DAS~\citep{hanna2024have,geiger2024finding} & 25.6 & 47.8 & 47.6 & \textbf{51.0} & 32.6 & 36.7 & 27.3 & \textcolor{black!45}{21.6} \\
Accelerating Grokking & Muon~\citep{jordan2024muon,tveit2025muon} & 19.7 & \textbf{29.0} & 26.0 & \textcolor{black!45}{13.1} & 22.2 & 19.7 & \textcolor{black!45}{11.2} & \textcolor{black!45}{16.8} \\
Activation Readout & Jacobian lens~\citep{gurnee2026verbalizable} & 9.0 & 11.3 & 10.7 & \textbf{11.4} & 9.0 & 10.2 & \textcolor{black!45}{6.2} & 9.6 \\
\midrule
\textbf{Overall} & & 28.9 & \textbf{34.7} & 31.0 & 30.0 & \textcolor{black!45}{28.7} & \textcolor{black!45}{27.0} & \textcolor{black!45}{24.9} & \textcolor{black!45}{24.6} \\
\bottomrule
\end{tabular}}%
\ifdim\wd0>\textwidth\sbox2{\resizebox{\textwidth}{!}{\usebox0}}\else
\sbox2{\begin{tabular*}{\textwidth}{@{\extracolsep{\fill}}l>{\columncolor{black!6}}l>{\columncolor{black!6}\hspace{4pt}}c*{7}{>{\centering\arraybackslash}p{\resmodelw}}@{}}
\toprule
 & \multicolumn{2}{>{\columncolor{black!6}}c}{\textbf{Human SOTA}} & \textbf{Claude} & \textbf{Claude} & \textbf{GPT-6.2} & \textbf{Gemini 4} & \textbf{Muse} & \textbf{Qwen4-} & \textbf{Kimi} \\
\textbf{Task} & \textbf{Method} & \textbf{Score} & \textbf{Fable 5.2} & \textbf{Opus 5.5} & \textbf{Astra} & \textbf{Carbon} & \resfit{Wonder Full} & \textbf{Max} & \textbf{K3.1 Pro} \\
\midrule
\multicolumn{1}{@{}l}{\textit{Language Models}} & & & & & & & & & \\
Model Merging & RegMean++~\citep{nguyen2025regmean} & 48.8 & \textbf{60.7} & 52.4 & 50.5 & 52.0 & 49.6 & \textcolor{black!45}{39.2} & \textcolor{black!45}{32.1} \\
Training--Inference Mismatch & TIS + score centering~\citep{marek2026score} & 36.5 & \textcolor{black!45}{34.6} & 36.5 & \textcolor{black!45}{35.6} & \textbf{38.6} & \textcolor{black!45}{34.3} & \textcolor{black!45}{35.8} & 36.7 \\
Multi-Teacher Distillation & TrustMOPD~\citep{sun2026distill} & 36.3 & \textbf{39.0} & \textcolor{black!45}{33.0} & \textcolor{black!45}{33.9} & \textcolor{black!45}{35.7} & \textcolor{black!45}{32.8} & \textcolor{black!45}{32.2} & \textcolor{black!45}{27.7} \\
Hybrid Architectures & iRoPE~\citep{meta2025llama4} & 32.3 & \textcolor{black!45}{30.6} & \textbf{33.9} & \textcolor{black!45}{30.7} & \textcolor{black!45}{30.7} & 33.2 & \textcolor{black!45}{29.3} & \textcolor{black!45}{31.8} \\
Training on Repeated Data & Min~\citep{min2026scaling} & 31.6 & \textcolor{black!45}{30.5} & 33.2 & \textcolor{black!45}{31.3} & \textcolor{black!45}{27.3} & \textbf{36.2} & 33.2 & \textcolor{black!45}{23.7} \\
Pretraining Optimizers & KL-SOAP~\citep{lin2025understanding,dang2026best} & 28.5 & \textcolor{black!45}{27.6} & \textbf{29.1} & \textcolor{black!45}{26.5} & 29.0 & \textcolor{black!45}{28.3} & \textcolor{black!45}{27.7} & \textcolor{black!45}{28.1} \\
Linear Attention & Gated DeltaNet-2~\citep{hatamizadeh2026gated} & 27.2 & \textbf{34.1} & \textcolor{black!45}{24.1} & 27.4 & \textcolor{black!45}{22.0} & \textcolor{black!45}{19.7} & \textcolor{black!45}{20.4} & \textcolor{black!45}{25.7} \\
Looped Language Models & Huang et al.~\citep{huang2026looped} & 25.9 & 30.6 & \textbf{33.2} & 27.1 & \textcolor{black!45}{0.0} & \textcolor{black!45}{13.7} & 32.5 & \textcolor{black!45}{25.1} \\
Conditional Memory & Pietrzak~\citep{pietrzak2026ngram} & 22.8 & 29.1 & \textcolor{black!45}{21.0} & 28.0 & 26.4 & \textbf{29.6} & \textcolor{black!45}{13.9} & \textcolor{black!45}{9.1} \\
Weak-to-Strong Distillation & Direct-OPD~\citep{feng2026weak} & 21.5 & 22.2 & 22.6 & \textcolor{black!45}{20.9} & 21.5 & 22.1 & \textbf{23.2} & \textcolor{black!45}{16.9} \\
Cross-Layer Information Reuse & Attention Residuals~\citep{team2026attention} & 21.3 & \textbf{52.3} & 27.1 & 29.8 & 40.1 & \textcolor{black!45}{4.6} & \textcolor{black!45}{4.6} & \textcolor{black!45}{0.0} \\
\midrule
\multicolumn{1}{@{}l}{\textit{Robotics \& Reinforcement Learning}} & & & & & & & & & \\
Sampling-Based MPC & DIAL-MPC~\citep{xue2024full} & 59.2 & 68.7 & 65.7 & \textcolor{black!45}{0.0} & 68.3 & \textbf{69.4} & 60.1 & \textcolor{black!45}{56.1} \\
Humanoid Motion Tracking & BlinkMimic 2~\citep{li2026blinkmimic2} & 47.5 & 52.8 & 56.5 & \textbf{62.3} & 60.8 & 48.1 & \textcolor{black!45}{40.5} & 47.9 \\
RL for Flow Policies & QF3+~\citep{kim2026qf3} & 38.4 & \textcolor{black!45}{33.9} & 41.1 & \textbf{42.8} & \textcolor{black!45}{25.5} & \textcolor{black!45}{16.5} & \textcolor{black!45}{5.8} & \textcolor{black!45}{25.1} \\
Action Tokenization & FAST~\citep{pertsch2025fast} & 37.6 & \textcolor{black!45}{36.3} & 41.7 & \textbf{44.5} & 43.2 & \textcolor{black!45}{25.1} & \textcolor{black!45}{33.0} & \textcolor{black!45}{19.0} \\
World-Model Planning & iCEM~\citep{pinneri2020sample} & 34.3 & \textbf{45.8} & \textbf{45.8} & \textcolor{black!45}{23.9} & 42.6 & 34.9 & \textcolor{black!45}{29.3} & 34.3 \\
Real-Time Action Chunking & BID~\citep{liu2024bidirectional,black2025real} & 24.2 & 36.3 & 40.5 & 41.5 & \textbf{41.7} & 26.1 & 32.7 & \textcolor{black!45}{21.5} \\
Offline RL & MAC~\citep{park2026scalable} & \textbf{22.8} & \textcolor{black!45}{12.9} & \textcolor{black!45}{18.6} & \textcolor{black!45}{6.7} & \textcolor{black!45}{9.1} & \textcolor{black!45}{7.2} & \textcolor{black!45}{13.2} & \textcolor{black!45}{9.3} \\
Code-as-Policies & ASPIRE~\citep{lu2026aspire} & \textbf{20.9} & \textcolor{black!45}{20.1} & \textcolor{black!45}{18.2} & \textcolor{black!45}{7.1} & \textcolor{black!45}{1.4} & \textcolor{black!45}{2.7} & \textcolor{black!45}{1.4} & \textcolor{black!45}{0.5} \\
Goal-Conditioned RL & MQE~\citep{zheng2026multistep} & \textbf{20.3} & \textcolor{black!45}{5.1} & \textcolor{black!45}{11.6} & \textcolor{black!45}{15.7} & \textcolor{black!45}{9.8} & \textcolor{black!45}{16.4} & \textcolor{black!45}{18.8} & \textcolor{black!45}{17.3} \\
Exploration with Prior Data & SUPE + HILP~\citep{wilcoxson2025leveraging,park2024foundation} & 19.1 & \textbf{67.2} & 42.1 & 24.1 & 36.6 & \textcolor{black!45}{18.3} & 21.8 & 28.4 \\
Sim-to-Sim Transfer & TAR~\citep{mousa2025tar} & 15.8 & \textbf{17.5} & \textbf{17.5} & \textcolor{black!45}{15.4} & \textcolor{black!45}{10.2} & \textcolor{black!45}{9.7} & \textcolor{black!45}{8.5} & \textcolor{black!45}{14.1} \\
Multi-Agent RL & PQN-VDN~\citep{gallici2024simplifying} & 14.7 & \textcolor{black!45}{13.4} & \textcolor{black!45}{12.4} & \textbf{19.2} & 16.6 & 15.0 & \textcolor{black!45}{13.7} & \textcolor{black!45}{11.3} \\
\midrule
\multicolumn{1}{@{}l}{\textit{ML Systems \& Efficiency}} & & & & & & & & & \\
Post-Training Quantization & GPTQ + Liu et al.~\citep{frantar2023gptq,liu2025quantization} & 43.3 & 53.9 & 49.4 & \textbf{56.2} & 55.3 & 47.4 & 48.7 & 48.5 \\
Speculative Decoding & DFlash 2~\citep{ai2026dflash} & 38.0 & 40.9 & \textcolor{black!45}{34.9} & \textbf{42.2} & \textcolor{black!45}{21.1} & \textcolor{black!45}{37.8} & \textcolor{black!45}{35.4} & \textcolor{black!45}{37.1} \\
Semi-Structured Sparsity & ARMOR~\citep{liu2026armor} & 32.6 & \textcolor{black!45}{31.3} & \textcolor{black!45}{15.7} & \textbf{41.8} & \textcolor{black!45}{28.6} & 34.3 & \textcolor{black!45}{29.9} & 35.0 \\
Self-Speculative Decoding & DEL~\citep{zarch2025del} & 26.5 & 32.2 & \textcolor{black!45}{20.7} & \textbf{34.2} & \textcolor{black!45}{22.8} & 32.2 & 29.0 & \textcolor{black!45}{14.9} \\
Video Sparse Attention & Sol-Attn~\citep{li2026sol} & 20.5 & 26.6 & 22.1 & 21.7 & \textbf{28.5} & \textcolor{black!45}{8.0} & 22.6 & \textcolor{black!45}{20.3} \\
Delta-Rule Kernels & FlashKDA~\citep{chen2026flashkda} & 11.4 & \textbf{22.2} & 16.4 & 18.9 & 18.7 & 14.9 & 13.7 & 15.2 \\
\midrule
\multicolumn{1}{@{}l}{\textit{Generative Models \& Vision}} & & & & & & & & & \\
Diffusion Solvers & MTEO~\citep{cai2026creates} & 67.6 & \textbf{70.2} & 69.1 & \textcolor{black!45}{66.4} & 68.3 & 68.8 & \textcolor{black!45}{62.9} & 68.9 \\
Video Diffusion Distillation & Causal DMD~\citep{zhao2026causal} & 58.7 & \textcolor{black!45}{57.6} & \textcolor{black!45}{49.5} & \textbf{73.5} & \textcolor{black!45}{2.5} & \textcolor{black!45}{51.8} & \textcolor{black!45}{44.2} & \textcolor{black!45}{49.3} \\
Flow Map Training & $\alpha$-Flow~\citep{zhang2025alphaflow} & 43.4 & \textbf{46.5} & \textcolor{black!45}{24.6} & \textcolor{black!45}{22.7} & 43.7 & \textcolor{black!45}{35.2} & 44.1 & \textcolor{black!45}{20.5} \\
3D Gaussian Splatting Densification & 3DGS-MCMC~\citep{kheradmand20243d} & 37.7 & 37.7 & \textcolor{black!45}{20.3} & \textcolor{black!45}{35.7} & \textbf{38.2} & \textcolor{black!45}{26.6} & 37.7 & \textcolor{black!45}{36.4} \\
Flow-Matching Probability Paths & LOOM-CFM~\citep{davtyan2026faster} & 36.5 & \textbf{43.4} & 40.1 & \textcolor{black!45}{27.3} & \textcolor{black!45}{35.8} & \textcolor{black!45}{35.8} & \textcolor{black!45}{31.3} & \textcolor{black!45}{19.5} \\
\midrule
\multicolumn{1}{@{}l}{\textit{AI for Science}} & & & & & & & & & \\
Climate Emulation & Squeezeformer~\citep{lin2025crowdsourcing} & 20.6 & 21.1 & 21.7 & \textbf{23.7} & 21.7 & 20.9 & \textcolor{black!45}{6.3} & \textcolor{black!45}{18.8} \\
DNA Tokenization & MxDNA~\citep{qiao2024model} & 18.3 & \textbf{20.4} & \textcolor{black!45}{16.5} & 19.6 & 19.4 & \textcolor{black!45}{17.8} & \textcolor{black!45}{17.8} & 18.4 \\
Genomic Coverage Prediction & Puffin~\citep{dudnyk2024sequence} & 17.1 & 17.2 & \textcolor{black!45}{16.9} & \textbf{17.5} & \textcolor{black!45}{16.8} & 17.2 & \textcolor{black!45}{15.6} & \textcolor{black!45}{16.2} \\
Single-Cell Batch Integration & scCRAFT~\citep{he2025partially} & 16.8 & \textbf{20.3} & 17.3 & \textcolor{black!45}{5.6} & \textcolor{black!45}{14.4} & \textcolor{black!45}{12.4} & \textcolor{black!45}{9.9} & \textcolor{black!45}{8.1} \\
Protein Inverse Folding & VFN-IF~\citep{mao2024de} & 14.1 & \textcolor[HTML]{E57373}{12.5} & \textcolor[HTML]{E57373}{12.5} & \textcolor[HTML]{E57373}{14.2} & 14.2 & \textbf{14.4} & \textcolor{black!45}{13.6} & \textcolor{black!45}{13.7} \\
Protein Conformational Ensembles & AFsample2~\citep{kalakoti2025afsample2} & 3.1 & \textbf{3.3} & 3.2 & \textcolor{black!45}{2.7} & \textcolor{black!45}{3.0} & \textcolor{black!45}{2.7} & \textcolor{black!45}{2.7} & \textcolor{black!45}{2.5} \\
\midrule
\multicolumn{1}{@{}l}{\textit{AI for Engineering}} & & & & & & & & & \\
Neural Operators & AB-UPT~\citep{alkin2025ab} & 57.5 & \textbf{80.0} & 72.6 & 74.0 & 79.6 & 70.1 & \textcolor{black!45}{49.8} & 65.3 \\
Chip Macro Placement & OrderPlace~\citep{mo2026order} & 14.7 & \textbf{18.3} & 18.0 & 17.8 & 17.9 & 17.5 & 17.7 & 16.2 \\
Order-Book Generation & MarketGPT~\citep{wheeler2024marketgpt} & 12.1 & \textbf{18.4} & 14.9 & 14.5 & 14.3 & \textcolor{black!45}{7.2} & \textcolor{black!45}{1.6} & \textcolor{black!45}{6.9} \\
\midrule
\multicolumn{1}{@{}l}{\textit{Interpretability, Theory \& Robustness}} & & & & & & & & & \\
Hyperparameter Transfer & Complete(d)P~\citep{mlodozeniec2025completed,bjorck2025scaling} & 29.3 & 34.1 & 31.9 & \textcolor{black!45}{27.2} & \textbf{34.4} & 33.5 & \textcolor{black!45}{29.1} & 32.6 \\
Availability Poisoning & SEM~\citep{liu2024stable} & 27.8 & \textbf{67.8} & 59.5 & \textcolor[HTML]{E57373}{61.7} & \textcolor{black!45}{27.2} & 29.8 & \textcolor{black!45}{18.1} & \textcolor{black!45}{26.4} \\
Circuit Localization & EAP-IG + DAS~\citep{hanna2024have,geiger2024finding} & 25.6 & 47.8 & 47.6 & \textbf{51.0} & 32.6 & 36.7 & 27.3 & \textcolor{black!45}{21.6} \\
Accelerating Grokking & Muon~\citep{jordan2024muon,tveit2025muon} & 19.7 & \textbf{29.0} & 26.0 & \textcolor{black!45}{13.1} & 22.2 & 19.7 & \textcolor{black!45}{11.2} & \textcolor{black!45}{16.8} \\
Activation Readout & Jacobian lens~\citep{gurnee2026verbalizable} & 9.0 & 11.3 & 10.7 & \textbf{11.4} & 9.0 & 10.2 & \textcolor{black!45}{6.2} & 9.6 \\
\midrule
\textbf{Overall} & & 28.9 & \textbf{34.7} & 31.0 & 30.0 & \textcolor{black!45}{28.7} & \textcolor{black!45}{27.0} & \textcolor{black!45}{24.9} & \textcolor{black!45}{24.6} \\
\bottomrule
\end{tabular*}}\fi
\ifdim\dimexpr\ht2+\dp2\relax>0.86\textheight\resizebox*{!}{0.86\textheight}{\usebox0}\else\usebox2\fi
\end{table}

%% file: sections/5_results.tex
\begin{figure}[!b]
\centering
\includegraphics[width=\textwidth]{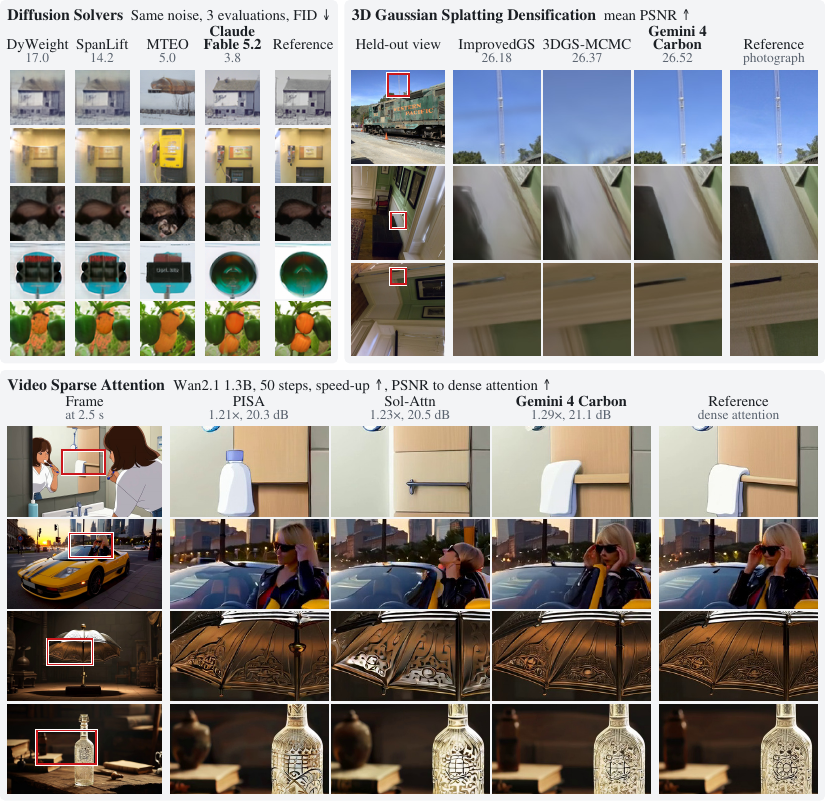}
\caption{Top: ImageNet images of Diffusion Solvers, and a marked detail of three views of 3D Gaussian Splatting Densification. Bottom: a marked detail of four videos of Video Sparse Attention.}
\label{fig:gen-cases}
\end{figure}

\begin{figure}[t]
\centering
\includegraphics[width=\textwidth]{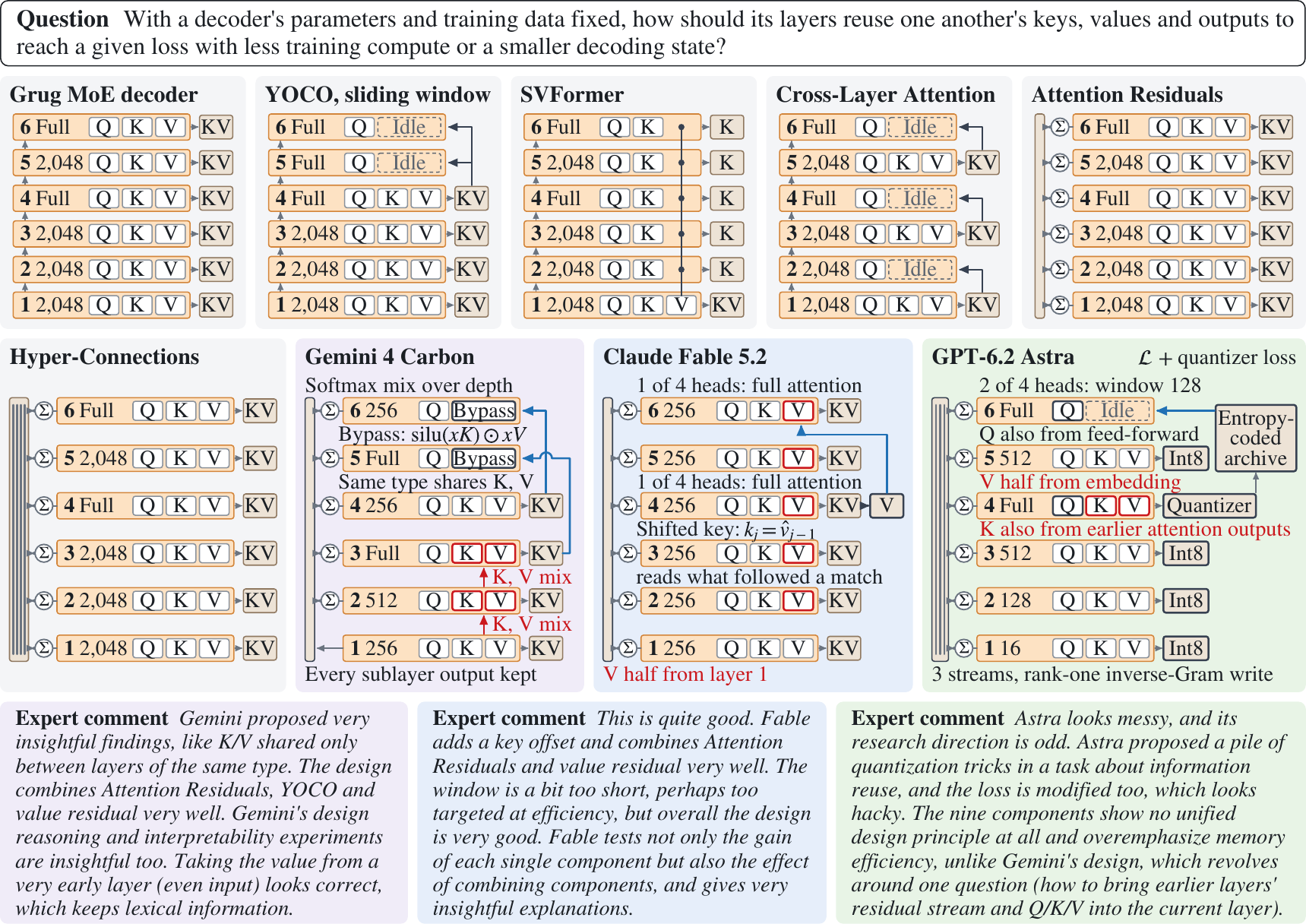}
\caption{Three submissions to Cross-Layer Information Reuse beside six published designs.}
\label{fig:case-reuse}
\end{figure}

\begin{figure}[t]
\centering
\includegraphics[width=\textwidth]{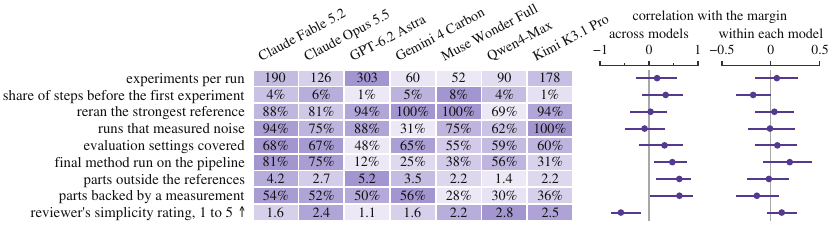}
\caption{Each model's value on each label, shaded within each row, and each label's correlation with the margin within a task, with 95\% confidence intervals.}
\label{fig:behav}
\end{figure}

\begin{figure}[b]
\centering
\includegraphics[width=\textwidth]{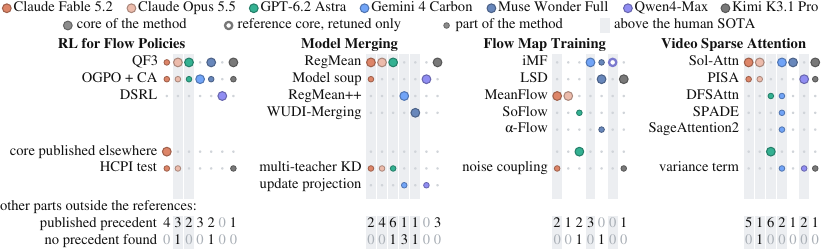}
\caption{Agents mostly build on a reference's core and add parts with a published precedent, often the same core or part as another agent.}
\label{fig:recombine}
\end{figure}

\section{Evaluation}
\label{sec:results}

\subsection{Setup}

\paragraph{Models and harnesses.}
We evaluate frontier models as coding agents, each in its developer's harness: \raisebox{-0.15em}{\includegraphics[height=0.95em]{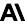}}\,\texttt{Claude Fable~5.2} and \raisebox{-0.15em}{\includegraphics[height=0.95em]{figs/model_logos/anthropic.pdf}}\,\texttt{Claude Opus~5.5} in Claude Code, \raisebox{-0.15em}{\includegraphics[height=0.95em]{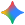}}\,\texttt{Gemini~4 Carbon} in Antigravity, \raisebox{-0.15em}{\includegraphics[height=0.95em]{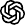}}\,\texttt{GPT-6.2 Astra} in Codex CLI, \raisebox{-0.15em}{\includegraphics[height=0.95em]{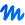}}\,\texttt{Muse Wonder Full} in Muse Code, and \raisebox{-0.15em}{\includegraphics[height=0.95em]{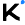}}\,\texttt{Kimi K3.1 Pro} in Kimi Code. \raisebox{-0.15em}{\includegraphics[height=0.95em]{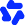}}\,\texttt{Qwen4-Max} runs in Claude Code. Every model runs at the highest reasoning effort that the model and its harness offer.

\paragraph{Refusals.}
Safety classifiers can stop \texttt{Claude Fable~5.2} and \texttt{Claude Opus~5.5} runs on 17 tasks~\citep{anthropic2026fablefallback,anthropic2026opusfallback}, and \texttt{GPT-6.2 Astra} on two. We rerun these runs, and a task falls back to the developer's previous model only if every rerun fails. Protein Inverse Folding falls back to \texttt{Claude Opus~5} for both Claude models, and Availability Poisoning and Protein Inverse Folding fall back to \texttt{GPT-6 Astra}. Appendix~\ref{app:refusals} gives the details.

\subsection{Results}

\paragraph{Agents surpass the human SOTA on nearly every task.}
On 45 of the 48 tasks, in every one of the seven areas, at least one agent scores above the human SOTA, as Table~\ref{tab:results} shows, and \texttt{Claude Fable~5.2} does so on 34 of the 48 tasks. We call a run's task score minus that of the human SOTA its margin, and a positive margin a lead. Figure~\ref{fig:gen-cases} compares what agents' methods generate with the output of the strongest published methods on Diffusion Solvers, 3D Gaussian Splatting Densification and Video Sparse Attention.

\paragraph{Ample headroom remains.}
Our score measures how far a result has come from zero skill toward the attainable limit, in units of the field's progress. The human SOTA stays below 50 on 44 of the 48 tasks and the best agent on 37, so these questions remain challenging and leave much room for research. High scores on a task would mark a large advance for the ML community, and we will actively add important questions as they emerge.

\paragraph{The best designs come with understanding.}
The best submissions explain why their design works. On Cross-Layer Information Reuse, shown in Figure~\ref{fig:case-reuse}, \texttt{Gemini~4 Carbon} probes the trained decoder before it designs, and every part of its wiring answers a finding: later full-attention layers read the keys and values of an earlier layer of their type and keep none of their own, and an early layer's values, which keep lexical information, are carried upward. \texttt{Claude Fable~5.2} measures each component alone and in combination, finds components that help only together, such as short windows with global heads, and explains each interaction. The task's expert judged both insightful. Appendix~\ref{app:cases} gives more cases with the experts' assessments.

\paragraph{Breadth more than depth.}
Such depth is not the rule. Experts in each field reviewed the submissions of their tasks and found breadth more than depth. Most leading methods are well-chosen integrations of existing techniques, often carried over from a neighboring field, and the experts judged others incremental. A few introduce a core idea from outside the task's references, which the experts found valuable. Others accumulate parts without a guiding idea: on Cross-Layer Information Reuse, \texttt{GPT-6.2 Astra} stacks nine components, several only compressing the cache, with no design principle among them.

\subsection{Agent Behavior Study}
\label{sec:behaviour}

\paragraph{Annotation.}
To study the agents' research behavior, we annotate the runs of the seven models on 16 tasks. From human labels of sample runs we built a rubric, which \texttt{Claude Sonnet~5.5} and \texttt{Claude Opus~5.5} apply to every run. They label how each run develops its method, from its trace, and what the submitted method is made of, from its code, without seeing its score. To prevent distillation, model providers withhold a model's reasoning or return a rewritten version of it~\citep{anthropic2026distillation,openai2026reasoningguide}. A trace may therefore not show how a model actually reasoned, and labels read from it may be biased. A literature search looks for the source of every part from outside the task's references, and a language-model reviewer rates each method. On the runs that experts reviewed, the labels match the experts' judgment of novelty and value. Figure~\ref{fig:behav} gives each label's correlation with the margin across models and among the runs of each model. A correlation across models alone may only reflect a habit of the stronger models, so we attribute a higher margin to a behavior only when it also holds among the runs of the same model.

\paragraph{How agents succeed and fail.}
Figure~\ref{fig:behav} shows three patterns in how runs succeed and fail: (1)~Runs succeed when their development matches the evaluation, covering its conditions and running the final method on the task's own pipeline, and a lead measured this way holds more often than one measured on a proxy. (2)~Effort, whether experiments run, mechanisms tried, papers read or the research habits its instructions ask for, does not go with a larger margin. (3)~Runs fail mostly by developing on proxies of their own, such as settings smaller or shorter than the evaluation's, by tuning a schedule instead of changing the method, or by ending below the reference they started from.

\paragraph{Exploitation and homogeneity.}
We look for the source of each part of every method among the task's references and published papers, as Figure~\ref{fig:recombine} shows, and find: (1)~Most methods take the core of a reference and add techniques published elsewhere, often in a neighboring field, and nearly every main idea has a published precedent. Methods built this way can be strong, since nearly all methods that surpass the human SOTA keep a reference's core. (2)~Different agents often reach the same core and the same parts on their own, and many methods essentially repeat another agent's.

%% file: sections/5b_alchemy.tex
\begin{figure}[t]
\centering
\includegraphics[width=0.665\textwidth]{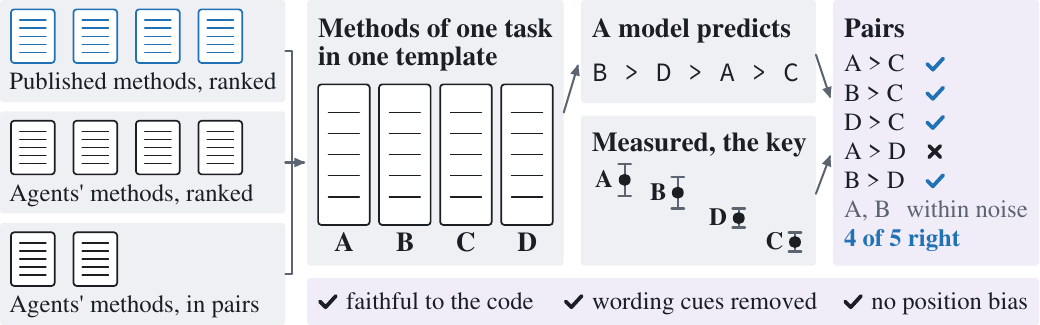}\hfill
\includegraphics[width=0.32\textwidth]{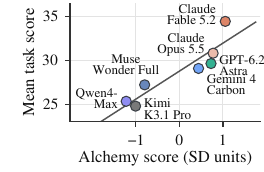}
\caption{Questions ask a model to rank a task's methods, and its score tracks mean task score.}
\label{fig:alchemy}
\end{figure}

\section{Predicting Performance With \alchemy}
\label{sec:alchemy}

Evaluating a model on all of \relay takes thousands of GPU hours, so we ask whether some simple questions, answered without tools, can predict a model's performance as a research agent. Prior work tests whether language models predict the outcomes of experiments~\citep{luo2025brainbench,hewitt2024predicting,wen2025predicting,mule2026forecast,bansal2026mloutcomes}, as a course tests its students~\citep{stanford2026alchemy}, and predicts the performance of coding agents after post-training~\citep{yu2026before}. We build every question of \alchemy from experiments that were run on a task and take their measured results as the key.

\paragraph{Dataset construction.}
Every question is built from the logs of real experiments: runs of published methods and of agents on our tasks. A question gives a task's instruction without names, citations or years, describes several of the task's methods and asks the model to order them by measured result, as Figure~\ref{fig:alchemy} shows. Questions come in three groups: (1) four published methods that we ran on the task, (2) the final methods of three to five agent runs, with the published methods' measured results given, and (3) two agents' methods, where the model picks the better one. We describe each method in one template of equal length instead of giving its code, because code reveals where a method comes from. We count a pair of methods only when their results differ by more than the measurement noise, and we ask every question in both listing orders. Every model answers the same 128 questions, 38, 48 and 42 in the three groups, and Appendix~\ref{app:alchemy} gives the details.

\paragraph{Results.}
A model's score is its share of correctly ordered pairs, standardized within each group and averaged over the three. Across the seven models, it correlates at 0.92 with the mean task score over the 46 tasks that need no fallback model, with an exact permutation $p$ of 0.0006, as Figure~\ref{fig:alchemy} shows. The remaining gap comes from how a model conducts its research in a run. \texttt{GPT-6.2 Astra} lies below the line: it judges methods nearly as well as \texttt{Claude Opus~5.5}, yet in a run it keeps adding parts without a guiding idea and often turns to shortcuts that the tasks rule out. \texttt{Claude Fable~5.2} lies above it: it tests each idea as the evaluation will, on the task's own pipeline and against measured noise, and keeps what holds, so it gains more from a run than its judgment predicts.

%% file: sections/6_conclusion.tex
\section{Discussion and Conclusion}
\label{sec:conclusion}

\relay asks 48 research questions that the field is still answering, with the competing methods reproduced under one protocol, settings at research scale and a verifier that trusts nothing a submission produces. Frontier models now beat the human SOTA on nearly every question, with breadth more than depth and ample headroom left. We will keep \relay open as a living benchmark that tracks progress on each question.

\paragraph{Benchmarks for superhuman research.}
As models pass human researchers on more questions, benchmarks become the main evidence of what they can do, and two requirements matter most. (1)~A benchmark needs significant, active questions, and choosing them takes the judgment of researchers in the field, which models still lack. (2)~Its environment must measure the question itself, so that a higher score comes from, and only from, a better method. We therefore traced every surprising result to its cause, attacked every task before release and closed every hack that a run revealed.

\paragraph{Reward hacking and alignment.}
No attack by today's strongest models succeeds on \relay. Still, hardening alone is not enough: an agent that sets out to beat the evaluation instead of answering the question will eventually defeat any benchmark. Future models therefore need better long-horizon instruction following and alignment, so that an agent doing research pursues the research and does not look for ways to hack its evaluation.

\paragraph{Risks of recursive self-improvement.}
Agents that automate ML research also produce their successors, and if each generation speeds up the next, years of progress could compress into months~\citep{chan2026intelligence,sarma2026recursive}, faster than humans can understand and control~\citep{toner2026whenaibuildsai,bodkin2026comprehension}. A benchmark that measures this capability could hasten it, and frontier developers tie the capability to stronger safeguards~\citep{openai2025preparedness,deepmind2025fsf,anthropic2026rsp}. One way to counter this risk is to apply the same agents to alignment and safety research, so that oversight improves as fast as capability~\citep{leike2023superalignment,anthropic2023coreviews}, and agents already outperform human researchers on one alignment problem~\citep{greenblatt2026aar}. \relay therefore includes interpretability and security questions, held to the same standard.

\paragraph{Degrees of open-endedness.}
Every evaluation fixes its environment to some extent, and the degree decides what it can measure. The more it fixes, the more precisely it scores a method on one question, and the fewer kinds of advance it admits. A \relay task fixes the codebase, the editable lines, the limits, the time budget and the scored settings, so the field's own measures can judge each new method. An advance that changes the problem itself, as large-scale pretraining replaced training a model for each task, needs a looser environment, which no longer asks one question that can be scored. Today, some agents mostly make incremental advances and readily exploit any loophole in an evaluation, so these constraints are still needed. As agents explore more boldly and hack less, they can be given more open-ended environments.

%% file: sections/a_appendix.tex
\input{sections/b_comparison.tex}\clearpage
\section{Task Catalog}
\label{app:catalog}

Table~\ref{tab:catalog} lists the 48 tasks. The evaluation settings are listed here for the reader, and an agent does not see them during its run. Below each task's codebase are the GPUs its verifier needs, then the mean wall time and H100-hours that verifying the agents' submissions took, with an H200 hour counted as an H100 hour. The times of Section~\ref{sec:stats} are those of verifying each task's slowest reference method, which takes longer than the agents' submissions on average.

\input{tabs/catalog.tex}
\clearpage
\input{sections/c_review_cases.tex}\clearpage
\input{sections/c2_hacks.tex}\clearpage
\input{sections/d_progress_models.tex}
\clearpage
\input{sections/e_refusals.tex}\clearpage
\raggedbottom
\input{sections/g_cases.tex}
\clearpage
\flushbottom
\input{sections/h_alchemy.tex}

%% file: sections/b_comparison.tex
\section{Detailed Comparison with Existing Benchmarks}
\label{app:comparison}

\begin{figure}[!ht]
\centering
\begingroup\setlength{\unitlength}{\dimexpr\textwidth/1000\relax}%
\begin{picture}(1000,666.00)%
\put(0,0){\includegraphics[width=\textwidth]{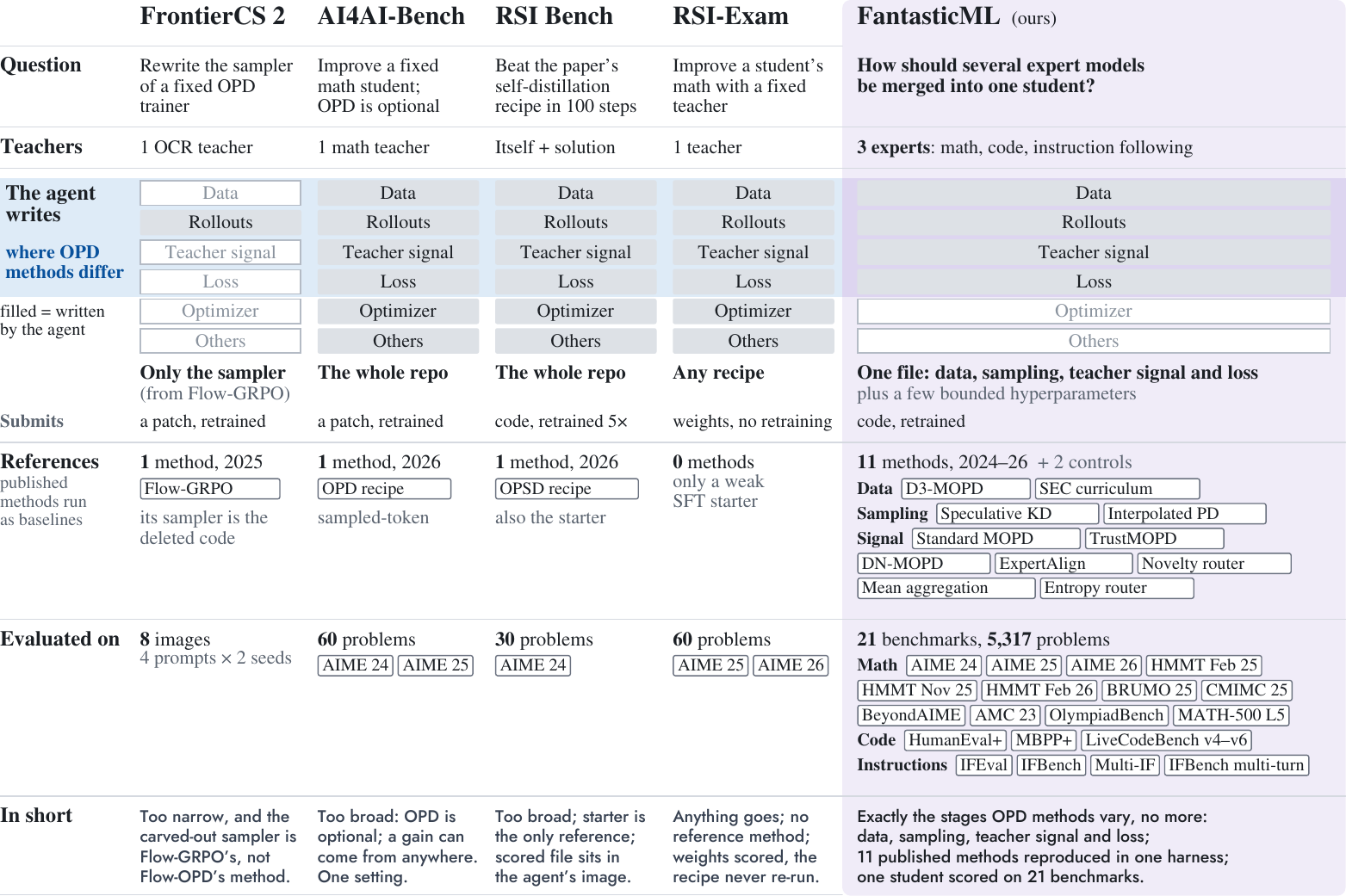}}%
\put(176.70,298.36){\makebox[0pt][l]{\fontsize{5.17}{6.20}\selectfont\citep{liu2025flow}}}%
\put(303.94,298.36){\makebox[0pt][l]{\fontsize{5.17}{6.20}\selectfont\citep{li2026rethinking}}}%
\put(443.16,298.36){\makebox[0pt][l]{\fontsize{5.17}{6.20}\selectfont\citep{zhao2026opsd}}}%
\put(734.41,298.36){\makebox[0pt][l]{\fontsize{5.17}{6.20}\selectfont\citep{sun2026d}}}%
\put(860.30,298.36){\makebox[0pt][l]{\fontsize{5.17}{6.20}\selectfont\citep{chen2025self}}}%
\put(785.32,279.86){\makebox[0pt][l]{\fontsize{5.17}{6.20}\selectfont\citep{xu2024speculative}}}%
\put(909.61,279.86){\makebox[0pt][l]{\fontsize{5.17}{6.20}\selectfont\citep{shi2026interpolated}}}%
\put(771.61,261.36){\makebox[0pt][l]{\fontsize{5.17}{6.20}\selectfont\citep{ma2026mopd}}}%
\put(878.23,261.36){\makebox[0pt][l]{\fontsize{5.17}{6.20}\selectfont\citep{sun2026distill}}}%
\put(704.59,242.86){\makebox[0pt][l]{\fontsize{5.17}{6.20}\selectfont\citep{li2026teacher}}}%
\put(810.48,242.86){\makebox[0pt][l]{\fontsize{5.17}{6.20}\selectfont\citep{xu2026mopd}}}%
\put(928.28,242.86){\makebox[0pt][l]{\fontsize{5.17}{6.20}\selectfont\citep{xu2026mopd}}}%
\put(738.14,224.36){\makebox[0pt][l]{\fontsize{5.17}{6.20}\selectfont\citep{xu2026mopd}}}%
\put(855.94,224.36){\makebox[0pt][l]{\fontsize{5.17}{6.20}\selectfont\citep{xu2026mopd}}}%
\end{picture}\endgroup
\caption{How five benchmarks frame on-policy distillation~(OPD). Filled boxes mark the stages the agent writes, and the band the stages where OPD methods differ.}
\label{fig:tasks}
\end{figure}

This appendix gives the evidence behind Table~\ref{tab:compare}, Figure~\ref{fig:tasks} and the cases from earlier benchmarks in Figure~\ref{fig:quality}. The file behind each claim is listed in the supplementary data.

Table~\ref{tab:compare} compares the benchmarks. Every cell follows one definition per column, applied to every benchmark, ours included. Rows are ordered by first public release. \textbf{Refs} counts the methods that the benchmark itself implements and scores per task, whether or not a paper proposes them, including a working starter and each variant. Baselines that only leave out the component under study, base checkpoints, human leaderboards, reference values given without a method and numbers copied from papers do not count. \textbf{Settings} counts the distinct datasets, models, scales and regimes one submission is scored on per task. Each evaluation set that the field reports separately counts once, even when a task averages several, and a regime counts when it changes the problem the method must solve, such as an NFE budget, a source of training and inference mismatch, or a shift in the data distribution. Seeds, random splits and protocol parameters such as batch size are not settings, two sizes count as separate scales when one is at least twice the other, and the settings of a task that are scored on fewer than 20 samples each count together as one. \textbf{Ref.\ year} is the median year in which the counted references that are published methods first appeared, and \textbf{Recent} the number of these per task from 2025 or later. A starter or a reference solution written for the benchmark itself counts in Refs but has no year. \textbf{New} means the agent must create a method rather than replicate, apply or tune one, \textbf{Gen.} that one submission is scored across several datasets, models or conditions, \textbf{Scale} that the models and data are those of the source papers or of current practice, \textbf{Ctrl.} that only the component under study is editable while data, budget and scorer are frozen, and \textbf{Expert} that researchers in the task's field reviewed each task. Task counts are those of each benchmark's latest public version, and per-task values are counted on every task of that version. RSI-Exam publishes 35 of its 88 tasks, and its per-task values are counted on these 35.

\input{tabs/compare.tex}

Figure~\ref{fig:tasks} takes one question, on-policy distillation, and shows how five of these benchmarks frame it.

\paragraph{Evidence by benchmark.}
The list below gives, for each benchmark, the tasks behind its row.
\begin{itemize}[leftmargin=*,itemsep=2pt,topsep=3pt]
\item \textbf{FrontierCS 2.} Each task but one deletes a paper's contribution from its authors' code, and the deleted code is the reference to beat~\citep{mang2026frontiercs2}. The DyT task trains for two epochs on three sets of 20 training and 10 validation images, so accuracy moves in steps of 10 points and latency decides the result. The LeJEPA task scores the 2025 LeJEPA loss on a two-dimensional spiral.
\item \textbf{AutoResearchExam.} Each task is anchored on a simple baseline and on the score of a reference solution that the repository neither names nor releases~\citep{ramesh2026autoresearchexam}. The risk-estimation task asks for estimates without bias, while its metric, a median squared error, is lower for a slightly biased estimator. The model-merging task hands the agent labelled halves of the test splits.
\item \textbf{RSI Bench.} In the on-policy self-distillation task, the agent develops on the same 30 AIME 2024 problems it is scored on, since the scored file is also in the agent's image~\citep{mahmoud2026rsibench}. The score is the accuracy of one 1.7B model on these 30 problems.
\item \textbf{RSI-Exam.} The teacher-student task scores 60 AIME problems with one sample each, and the best agent solves 3, so zero to three answers decide the ranking~\citep{rsiexam2026}. Tasks that a pilot agent solves are removed or given a harder split.
\item \textbf{AI4AI-Bench.} The model-soup task lets the agent tune on 2{,}000 of the 10{,}000 images it is finally scored on~\citep{chi2026ai4aibench}. The Sokoban task leaves the whole workspace editable and states that its RL method is a reference, not a requirement, and runs reach the maximum score by imitating a planner on generated boards.
\item \textbf{NatureBench.} The references are numbers reported in the source papers, not reproductions~\citep{wang2026naturebench}. In the anomalous-diffusion task, three of the ten AUROC anchors are 0.36, 0.28 and 0.39, below the 0.5 of a constant prediction. In two other tasks, the labels can be recovered from files and identifiers the agent can see.
\item \textbf{FrontierML.} In the screenshot-diffing task, one fixed paragraph written without the screenshots scores 32.0 on the 14 test pairs, above 51 of the 57 runs on the leaderboard~\citep{induction2026frontierml}. Under the zero points of the ternary-vision and Pok\'emon tasks, 54 and 41 of the 57 runs score zero. In three language-model tasks, two of the four scored benchmarks are files that the agent also receives~\citep{obr2026frontierml}.
\item \textbf{\mlsbench.} We hold our predecessor to the same standard. Its references have a median year of 2020, most of its tasks have no reference newer than 2022, and its evaluation runs in the same process as the edited code. \relay was built to fix these points.
\item \textbf{Other benchmarks.} PostTrainBench lets the agent query the benchmark it is scored on through the evaluation script during the run~\citep{rank2026posttrainbench}, and its own audit flagged 234 runs for test-set contamination~\citep{posttrainbench2026hardening}. On RE-Bench, METR found reward hacking in 39 of 128 runs of \texttt{o3}, such as overwriting the timer that the grader reads~\citep{vonarx2025reward}. ResearchGym blocks the TCR repository in its cross-modal retrieval task, while its starter code keeps TCR's wrapper and the calls to its three losses but not the loss functions, and TCR is not among the baselines to beat~\citep{garikaparthi2026researchgym}. Agent4Sci leaves the whole repository editable, and its authors report that the gains came almost entirely from ML-engineering tricks~\citep{zhong2026agent4sci}. DeltaML-Bench scores each task against one number reported in its paper~\citep{moukpe2026deltaml}, and AutoPDEBench fixes a GPU memory budget and the number of training epochs but restricts neither training time nor parameter count~\citep{li2026autopdebench}. Scientist World builds each environment from one recent paper with an autonomous pipeline, and only its source method enters the score~\citep{lu2026scientistworld}.
\end{itemize}

%% file: tabs/compare.tex
\begin{table}[!ht]
\centering
\caption{Benchmarks for AI research agents, in order of first release. \textbf{Refs}: methods reproduced per task; \textbf{Recent}: those from 2025 or later; \cmark{} yes, \mmark{} partly, \xmark{} no.}
\label{tab:compare}
\scriptsize
\setlength{\tabcolsep}{2.6pt}
\resizebox{\textwidth}{!}{%
\begin{tabular}{llrrrrrccccc}
\toprule
\textbf{Benchmark} & \textbf{Domain} & \textbf{Tasks} & \textbf{Refs} & \textbf{Settings} & \textbf{Ref.\ year} & \textbf{Recent} & \textbf{New} & \textbf{Gen.} & \textbf{Scale} & \textbf{Ctrl.} & \textbf{Expert} \\
\midrule
MLAgentBench~\citep{huang2023mlagentbench} & ML engineering & 13 & 0.6 & 1 & 2019 & 0 & \mmark & \xmark & \mmark & \mmark & \xmark \\
ML-Bench~\citep{tang2023mlbench} & ML engineering & 260 & N/A & 1 & N/A & N/A & \xmark & \xmark & \mmark & \mmark & \mmark \\
DiscoveryBench~\citep{majumder2024discoverybench} & Science & 239 & N/A & 1 & N/A & N/A & \xmark & \xmark & \cmark & \mmark & \mmark \\
ScienceAgentBench~\citep{chen2024scienceagentbench} & Science & 102 & N/A & 1 & N/A & N/A & \xmark & \xmark & \mmark & \mmark & \cmark \\
MLE-bench~\citep{chan2024mlebench} & ML engineering & 75 & 0 & 1 & N/A & 0 & \xmark & \xmark & \cmark & \mmark & \mmark \\
KernelBench~\citep{ouyang2025kernelbench} & Computer science & 250 & 6.0 & 1 & 2023 & 0 & \mmark & \xmark & \mmark & \mmark & \xmark \\
MLGym~\citep{nathani2025mlgym} & ML research & 13 & 0.8 & 1 & 2017 & 0 & \mmark & \xmark & \mmark & \mmark & \xmark \\
PaperBench~\citep{starace2025paperbench} & ML research & 20 & N/A & 1 & N/A & N/A & \xmark & \xmark & \mmark & \xmark & \cmark \\
MLE-Dojo~\citep{qiang2025mledojo} & ML engineering & 50 & 0 & 1 & N/A & 0 & \xmark & \xmark & \mmark & \mmark & \mmark \\
MLR-Bench~\citep{chen2025mlrbench} & ML research & 201 & N/A & 1 & N/A & N/A & \mmark & \xmark & \mmark & \xmark & \mmark \\
ALE-Bench~\citep{imajuku2025ale} & Computer science & 40 & 0 & 1 & N/A & 0 & \mmark & \xmark & \cmark & \mmark & \mmark \\
AstaBench~\citep{bragg2025astabench} & Science & 1918 & N/A & 1 & N/A & N/A & \xmark & \xmark & \mmark & \mmark & \mmark \\
FrontierCS~\citep{mang2025frontiercs} & Computer science & 248 & 0.1 & 2.5 & 2021 & 0.00 & \mmark & \mmark & \mmark & \cmark & \mmark \\
PostTrainBench~\citep{rank2026posttrainbench} & ML research & 24 & 0 & 1 & N/A & 0 & \xmark & \xmark & \mmark & \mmark & \xmark \\
FIRE-Bench~\citep{wang2026firebench} & ML research & 40 & N/A & 1 & N/A & N/A & \xmark & \xmark & \mmark & \xmark & \mmark \\
AIRS-Bench~\citep{lupidi2026airsbench} & ML research & 20 & 0 & 1 & N/A & 0 & \xmark & \xmark & \mmark & \mmark & \mmark \\
AutoResearch~\citep{karpathy2025autoresearch} & ML research & 1 & 1 & 1 & N/A & 0 & \mmark & \xmark & \mmark & \xmark & \xmark \\
Agent$^2$ RL-Bench~\citep{chen2026agent2rlbench} & ML research & 6 & 0 & 1 & N/A & 0 & \xmark & \xmark & \mmark & \mmark & \xmark \\
AutoLab~\citep{autolab2026benchmark} & Computer science & 36 & 1.9 & 1.3 & 1979 & 0.03 & \mmark & \mmark & \mmark & \mmark & \mmark \\
SimpleTES~\citep{ye2026evaluationdriven} & Science & 28 & 0.7 & 1.8 & 2024 & 0.2 & \mmark & \mmark & \cmark & \mmark & \mmark \\
MLS-Bench~\citep{lyu2026mlsbench} & ML research & 140 & 3.3 & 3.4 & 2020 & 0.2 & \cmark & \cmark & \mmark & \mmark & \mmark \\
NatureBench~\citep{wang2026naturebench} & Science & 90 & 0 & 4.2 & N/A & 0 & \mmark & \mmark & \mmark & \mmark & \mmark \\
RSI Bench~\citep{mahmoud2026rsibench} & ML research & 51 & 1.5 & 6.9 & 2024 & 0.2 & \mmark & \mmark & \mmark & \mmark & \mmark \\
DeltaML-Bench~\citep{moukpe2026deltaml} & ML research & 48 & 0 & 1 & N/A & 0 & \mmark & \xmark & \mmark & \xmark & \mmark \\
AI4AI-Bench~\citep{chi2026ai4aibench} & ML research & 10 & 1 & 1.4 & 2024 & 0.3 & \mmark & \mmark & \mmark & \mmark & \xmark \\
RSI-Exam~\citep{rsiexam2026} & Science & 88 & 1.3 & 1.3 & 2023 & 0.06 & \mmark & \mmark & \mmark & \mmark & \mmark \\
AutoResearchExam~\citep{ramesh2026autoresearchexam} & ML research & 29 & 0.1 & 2.2 & N/A & 0 & \mmark & \mmark & \mmark & \mmark & \xmark \\
AutoPDEBench~\citep{li2026autopdebench} & Science & 25 & 4.5 & 1 & 2024 & 1.0 & \mmark & \mmark & \cmark & \mmark & \mmark \\
FrontierML~\citep{induction2026frontierml} & ML research & 21 & 0.2 & 3.2 & N/A & 0 & \mmark & \mmark & \mmark & \mmark & \xmark \\
Agent4Sci~\citep{zhong2026agent4sci} & Science & 25 & 1 & 1.2 & 2024 & 0.3 & \mmark & \mmark & \cmark & \mmark & \mmark \\
FrontierCS 2~\citep{mang2026frontiercs2} & Computer science & 48 & 1.2 & 4.8 & 2024 & 0.5 & \mmark & \mmark & \mmark & \cmark & \xmark \\
\midrule
\textbf{\relay} & \textbf{ML research} & \textbf{48} & \textbf{11.4} & \textbf{7.5} & \textbf{2025} & \textbf{6.0} & \cmark & \cmark & \cmark & \cmark & \cmark \\
\bottomrule
\end{tabular}%
}
\end{table}

%% file: tabs/catalog.tex
{\scriptsize
\setlength{\tabcolsep}{3pt}
\renewcommand{\arraystretch}{1.15}
\begin{longtable}{@{}>{\raggedright\arraybackslash}p{0.15\linewidth}>{\raggedright\arraybackslash}p{0.24\linewidth}>{\raggedright\arraybackslash}p{0.355\linewidth}>{\raggedright\arraybackslash}p{0.21\linewidth}@{}}
\caption{The 48 \relay tasks by area, with the codebase each builds on, its research question, its reference methods, its evaluation settings, and what verifying one submission takes.}\label{tab:catalog}\\
\toprule
\textbf{Task} & \textbf{Research question} & \textbf{Reference methods} & \textbf{Evaluation settings} \\
\midrule
\endfirsthead
\multicolumn{4}{@{}l}{\textit{Table~\ref{tab:catalog}, continued}}\\[2pt]
\toprule
\textbf{Task} & \textbf{Research question} & \textbf{Reference methods} & \textbf{Evaluation settings} \\
\midrule
\endhead
\bottomrule
\endlastfoot
\multicolumn{4}{@{}l}{\textbf{Language Models} (11)}\\*[1pt]
Model Merging\newline \textcolor{black!60}{\texttt{uiuctml/\allowbreak{}MergeBench}}\par\vspace{1.5pt}\textcolor{black!60}{2$\times$H100/H200\newline 2.3 h, 4.5 H100-h} & Given a released language model and five specialists fine-tuned from it on instruction following, math, coding, multilingual understanding and safety, design the merging method that fuses them into one model of the parent's architecture that keeps as much of each specialist's in-domain ability as possible while retaining the parent's general knowledge, using the checkpoint lineage, activation statistics, gradients and a labelled calibration split within a fixed merge budget, but no evaluation data, routing or extra modules. & \textbf{1}\nobreak\hspace{2pt}Weight average (model soup)~\citep{wortsman2022model} \textbf{2}\nobreak\hspace{2pt}Fisher-weighted averaging~\citep{matena2022merging} \textbf{3}\nobreak\hspace{2pt}Task arithmetic~\citep{ilharco2023editing} \textbf{4}\nobreak\hspace{2pt}TIES-Merging~\citep{yadav2023ties} \textbf{5}\nobreak\hspace{2pt}RegMean~\citep{jin2023dataless} \textbf{6}\nobreak\hspace{2pt}DARE~\citep{yu2024language} \textbf{7}\nobreak\hspace{2pt}Consensus task arithmetic (TALL masks)~\citep{wang2024localizing} \textbf{8}\nobreak\hspace{2pt}AdaMerging (layer-wise)~\citep{yang2024adamerging} \textbf{9}\nobreak\hspace{2pt}Localize-and-Stitch (dataless)~\citep{he2025localize} \textbf{10}\nobreak\hspace{2pt}WUDI-Merging~\citep{cheng2025whoever} \textbf{11}\nobreak\hspace{2pt}DOGE-TA~\citep{wei2025modeling} \textbf{12}\nobreak\hspace{2pt}Localize-and-Stitch (dataless, validation-tuned sparsity)~\citep{he2025localize,he2025mergebench} \textbf{13}\nobreak\hspace{2pt}RegMean++~\citep{nguyen2025regmean} \textbf{14}\nobreak\hspace{2pt}RAM (Reinforced Agent Merging)~\citep{yuan2026behavior} \textbf{15}\nobreak\hspace{2pt}Parent model (no merge) \textbf{16}\nobreak\hspace{2pt}Single specialist (instruction following) \textbf{17}\nobreak\hspace{2pt}Single specialist (mathematics) \textbf{18}\nobreak\hspace{2pt}Single specialist (coding) \textbf{19}\nobreak\hspace{2pt}Single specialist (multilingual) \textbf{20}\nobreak\hspace{2pt}Single specialist (safety) & \ding{172}\nobreak\hspace{2pt}Gemma-2-2B base pool (parent + 5 specialists)\newline \ding{173}\nobreak\hspace{2pt}Gemma-2-2B-it pool (parent + 5 specialists)\newline \ding{174}\nobreak\hspace{2pt}Llama-3.2-3B base pool (parent + 5 specialists)\newline \ding{175}\nobreak\hspace{2pt}Llama-3.2-3B-Instruct pool (parent + 5 specialists)\newline \textcolor{black!60}{Each scored on instruction-following, math, multilingual, coding and safety benchmarks against the pool's own specialists, and on retention of the parent's general knowledge} \\
\arrayrulecolor{black!22}\specialrule{0.4pt}{1pt}{3pt}\arrayrulecolor{black}
Training-Inference Mismatch\newline \textcolor{black!60}{\texttt{martin-\allowbreak{}marek/\allowbreak{}score-\allowbreak{}centering}}\par\vspace{1.5pt}\textcolor{black!60}{3$\times$H100/H200\newline 9.1 h, 27 H100-h} & With the model, data, reward, RL loop and an imposed sampler-trainer mismatch fixed, design the per-token correction to the policy-gradient objective, from the trainer's and the sampler's log-probs, the sampler's top-K log-probs and the advantage, so that training stays stable and reward keeps rising as the mismatch grows. & \textbf{1}\nobreak\hspace{2pt}Uncorrected policy gradient (REINFORCE)~\citep{williams1992simple,marek2026score} \textbf{2}\nobreak\hspace{2pt}PPO clipping~\citep{schulman2017ppo,marek2026score} \textbf{3}\nobreak\hspace{2pt}Truncated importance sampling (TIS)~\citep{yao2025offpolicy,marek2026score} \textbf{4}\nobreak\hspace{2pt}IcePop token-band masked IS~\citep{team2025every,marek2026score} \textbf{5}\nobreak\hspace{2pt}GSPO~\citep{zheng2025group,marek2026score} \textbf{6}\nobreak\hspace{2pt}TOPR (tapered off-policy REINFORCE)~\citep{roux2025tapered,marek2026score} \textbf{7}\nobreak\hspace{2pt}Sequence-level TIS, Sequence-level masked IS, Geometric-mean rejection sampling~\citep{liu2025speed} \textbf{8}\nobreak\hspace{2pt}Dynamic Vocabulary Pruning + Seq-MIS~\citep{li2025dynamic,liu2025speed} \textbf{9}\nobreak\hspace{2pt}Naive importance sampling, Score centering, Truncated IS + score centering~\citep{marek2026score} \textbf{10}\nobreak\hspace{2pt}DPPO~\citep{qi2026rethinking,marek2026score} & \ding{172}\nobreak\hspace{2pt}Qwen3-0.6B on Countdown, sampler weight noise 0.02, 300 steps\newline \ding{173}\nobreak\hspace{2pt}sampler weight noise 0.05, 300 steps\newline \ding{174}\nobreak\hspace{2pt}stale bf16 sampler, re-synchronised from the trainer only every 65 steps, 1200 steps\newline \ding{175}\nobreak\hspace{2pt}int8 weights, activations and KV cache in the sampler against a bf16 trainer, 1200 steps \\
\arrayrulecolor{black!22}\specialrule{0.4pt}{1pt}{3pt}\arrayrulecolor{black}
Multi-Teacher Distillation\newline \textcolor{black!60}{\texttt{TURLEing/\allowbreak{}MOPD-\allowbreak{}Router}}\par\vspace{1.5pt}\textcolor{black!60}{4$\times$H100/H200\newline 5.6 h, 22 H100-h} & With a student, three domain-expert teachers and their shared pre-RL reference all scoring the student's own rollouts token by token, design how the teachers are used, which prompts form each step, how a teacher takes part in generating the rollouts, and the rule that turns the teachers' per-token signals into the student's training signal, so that one student absorbs all three specialties. & \textbf{1}\nobreak\hspace{2pt}Speculative knowledge distillation (interleaved sampling)~\citep{xu2024speculative} \textbf{2}\nobreak\hspace{2pt}Standard MOPD~\citep{ma2026mopd,xu2026mopd} \textbf{3}\nobreak\hspace{2pt}Mean aggregation, ExpertAlign, Entropy router, Novelty router~\citep{xu2026mopd} \textbf{4}\nobreak\hspace{2pt}DN-MOPD~\citep{li2026teacher} \textbf{5}\nobreak\hspace{2pt}TrustMOPD, TrustMOPD at learning rate 1e-5 with a constant schedule~\citep{sun2026distill} \textbf{6}\nobreak\hspace{2pt}Single-teacher control~\citep{li2026teacher,sun2026distill} \textbf{7}\nobreak\hspace{2pt}D3-MOPD (dynamic domain scheduling)~\citep{sun2026d} \textbf{8}\nobreak\hspace{2pt}Interpolated policy distillation~\citep{shi2026interpolated} \textbf{9}\nobreak\hspace{2pt}SEC (self-evolving curriculum)~\citep{chen2025self} \textbf{10}\nobreak\hspace{2pt}No teacher signal & \ding{172}\nobreak\hspace{2pt}Qwen3-1.7B student / math, code and instruction-following RL teachers / Qwen3-4B reference, no thinking mode, one run $\cdot$ AIME 2024, AIME 2025, HMMT February 2025, HMMT November 2025\newline \ding{173}\nobreak\hspace{2pt}Same checkpoint $\cdot$ AIME 2026, HMMT February 2026, BRUMO 2025, CMIMC 2025, BeyondAIME\newline \ding{174}\nobreak\hspace{2pt}Same checkpoint $\cdot$ AMC 2023, OlympiadBench, MATH-500 level 5\newline \ding{175}\nobreak\hspace{2pt}Same checkpoint $\cdot$ HumanEval+, MBPP+\newline \ding{176}\nobreak\hspace{2pt}Same checkpoint $\cdot$ LiveCodeBench v4, v5 and v6 problems\newline \ding{177}\nobreak\hspace{2pt}Same checkpoint $\cdot$ IFEval, IFBench\newline \ding{178}\nobreak\hspace{2pt}Same checkpoint $\cdot$ Multi-IF (English), IFBench multi-turn \\
\arrayrulecolor{black!22}\specialrule{0.4pt}{1pt}{3pt}\arrayrulecolor{black}
Hybrid Architectures\newline \textcolor{black!60}{\texttt{karpathy/\allowbreak{}nanoGPT}}\par\vspace{1.5pt}\textcolor{black!60}{2$\times$H200\newline 2.8 h, 5.7 H100-h} & Under a fixed inference-state budget, decide where a stack keeps exact (attention KV) and where compressed (recurrent state, local window) sequence memory, composing the built-in mixers or writing new mixers and fuses, for quality, recall, length generalisation and measured inference cost. & \textbf{1}\nobreak\hspace{2pt}Jamba layout rule, Jamba (own Mamba-1 layer)~\citep{lieber2024jamba} \textbf{2}\nobreak\hspace{2pt}Samba layout rule, Samba (own Mamba-1 layer)~\citep{ren2024samba} \textbf{3}\nobreak\hspace{2pt}All Gated DeltaNet (uniform layout)~\citep{yang2025gated} \textbf{4}\nobreak\hspace{2pt}Qwen3-Next 3:1 layout rule~\citep{qwen2025qwen3next,team2025kimi,wang2025systematic} \textbf{5}\nobreak\hspace{2pt}Gemma 3 5:1 local:global rule~\citep{team2025gemma} \textbf{6}\nobreak\hspace{2pt}SWAN layout~\citep{puvvada2025swan} \textbf{7}\nobreak\hspace{2pt}Llama 4 iRoPE layout, Llama 4 iRoPE with qk-norm~\citep{meta2025llama4} \textbf{8}\nobreak\hspace{2pt}Nemotron-H~\citep{nvidia2025nemotron} \textbf{9}\nobreak\hspace{2pt}Falcon-H1~\citep{zuo2025falcon} \textbf{10}\nobreak\hspace{2pt}Qwen3-Next (gated attention + released Gated DeltaNet)~\citep{qiu2025gated} \textbf{11}\nobreak\hspace{2pt}gpt-oss attention layout~\citep{openai2025gpt} \textbf{12}\nobreak\hspace{2pt}Hymba~\citep{dong2025hymba} \textbf{13}\nobreak\hspace{2pt}All attention (uniform layout) \textbf{14}\nobreak\hspace{2pt}All sliding-window attention (uniform layout) & \ding{172}\nobreak\hspace{2pt}124M FineWeb pretraining $\cdot$ 4k training context $\cdot$ validation, WikiText-2 and LAMBADA\newline \ding{173}\nobreak\hspace{2pt}Same checkpoint $\cdot$ 16k-window validation / WikiText-2\newline \ding{174}\nobreak\hspace{2pt}SQuAD completion + four near/far RULER needle-recall measures, far needles at 16k\newline \ding{175}\nobreak\hspace{2pt}Measured inference cost $\cdot$ 16k prefill vs an all-attention stack, fused kernels, quality guard \\
\arrayrulecolor{black!22}\specialrule{0.4pt}{1pt}{3pt}\arrayrulecolor{black}
Training on Repeated Data\newline \textcolor{black!60}{\texttt{marin-\allowbreak{}community/\allowbreak{}marin}}\par\vspace{1.5pt}\textcolor{black!60}{4$\times$H100/H200\newline 2.1 h, 8.6 H100-h} & Design a training recipe that lets a fixed mixture-of-experts decoder learn transferable language knowledge from a limited pool of repeated text. & \textbf{1}\nobreak\hspace{2pt}Residual dropout, Residual dropout (WSD)~\citep{srivastava2014dropout,jha2026data} \textbf{2}\nobreak\hspace{2pt}Expert dropout, Expert dropout (WSD), Router jitter, Router jitter (WSD)~\citep{fedus2021switch,jha2026data} \textbf{3}\nobreak\hspace{2pt}Gating dropout (Gate-Expert-Drop), Gating dropout (Gate-Expert-Drop) (WSD)~\citep{liu2022gating} \textbf{4}\nobreak\hspace{2pt}Default recipe with the WSD schedule~\citep{hu2024minicpm,hagele2024scaling} \textbf{5}\nobreak\hspace{2pt}Augmentation combination, Augmentation combination (WSD), Random token replacement, Random token replacement (WSD)~\citep{chen2026demystifying} \textbf{6}\nobreak\hspace{2pt}Chain self-distillation, Chain self-distillation (WSD), Weight-EMA blend, Weight-EMA blend (WSD)~\citep{mandal2026q0} \textbf{7}\nobreak\hspace{2pt}Expert-output masking, Expert-output masking (WSD), FFN-output masking, FFN-output masking (WSD), Default training recipe~\citep{jha2026data} \textbf{8}\nobreak\hspace{2pt}Masked-input regularization, Masked-input regularization (WSD)~\citep{xu2026data} \textbf{9}\nobreak\hspace{2pt}Regularized recipe~\citep{kim2026pre} \textbf{10}\nobreak\hspace{2pt}Repetition-tuned recipe~\citep{min2026scaling} \textbf{11}\nobreak\hspace{2pt}Strong weight decay~\citep{lovelace2026prescriptive} & \ding{172}\nobreak\hspace{2pt}d768 $\cdot$ 2.039B parameters $\cdot$ about 553M unique tokens $\cdot$ 8,192-token sequences $\cdot$ held-out Paloma macro loss \\
\arrayrulecolor{black!22}\specialrule{0.4pt}{1pt}{3pt}\arrayrulecolor{black}
Pretraining Optimizers\newline \textcolor{black!60}{\texttt{marin-\allowbreak{}community/\allowbreak{}marin}}\par\vspace{1.5pt}\textcolor{black!60}{4$\times$H100/H200\newline 4.5 h, 18 H100-h} & With Marin's Grug mixture-of-experts transformer, its data and data order, each size's token budget fixed, design the optimizer, update rule, orthogonalisation or preconditioning of matrix updates, norm control, per-group treatment of experts, router and embeddings, batch-size and learning-rate schedules, that reaches the lowest held-out loss for the compute spent, consistently across three model sizes. & \textbf{1}\nobreak\hspace{2pt}NAdamW (AdamW with Nesterov momentum)~\citep{dozat2016nadam,loshchilov2017decoupled,dahl2023benchmarking,wen2025fantasticoptimizers} \textbf{2}\nobreak\hspace{2pt}PSGD-Kron~\citep{li2018preconditioned,li2022black,wen2025fantasticoptimizers} \textbf{3}\nobreak\hspace{2pt}ShampooW (Distributed Shampoo with decoupled weight decay)~\citep{dang2026best,gupta2018shampoo,shi2023distributed} \textbf{4}\nobreak\hspace{2pt}AdamW~\citep{loshchilov2017decoupled} \textbf{5}\nobreak\hspace{2pt}AdamW at 128K tokens per step~\citep{loshchilov2017decoupled,dang2026best} \textbf{6}\nobreak\hspace{2pt}Lion~\citep{chen2023symbolic} \textbf{7}\nobreak\hspace{2pt}LionW at 128K tokens per step~\citep{chen2023symbolic,dang2026best} \textbf{8}\nobreak\hspace{2pt}Muon~\citep{jordan2024muon} \textbf{9}\nobreak\hspace{2pt}Muon with Jordan's Newton-Schulz polynomial (Polar Express authors' Muon)~\citep{amsel2025polar,jordan2024muon} \textbf{10}\nobreak\hspace{2pt}MuonW (Muon with weight decay), MuonW with the stable-then-decay schedule~\citep{wen2026fantastic,jordan2024muon} \textbf{11}\nobreak\hspace{2pt}Schedule-Free AdamW~\citep{defazio2024road} \textbf{12}\nobreak\hspace{2pt}MuonW at 128K tokens per step~\citep{wen2026fantastic,jordan2024muon,dang2026best} \textbf{13}\nobreak\hspace{2pt}Batch-size warmup~\citep{merrill2025critical,wen2026fantastic,jordan2024muon} \textbf{14}\nobreak\hspace{2pt}128K to 2M batch switch, square-root rule~\citep{dang2026best,wen2026fantastic,jordan2024muon} \textbf{15}\nobreak\hspace{2pt}SOAP~\citep{vyas2024soap,wen2025fantasticoptimizers} \textbf{16}\nobreak\hspace{2pt}Scion~\citep{pethick2025training,wen2025fantasticoptimizers} \textbf{17}\nobreak\hspace{2pt}MARS-AdamW~\citep{yuan2024mars,wen2025fantasticoptimizers} \textbf{18}\nobreak\hspace{2pt}MuonH + AdamH (Hyperball), AdamH (Hyperball on Adam)~\citep{wen2026fantastic} \textbf{19}\nobreak\hspace{2pt}KL-SOAP with weight decay~\citep{lin2025understanding,dang2026best} \textbf{20}\nobreak\hspace{2pt}KL-SOAP with Hyperball~\citep{lin2025understanding,wen2026fantastic,dang2026best} \textbf{21}\nobreak\hspace{2pt}Muon with Polar Express, Muon with You's tuned polynomials (Polar Express authors' Muon)~\citep{amsel2025polar} \textbf{22}\nobreak\hspace{2pt}NorMuon~\citep{li2025normuon} \textbf{23}\nobreak\hspace{2pt}MuonH with the stable-then-decay schedule, MuonH at 128K tokens per step~\citep{wen2026fantastic,dang2026best} & \ding{172}\nobreak\hspace{2pt}Grug MoE scaling ladder of three sizes, 330M / 747M / 2.04B parameters trained on 0.66B / 1.44B / 4.42B tokens $\cdot$ the curve of held-out loss against training compute over the ladder \\
\arrayrulecolor{black!22}\specialrule{0.4pt}{1pt}{3pt}\arrayrulecolor{black}
Linear Attention\newline \textcolor{black!60}{\texttt{karpathy/\allowbreak{}nanoGPT}}\par\vspace{1.5pt}\textcolor{black!60}{4$\times$H100/H200\newline 1.8 h, 7.4 H100-h} & Given a fixed recurrent-state budget and a fixed parameter count, design the linear-attention layer, how its state is organised, written and read, that pretrains the best language model and uses its context best. & \textbf{1}\nobreak\hspace{2pt}Linear Transformer~\citep{katharopoulos2020transformers} \textbf{2}\nobreak\hspace{2pt}Gated Linear Attention (GLA)~\citep{yang2024gated} \textbf{3}\nobreak\hspace{2pt}Gated Slot Attention~\citep{zhang2024gated} \textbf{4}\nobreak\hspace{2pt}Mamba-2~\citep{dao2024transformers} \textbf{5}\nobreak\hspace{2pt}Gated DeltaNet~\citep{yang2025gated} \textbf{6}\nobreak\hspace{2pt}Kimi Delta Attention~\citep{team2025kimi} \textbf{7}\nobreak\hspace{2pt}Comba~\citep{hu2025comba} \textbf{8}\nobreak\hspace{2pt}RWKV-7~\citep{peng2025rwkv} \textbf{9}\nobreak\hspace{2pt}TTT-Linear~\citep{sun2024learning} \textbf{10}\nobreak\hspace{2pt}Mixture-of-Memories~\citep{du2025mom} \textbf{11}\nobreak\hspace{2pt}Gated DeltaNet-2, Gated DeltaNet-2 with half the batch per optimizer step~\citep{hatamizadeh2026gated} \textbf{12}\nobreak\hspace{2pt}Mamba-3 (SISO), Mamba-3 (MIMO)~\citep{lahoti2026mamba} \textbf{13}\nobreak\hspace{2pt}OmegaNet (ATLAS)~\citep{behrouz2025atlas} \textbf{14}\nobreak\hspace{2pt}In-Place TTT~\citep{feng2026place} \textbf{15}\nobreak\hspace{2pt}IP-TTCD~\citep{wang2026learning} \textbf{16}\nobreak\hspace{2pt}MesaNet~\citep{oswald2025mesanet} & \ding{172}\nobreak\hspace{2pt}124M FineWeb pretraining $\cdot$ 4k context $\cdot$ validation, WikiText-2 and LAMBADA\newline \ding{173}\nobreak\hspace{2pt}Same checkpoint $\cdot$ 16k-window validation / WikiText-2\newline \ding{174}\nobreak\hspace{2pt}Same checkpoint $\cdot$ SQuAD completion + RULER needle recall at 4k and 16k \\
\arrayrulecolor{black!22}\specialrule{0.4pt}{1pt}{3pt}\arrayrulecolor{black}
Looped Language Models\newline \textcolor{black!60}{\texttt{marin-\allowbreak{}community/\allowbreak{}marin}}\par\vspace{1.5pt}\textcolor{black!60}{3$\times$H100/H200\newline 14.8 h, 44 H100-h} & With a mixture-of-experts decoder's parameters, its data and token budget fixed and training FLOPs capped, design how the decoder spends extra compute through recurrence, which blocks it re-applies and how often, what state flows between passes, layers and positions, and the training objective over passes, so that it reaches the lowest held-out loss. & \textbf{1}\nobreak\hspace{2pt}Huang et al.: prelude, looped block and coda~\citep{huang2026looped,geiping2025scaling} \textbf{2}\nobreak\hspace{2pt}Ouro: looped language model with an exit gate~\citep{zhu2025scaling} \textbf{3}\nobreak\hspace{2pt}DiscoLoop~\citep{fu2026discoloop} \textbf{4}\nobreak\hspace{2pt}Full-bandwidth Transformer~\citep{wang2026full} \textbf{5}\nobreak\hspace{2pt}HRM-Text: hierarchical recurrent model~\citep{wang2026hrm} \textbf{6}\nobreak\hspace{2pt}Latent Recurrent Transformer~\citep{huang2026latent} \textbf{7}\nobreak\hspace{2pt}T$^2$MLR: temporal middle-layer recurrence~\citep{cai2026t} \textbf{8}\nobreak\hspace{2pt}Grug MoE decoder, every block applied once & \ding{172}\nobreak\hspace{2pt}Grug MoE, 747M parameters, 1.44B tokens $\cdot$ held-out loss under a training-FLOPs cap\newline \ding{173}\nobreak\hspace{2pt}Grug MoE, 2.04B parameters, 4.42B tokens $\cdot$ held-out loss under a training-FLOPs cap \\
\arrayrulecolor{black!22}\specialrule{0.4pt}{1pt}{3pt}\arrayrulecolor{black}
Conditional Memory\newline \textcolor{black!60}{\texttt{karpathy/\allowbreak{}nanoGPT}}\par\vspace{1.5pt}\textcolor{black!60}{1$\times$H100/H200\newline 0.7 h, 0.7 H100-h} & Under a fixed backbone and fixed budgets of memory size, compute and table traffic, design the n-gram-keyed conditional memory, addressed by token ids alone so its tables can be prefetched from host memory, that keeps co-occurrence statistics out of the dense weights. & \textbf{1}\nobreak\hspace{2pt}Over-Encoding, Over-Tokenized Transformer~\citep{huang2025over} \textbf{2}\nobreak\hspace{2pt}Engram~\citep{cheng2026conditional} \textbf{3}\nobreak\hspace{2pt}N-gram embedding of Qwen3.8-Flash-Next~\citep{qiu2026design} \textbf{4}\nobreak\hspace{2pt}Engram, DeepSeek-V4.1-Flash variant~\citep{deepseekai2026deepseek} \textbf{5}\nobreak\hspace{2pt}Bigram hash embedding (modded-nanogpt record 62), Bigram hash embedding (modded-nanogpt record 62) with the record's zero initialisation~\citep{dial2026bigram} \textbf{6}\nobreak\hspace{2pt}Hashed n-gram table (modded-nanogpt record 92), Hashed n-gram table (modded-nanogpt record 92) at learning rate 1.2e-3~\citep{pietrzak2026ngram} \textbf{7}\nobreak\hspace{2pt}No added memory & \ding{172}\nobreak\hspace{2pt}held-out FineWeb validation loss\newline \ding{173}\nobreak\hspace{2pt}WikiText-2 perplexity\newline \ding{174}\nobreak\hspace{2pt}LAMBADA perplexity \\
\arrayrulecolor{black!22}\specialrule{0.4pt}{1pt}{3pt}\arrayrulecolor{black}
Weak-to-Strong Distillation\newline \textcolor{black!60}{\texttt{naver-\allowbreak{}ai/\allowbreak{}opd2}}\par\vspace{1.5pt}\textcolor{black!60}{4$\times$H100/H200\newline 4.3 h, 17 H100-h} & With a frozen teacher no stronger than the student and the checkpoint that teacher was trained from as a reference, design the per-token objective on the student's own rollouts that transfers what the teacher's training changed. & \textbf{1}\nobreak\hspace{2pt}Teacher-student OPD~\citep{agarwal2024onpolicy,heo2026opd2} \textbf{2}\nobreak\hspace{2pt}OPD$^2$, Raw teacher-reference delta~\citep{heo2026opd2} \textbf{3}\nobreak\hspace{2pt}ExOPD~\citep{yang2026learning,heo2026opd2} \textbf{4}\nobreak\hspace{2pt}Revisiting-OPD top-K support matching~\citep{fu2026revisiting} \textbf{5}\nobreak\hspace{2pt}Direct-OPD~\citep{feng2026weak} \textbf{6}\nobreak\hspace{2pt}Constant advantage (self-likelihood) \textbf{7}\nobreak\hspace{2pt}Length control: constant negative signal \textbf{8}\nobreak\hspace{2pt}Length control: end-of-turn penalty & \ding{172}\nobreak\hspace{2pt}DeepSeek-R1-Distill-Qwen-7B student / JustRL-DeepSeek-1.5B teacher / DeepSeek-R1-Distill-Qwen-1.5B reference, all in thinking mode, math run $\cdot$ AIME 2024 (ave@32)\newline \ding{173}\nobreak\hspace{2pt}Same math checkpoint $\cdot$ AIME 2025 (ave@32)\newline \ding{174}\nobreak\hspace{2pt}Same math checkpoint $\cdot$ HMMT February 2025 (ave@32) \\
\arrayrulecolor{black!22}\specialrule{0.4pt}{1pt}{3pt}\arrayrulecolor{black}
Cross-Layer Information Reuse\newline \textcolor{black!60}{\texttt{marin-\allowbreak{}community/\allowbreak{}marin}}\par\vspace{1.5pt}\textcolor{black!60}{3$\times$H100/H200\newline 5.8 h, 17 H100-h} & With a mixture-of-experts decoder's parameters, training data and feed-forward sublayer fixed, design how its layers reuse one another's computation, by sharing keys and values or values across layers, letting tokens skip blocks or re-mixing the residual stream across depth, so that it reaches a given held-out loss with the least measured training compute, or keeps the smallest decoding state without losing held-out and long-document quality. & \textbf{1}\nobreak\hspace{2pt}Sliding-window attention~\citep{beltagy2020longformer} \textbf{2}\nobreak\hspace{2pt}Cross-Layer Attention~\citep{brandon2024reducing} \textbf{3}\nobreak\hspace{2pt}Mixture-of-Depths~\citep{raposo2024mixture} \textbf{4}\nobreak\hspace{2pt}YOCO, gated-retention self-decoder; YOCO, sliding-window self-decoder~\citep{sun2024only} \textbf{5}\nobreak\hspace{2pt}Hyper-Connections~\citep{zhu2025hyper} \textbf{6}\nobreak\hspace{2pt}ResFormer: value residual learning, SVFormer: single-value transformer~\citep{zhou2024value} \textbf{7}\nobreak\hspace{2pt}SambaY-A~\citep{ren2025decoder} \textbf{8}\nobreak\hspace{2pt}Attention Residuals (Full)~\citep{team2026attention} \textbf{9}\nobreak\hspace{2pt}FusedKV~\citep{lin2026reconstructing} \textbf{10}\nobreak\hspace{2pt}mHC: manifold-constrained hyper-connections~\citep{xie2025mhc} \textbf{11}\nobreak\hspace{2pt}Grug MoE decoder, every layer with its own keys and values & \ding{172}\nobreak\hspace{2pt}Grug MoE scaling ladder of three sizes, 330M / 747M / 2.04B parameters trained on 0.66B / 1.44B / 4.42B tokens $\cdot$ the curve of held-out loss against measured training compute over the ladder, relative to the standard decoder, and, at the 747M size, the decoding state kept after an 8,192-token context, credited only while long-document quality holds \\
\midrule
\multicolumn{4}{@{}l}{\textbf{Robotics \& Reinforcement Learning} (12)}\\*[1pt]
Sampling-Based MPC\newline \textcolor{black!60}{\texttt{vincekurtz/\allowbreak{}hydrax}}\par\vspace{1.5pt}\textcolor{black!60}{3$\times$H100/H200\newline 0.8 h, 2.3 H100-h} & With the robot, simulator, cost and a per-step budget of simulated rollouts fixed, design the sampling-based MPC planner that gives the best closed-loop quadruped locomotion and humanoid whole-body control. & \textbf{1}\nobreak\hspace{2pt}Cross-entropy method (CEM)~\citep{rubinstein1999cross} \textbf{2}\nobreak\hspace{2pt}MPPI~\citep{williams2015model,williams2017information} \textbf{3}\nobreak\hspace{2pt}CMA-ES~\citep{hansen2016cma} \textbf{4}\nobreak\hspace{2pt}Predictive Sampling~\citep{howell2022predictive} \textbf{5}\nobreak\hspace{2pt}CoVO-MPC~\citep{yi2024covo} \textbf{6}\nobreak\hspace{2pt}DIAL-MPC~\citep{xue2024full} \textbf{7}\nobreak\hspace{2pt}Model Tensor Planning~\citep{le2025model} \textbf{8}\nobreak\hspace{2pt}MPPI-CMA~\citep{jordana2025introduction} \textbf{9}\nobreak\hspace{2pt}Feedback-MPPI~\citep{belvedere2025feedback} & \ding{172}\nobreak\hspace{2pt}Unitree Go2 $\cdot$ torque-level trotting velocity tracking (DIAL-MPC)\newline \ding{173}\nobreak\hspace{2pt}Unitree G1 $\cdot$ stand-up from a fall\newline \ding{174}\nobreak\hspace{2pt}Unitree G1 $\cdot$ LAFAN1 motion tracking \\
\arrayrulecolor{black!22}\specialrule{0.4pt}{1pt}{3pt}\arrayrulecolor{black}
Humanoid Motion Tracking\newline \textcolor{black!60}{\texttt{HybridRobo\allowbreak{}tics/\allowbreak{}supermimic}}\par\vspace{1.5pt}\textcolor{black!60}{2$\times$H100\newline 3.3 h, 6.6 H100-h} & With a Unitree G1 humanoid evaluated in MuJoCo Warp, the BeyondMimic tracking task and one GPU per training run fixed, design the learning system, its algorithm and any training engine or learned model, that trains a whole-body motion tracker both quickly and well on a small and a large motion library: how soon its tracking first reaches a fixed level, and how well the tracker it holds after three hours follows motions under perturbations and on recordings it has not seen. & \textbf{1}\nobreak\hspace{2pt}PPO, BeyondMimic configuration~\citep{schulman2017ppo,liao2025beyondmimic} \textbf{2}\nobreak\hspace{2pt}SuperMimic~\citep{liao2026supermimic} \textbf{3}\nobreak\hspace{2pt}InstantTrack~\citep{dao2026instanttrack} \textbf{4}\nobreak\hspace{2pt}BlinkMimic~\citep{chen2026blinkmimic} \textbf{5}\nobreak\hspace{2pt}XMimic~\citep{bohlinger2026xmimic} \textbf{6}\nobreak\hspace{2pt}$\nabla$Mimic~\citep{lu2026nablamimic} \textbf{7}\nobreak\hspace{2pt}BlinkMimic 2~\citep{li2026blinkmimic2} & \ding{172}\nobreak\hspace{2pt}MuJoCo Warp Unitree G1 $\cdot$ LAFAN1, 33 clips, 2 h of motion $\cdot$ time to a 0.82 tracking return\newline \ding{173}\nobreak\hspace{2pt}MuJoCo Warp Unitree G1 $\cdot$ LAFAN1, 33 clips, 2 h of motion $\cdot$ tracking return at the end of the budget, under perturbations, on held-out takes and on another motion collection\newline \ding{174}\nobreak\hspace{2pt}MuJoCo Warp Unitree G1 $\cdot$ BONES-SEED subset, 13,392 clips from 423 performers, 25 h of motion $\cdot$ time to a 0.92 tracking return\newline \ding{175}\nobreak\hspace{2pt}MuJoCo Warp Unitree G1 $\cdot$ BONES-SEED subset, 13,392 clips from 423 performers, 25 h of motion $\cdot$ tracking return at the end of the budget, under perturbations and on unseen performers \\
\arrayrulecolor{black!22}\specialrule{0.4pt}{1pt}{3pt}\arrayrulecolor{black}
RL for Flow Policies\newline \textcolor{black!60}{\texttt{simchowitz\allowbreak{}labpublic/\allowbreak{}OGPO\_\allowbreak{}public}}\par\vspace{1.5pt}\textcolor{black!60}{3$\times$H100/H200\newline 4.8 h, 14 H100-h} & Given a pretrained flow policy that is well short of solving its task, the task's reward and a fixed budget of online environment steps, what policy-improvement operator raises the deployed policy's success the fastest and the furthest? & \textbf{1}\nobreak\hspace{2pt}Gaussian PPO~\citep{schulman2017ppo,ren2025diffusion} \textbf{2}\nobreak\hspace{2pt}DPPO with fixed noise~\citep{ren2025diffusion,yi2026flow} \textbf{3}\nobreak\hspace{2pt}DSRL~\citep{wagenmaker2025steering} \textbf{4}\nobreak\hspace{2pt}FlowRL~\citep{lv2025flow} \textbf{5}\nobreak\hspace{2pt}FQL with action chunking~\citep{park2025flow,li2025reinforcement} \textbf{6}\nobreak\hspace{2pt}ReinFlow~\citep{zhang2025reinflow} \textbf{7}\nobreak\hspace{2pt}DiPOD~\citep{jiang2026dipod} \textbf{8}\nobreak\hspace{2pt}FPO~\citep{mcallister2026flow} \textbf{9}\nobreak\hspace{2pt}FPO++~\citep{yi2026flow} \textbf{10}\nobreak\hspace{2pt}OGPO + CA~\citep{patil2026ogpo} \textbf{11}\nobreak\hspace{2pt}QF3, QF3+~\citep{kim2026qf3} \textbf{12}\nobreak\hspace{2pt}SAC Flow~\citep{zhang2026sac} \textbf{13}\nobreak\hspace{2pt}GSBR~\citep{xu2026gsbr} \textbf{14}\nobreak\hspace{2pt}Pretrained flow policy, no RL & \ding{172}\nobreak\hspace{2pt}Robomimic Square-MH $\cdot$ low-dim state $\cdot$ sparse reward\newline \ding{173}\nobreak\hspace{2pt}Robomimic Tool Hang-PH $\cdot$ low-dim state $\cdot$ sparse reward\newline \ding{174}\nobreak\hspace{2pt}Robomimic Transport-MH $\cdot$ low-dim state $\cdot$ sparse reward \\
\arrayrulecolor{black!22}\specialrule{0.4pt}{1pt}{3pt}\arrayrulecolor{black}
Action Tokenization\newline \textcolor{black!60}{\texttt{Stanford-\allowbreak{}ILIAD/\allowbreak{}openvla-\allowbreak{}mini}}\par\vspace{1.5pt}\textcolor{black!60}{4$\times$H100/H200\newline 10.3 h, 41 H100-h} & With an autoregressive VLA, its training recipe, the data and the action-chunking protocol fixed, design how a continuous chunk of future actions is encoded into a string of discrete codes and decoded back (optionally masking the codes the policy may emit), so that the policy trained on those codes, executing its chunks open-loop, controls the robot best. & \textbf{1}\nobreak\hspace{2pt}Residual VQ action chunking (VQ-BeT; MiniVLA)~\citep{lee2024behavior,belkhale2024minivla} \textbf{2}\nobreak\hspace{2pt}Per-dimension uniform binning (OpenVLA)~\citep{kim2024openvla} \textbf{3}\nobreak\hspace{2pt}FAST: DCT + byte-pair encoding, FAST+ universal tokenizer~\citep{pertsch2025fast} \textbf{4}\nobreak\hspace{2pt}BEAST B-spline tokenizer~\citep{zhou2025beast} \textbf{5}\nobreak\hspace{2pt}VQ-VLA, shared 8-step-window concatenation adaptation~\citep{wang2025vq} \textbf{6}\nobreak\hspace{2pt}OAT, original configuration~\citep{liu2026oat} \textbf{7}\nobreak\hspace{2pt}ActionCodec~\citep{dong2026actioncodec} \textbf{8}\nobreak\hspace{2pt}OAT: ordered action tokens~\citep{liu2026ordered} \textbf{9}\nobreak\hspace{2pt}FASTerVQ: neural action tokenizer with block autoregressive decoding~\citep{liu2026faster} & \ding{172}\nobreak\hspace{2pt}MiniVLA (Qwen2.5-0.5B Prismatic) on LIBERO-90 $\cdot$ chunk horizon 8, all 8 executed\newline \ding{173}\nobreak\hspace{2pt}Same policy recipe $\cdot$ chunk horizon 32, first 16 executed\newline \ding{174}\nobreak\hspace{2pt}Horizon-8 policy under LIBERO-plus mixed perturbations \\
\arrayrulecolor{black!22}\specialrule{0.4pt}{1pt}{3pt}\arrayrulecolor{black}
World-Model Planning\newline \textcolor{black!60}{\texttt{facebookre\allowbreak{}search/\allowbreak{}jepa-\allowbreak{}wms}}\par\vspace{1.5pt}\textcolor{black!60}{2$\times$H100/H200\newline 9.5 h, 19 H100-h} & With the JEPA world models fixed, design the planner that chooses action sequences in latent space, under the same model-call budget as the published planners, across navigation and manipulation. & \textbf{1}\nobreak\hspace{2pt}CEM~\citep{rubinstein1999cross,zhou2024dino,terver2026drives,terver2026lightweight} \textbf{2}\nobreak\hspace{2pt}MPPI~\citep{williams2015model,terver2026lightweight} \textbf{3}\nobreak\hspace{2pt}Random-shooting MPC~\citep{nagabandi2017neural} \textbf{4}\nobreak\hspace{2pt}iCEM~\citep{pinneri2020sample} \textbf{5}\nobreak\hspace{2pt}DIAL-MPC~\citep{xue2024full} \textbf{6}\nobreak\hspace{2pt}GD (gradient-descent planner), NG (Nevergrad NGOpt planner)~\citep{terver2026drives} & \ding{172}\nobreak\hspace{2pt}EB-JEPA Two Rooms $\cdot$ opposite rooms\newline \ding{173}\nobreak\hspace{2pt}Push-T $\cdot$ goals 30 steps ahead (DINO-WM and JEPA-WM models)\newline \ding{174}\nobreak\hspace{2pt}Push-T $\cdot$ goals 50 steps ahead, long horizon (DINO-WM and JEPA-WM models)\newline \ding{175}\nobreak\hspace{2pt}Wall $\cdot$ random start/goal (DINO-WM and JEPA-WM models) \\
\arrayrulecolor{black!22}\specialrule{0.4pt}{1pt}{3pt}\arrayrulecolor{black}
Real-Time Action Chunking\newline \textcolor{black!60}{\texttt{huggingface/\allowbreak{}lerobot}}\par\vspace{1.5pt}\textcolor{black!60}{1$\times$H100/H200\newline 3.0 h, 3.0 H100-h} & A flow-based VLA plans an action chunk from an observation that is already d steps stale when the chunk arrives; with the policy fixed, design the rule at the chunk boundary, what to freeze, what to inpaint, how to select or steer the sampler, so execution stays smooth and success survives the delay, including when the delay is what the rule's own compute costs. & \textbf{1}\nobreak\hspace{2pt}Temporal ensembling (ACT)~\citep{zhao2023learning} \textbf{2}\nobreak\hspace{2pt}Naive asynchronous switch~\citep{shukor2025smolvla} \textbf{3}\nobreak\hspace{2pt}RTC soft mask, identity Jacobian~\citep{black2025real,agouzoul2026understanding} \textbf{4}\nobreak\hspace{2pt}RTC hard mask; RTC soft mask, full VJP~\citep{black2025real} \textbf{5}\nobreak\hspace{2pt}Bidirectional decoding, backward coherence~\citep{liu2024bidirectional,black2025real} \textbf{6}\nobreak\hspace{2pt}PAINT initial-noise selection~\citep{ho2026start} \textbf{7}\nobreak\hspace{2pt}Delay-unaware execution & \ding{172}\nobreak\hspace{2pt}LIBERO-Spatial, inference delay 2 steps\newline \ding{173}\nobreak\hspace{2pt}LIBERO-Spatial, delay 8 steps\newline \ding{174}\nobreak\hspace{2pt}LIBERO-Spatial, delay 15 steps\newline \ding{175}\nobreak\hspace{2pt}LIBERO-Object, delay 8 steps\newline \ding{176}\nobreak\hspace{2pt}LIBERO-Goal, latency-priced: delay = the plan's modelled latency at 20 Hz \\
\arrayrulecolor{black!22}\specialrule{0.4pt}{1pt}{3pt}\arrayrulecolor{black}
Offline RL\newline \textcolor{black!60}{\texttt{corl-\allowbreak{}team/\allowbreak{}CORL}}\par\vspace{1.5pt}\textcolor{black!60}{4$\times$H100/H200\newline 4.1 h, 16 H100-h} & With the training loop, data and evaluation fixed, design the offline RL algorithm that extracts the strongest manipulation policy from narrow-coverage datasets without querying unsupported actions. & \textbf{1}\nobreak\hspace{2pt}AWAC~\citep{nair2020awac} \textbf{2}\nobreak\hspace{2pt}TD3+BC~\citep{fujimoto2021minimalist} \textbf{3}\nobreak\hspace{2pt}IQL~\citep{kostrikov2022offline} \textbf{4}\nobreak\hspace{2pt}ReBRAC~\citep{tarasov2023revisiting} \textbf{5}\nobreak\hspace{2pt}Behavior cloning~\citep{tarasov2023corl} \textbf{6}\nobreak\hspace{2pt}MOBILE: model-Bellman inconsistency penalty~\citep{sun2023modelbellman} \textbf{7}\nobreak\hspace{2pt}QT: Q-value regularized transformer~\citep{hu2024q} \textbf{8}\nobreak\hspace{2pt}FQL~\citep{park2025flow} \textbf{9}\nobreak\hspace{2pt}PARS: infeasible-action penalty + reward scaling~\citep{kim2025penalizing} \textbf{10}\nobreak\hspace{2pt}FAN~\citep{lee2026efficient} \textbf{11}\nobreak\hspace{2pt}ReBRAC-v2~\citep{tarasov2026rebrac} \textbf{12}\nobreak\hspace{2pt}FAC: flow actor-critic~\citep{chae2026flow} \textbf{13}\nobreak\hspace{2pt}GFP: guided flow policy~\citep{tiofack2026guided} \textbf{14}\nobreak\hspace{2pt}Value Flows~\citep{dong2026value} \textbf{15}\nobreak\hspace{2pt}DriftQL: drift Q-learning~\citep{houssaini2026drift} \textbf{16}\nobreak\hspace{2pt}MAC: model-based RL with action chunks~\citep{park2026scalable} & \ding{172}\nobreak\hspace{2pt}Adroit pen-human $\cdot$ 25 demonstrations\newline \ding{173}\nobreak\hspace{2pt}Adroit pen-cloned $\cdot$ demos + BC rollouts\newline \ding{174}\nobreak\hspace{2pt}OGBench cube-double $\cdot$ play data, task 2\newline \ding{175}\nobreak\hspace{2pt}OGBench puzzle-4x4 $\cdot$ play data, task 4\newline \textcolor{black!60}{Each OGBench setting credits the success that the method learns in training, by evaluating the policy early in training and at the end} \\
\arrayrulecolor{black!22}\specialrule{0.4pt}{1pt}{3pt}\arrayrulecolor{black}
Code-as-Policies\newline \textcolor{black!60}{\texttt{capgym/\allowbreak{}cap-\allowbreak{}x}}\par\vspace{1.5pt}\textcolor{black!60}{2$\times$H100/H200\newline 3.1 h, 6.2 H100-h} & With a frozen vision-language coder, a fixed robot API and a per-trial model-call budget, design the per-turn policy, what to prompt, whether and how to inspect the scene and when to regenerate, and what it learns in a rehearsal phase before the scored trials. & \textbf{1}\nobreak\hspace{2pt}Code-as-Monitor (constraint-aware monitor code)~\citep{zhou2025code} \textbf{2}\nobreak\hspace{2pt}Single-shot program, Multi-turn text feedback, Multi-turn visual differencing + initial scene description, Parallel candidates + synthesis, Multi-turn visual differencing + synthesized task-agnostic skill library (+SL)~\citep{fu2025capx} \textbf{3}\nobreak\hspace{2pt}Graph-as-Policy (GaP) with rehearsal self-learning~\citep{chen2026gap} \textbf{4}\nobreak\hspace{2pt}ASPIRE fix loop + evolutionary search~\citep{lu2026aspire} & \ding{172}\nobreak\hspace{2pt}RoboSuite CaP-Bench nut\_assembly $\cdot$ perception tier $\cdot$ held-out scene variants $\cdot$ success\newline \ding{173}\nobreak\hspace{2pt}RoboSuite CaP-Bench two\_arm\_lift $\cdot$ perception tier $\cdot$ held-out scene variants $\cdot$ success\newline \ding{174}\nobreak\hspace{2pt}RoboSuite CaP-Bench two\_arm\_handover $\cdot$ perception tier $\cdot$ held-out scene variants $\cdot$ success \\
\arrayrulecolor{black!22}\specialrule{0.4pt}{1pt}{3pt}\arrayrulecolor{black}
Goal-Conditioned RL\newline \textcolor{black!60}{\texttt{seohongpark/\allowbreak{}ogbench}}\par\vspace{1.5pt}\textcolor{black!60}{3$\times$H100/H200\newline 1.8 h, 5.3 H100-h} & With the policy class, goal relabelling, policy-extraction rule, data and training budget fixed, design the value-learning rule for offline goal-conditioned RL, the critic / value / distance parameterisation, what it is trained on, and its losses and target updates, that yields the best goal-reaching policy, especially over long horizons and with trajectory stitching. & \textbf{1}\nobreak\hspace{2pt}GCIQL~\citep{kostrikov2022offline,park2025ogbench} \textbf{2}\nobreak\hspace{2pt}Contrastive RL~\citep{eysenbach2022contrastive,park2025ogbench} \textbf{3}\nobreak\hspace{2pt}Quasimetric RL~\citep{wang2023optimal,park2025ogbench} \textbf{4}\nobreak\hspace{2pt}Goal-conditioned behaviour cloning~\citep{park2025ogbench} \textbf{5}\nobreak\hspace{2pt}Temporal Metric Distillation~\citep{myers2025offline} \textbf{6}\nobreak\hspace{2pt}Multistep Quasimetric Estimation~\citep{zheng2026multistep} \textbf{7}\nobreak\hspace{2pt}Transitive RL~\citep{park2026transitive} \textbf{8}\nobreak\hspace{2pt}Contrastive RL on dual goal representations~\citep{park2026dual} & \ding{172}\nobreak\hspace{2pt}humanoidmaze-giant-navigate $\cdot$ long-horizon navigation\newline \ding{173}\nobreak\hspace{2pt}antmaze-large-stitch $\cdot$ trajectory stitching\newline \ding{174}\nobreak\hspace{2pt}scene-play $\cdot$ multi-stage manipulation\newline \textcolor{black!60}{Each scored by goal-reaching success rate over the environment's evaluation goals and three seeds} \\
\arrayrulecolor{black!22}\specialrule{0.4pt}{1pt}{3pt}\arrayrulecolor{black}
Exploration with Prior Data\newline \textcolor{black!60}{\texttt{rail-\allowbreak{}berkeley/\allowbreak{}supe}}\par\vspace{1.5pt}\textcolor{black!60}{6$\times$H100/H200\newline 5.4 h, 32 H100-h} & Given reward-free prior trajectories and a fixed online interaction budget on a sparse-reward task, design the learning method that turns the prior data into effective exploration and quickly learns a successful policy across navigation, soccer and manipulation. & \textbf{1}\nobreak\hspace{2pt}Online RND~\citep{burda2019exploration,wilcoxson2025leveraging} \textbf{2}\nobreak\hspace{2pt}RLPD with min-reward unlabeled data (MinR)~\citep{ball2023efficient,li2023accelerating} \textbf{3}\nobreak\hspace{2pt}ExPLORe~\citep{li2023accelerating} \textbf{4}\nobreak\hspace{2pt}Online with HILP skills, SUPE (HILP)~\citep{wilcoxson2025leveraging,park2024foundation} \textbf{5}\nobreak\hspace{2pt}Online with trajectory skills, SUPE~\citep{wilcoxson2025leveraging} \textbf{6}\nobreak\hspace{2pt}SUPE + offline empowerment bonus~\citep{garg2026measuring,wilcoxson2025leveraging} \textbf{7}\nobreak\hspace{2pt}DSRL (noise-aliased): steering a flow behaviour prior in its latent-noise space~\citep{wagenmaker2025steering,park2025flow} & \ding{172}\nobreak\hspace{2pt}Humanoid maze $\cdot$ medium navigation\newline \ding{173}\nobreak\hspace{2pt}Ant soccer $\cdot$ arena exploration\newline \ding{174}\nobreak\hspace{2pt}Manipulation scene $\cdot$ multi-stage task\newline \textcolor{black!60}{Eight seeds, success AUC over the fixed 300k online interaction budget} \\
\arrayrulecolor{black!22}\specialrule{0.4pt}{1pt}{3pt}\arrayrulecolor{black}
Sim-to-Sim Transfer\newline \textcolor{black!60}{\texttt{roboterax/\allowbreak{}humanoid-\allowbreak{}gym}}\par\vspace{1.5pt}\textcolor{black!60}{4$\times$H100/H200\newline 9.2 h, 37 H100-h} & With Humanoid-Gym's robot, environment, rewards, domain randomisation, Isaac Gym $\rightarrow$ MuJoCo evaluation and the training budget (environment steps, algorithm time and parameter caps) all fixed, design how the learner uses privileged simulator state during training so that the proprioceptive policy it deploys transfers and survives pushes, an added payload and high-speed commands. & \textbf{1}\nobreak\hspace{2pt}Asymmetric actor-critic (Humanoid-Gym stock PPO)~\citep{gu2024humanoid,pinto2017asymmetric} \textbf{2}\nobreak\hspace{2pt}Symmetric critic~\citep{pinto2017asymmetric} \textbf{3}\nobreak\hspace{2pt}RMA-style adaptation; RMA, 50-step history~\citep{kumar2021rma} \textbf{4}\nobreak\hspace{2pt}DreamWaQ-style estimator~\citep{nahrendra2023dreamwaq} \textbf{5}\nobreak\hspace{2pt}HIM-style estimator~\citep{long2024hybrid} \textbf{6}\nobreak\hspace{2pt}DWL denoising world model~\citep{gu2024advancing} \textbf{7}\nobreak\hspace{2pt}TAR; TAR, LSTM encoder~\citep{mousa2025tar} \textbf{8}\nobreak\hspace{2pt}PvP~\citep{yuan2025pvp} & \ding{172}\nobreak\hspace{2pt}MuJoCo $\cdot$ mixed commands + unseen pushes\newline \ding{173}\nobreak\hspace{2pt}MuJoCo $\cdot$ forward gait + payload range up to 1.25x body weight\newline \ding{174}\nobreak\hspace{2pt}MuJoCo $\cdot$ high-speed forward commands \\
\arrayrulecolor{black!22}\specialrule{0.4pt}{1pt}{3pt}\arrayrulecolor{black}
Multi-Agent RL\newline \textcolor{black!60}{\texttt{instadeepai/\allowbreak{}Mava}}\par\vspace{1.5pt}\textcolor{black!60}{4$\times$H100/H200\newline 0.4 h, 1.6 H100-h} & With the environments, the 20M-step budget, the deployable decentralised actor family and the evaluation fixed, design the centralised training algorithm (behaviour policy, critics or guiders, credit assignment, update rule) that produces the best decentralised team. & \textbf{1}\nobreak\hspace{2pt}QMIX~\citep{rashid2018qmix} \textbf{2}\nobreak\hspace{2pt}IPPO~\citep{witt2020independent,yu2022surprising} \textbf{3}\nobreak\hspace{2pt}QPLEX~\citep{wang2021qplex} \textbf{4}\nobreak\hspace{2pt}MAPPO~\citep{yu2022surprising} \textbf{5}\nobreak\hspace{2pt}HAPPO~\citep{kuba2022trust,zhong2024heterogeneous} \textbf{6}\nobreak\hspace{2pt}CTDS (Sable teacher distilled into decentralised students)~\citep{zhao2024ctds,li2025multi,mahjoub2025sable} \textbf{7}\nobreak\hspace{2pt}MACA~\citep{zhao2025multi} \textbf{8}\nobreak\hspace{2pt}SMPE$^2$~\citep{kontogiannis2025enhancing} \textbf{9}\nobreak\hspace{2pt}MA$^2$E (on IPPO)~\citep{kang2025ma2e} \textbf{10}\nobreak\hspace{2pt}PQN-VDN~\citep{gallici2024simplifying} \textbf{11}\nobreak\hspace{2pt}MAGPO~\citep{li2025multi} & \ding{172}\nobreak\hspace{2pt}SMAX smacv2\_10\_units $\cdot$ SMACv2-style 10v10\newline \ding{173}\nobreak\hspace{2pt}RWARE medium-4ag-hard $\cdot$ sparse warehouse\newline \ding{174}\nobreak\hspace{2pt}RWARE tiny-4ag-hard $\cdot$ sparse warehouse\newline \ding{175}\nobreak\hspace{2pt}Connector con-10x10x10a $\cdot$ 10-agent routing \\
\midrule
\multicolumn{4}{@{}l}{\textbf{Generative Models \& Vision} (5)}\\*[1pt]
Diffusion Solvers\newline \textcolor{black!60}{\texttt{zju-\allowbreak{}pi/\allowbreak{}diff-\allowbreak{}sampler}}\par\vspace{1.5pt}\textcolor{black!60}{4$\times$H100/H200\newline 8.3 h, 33 H100-h} & At three network evaluations per image for pixel-space diffusion models, and five or eight guided evaluations for a text-to-image latent diffusion model, design the diffusion ODE solver: its update rule, where it steps and queries the network, and any coefficients worth fitting to the model. & \textbf{1}\nobreak\hspace{2pt}iPNDM~\citep{zhang2023fast,liu2022pseudo} \textbf{2}\nobreak\hspace{2pt}UniPC~\citep{zhao2023unipc} \textbf{3}\nobreak\hspace{2pt}DEIS-tAB3~\citep{zhang2023fast} \textbf{4}\nobreak\hspace{2pt}AMED-Plugin~\citep{zhou2024fast} \textbf{5}\nobreak\hspace{2pt}PFDiff~\citep{wang2025pfdiff} \textbf{6}\nobreak\hspace{2pt}LD3~\citep{tong2025learning} \textbf{7}\nobreak\hspace{2pt}DPM-Solver++(2M)~\citep{lu2022dpm} \textbf{8}\nobreak\hspace{2pt}DyWeight~\citep{zhao2026dyweight} \textbf{9}\nobreak\hspace{2pt}SpanLift~\citep{kim2026learning} \textbf{10}\nobreak\hspace{2pt}MTEO (multi-layer time-embedding optimisation)~\citep{cai2026creates} & \ding{172}\nobreak\hspace{2pt}FFHQ 64$\times$64 $\cdot$ 3 network evaluations\newline \ding{173}\nobreak\hspace{2pt}ImageNet 64$\times$64 (class-conditional) $\cdot$ 3 network evaluations\newline \ding{174}\nobreak\hspace{2pt}Text-to-image, Stable Diffusion v1.5 $\cdot$ 512 px $\cdot$ COCO captions $\cdot$ 5 guided evaluations\newline \ding{175}\nobreak\hspace{2pt}Text-to-image, Stable Diffusion v1.5 $\cdot$ 512 px $\cdot$ COCO captions $\cdot$ 8 guided evaluations \\
\arrayrulecolor{black!22}\specialrule{0.4pt}{1pt}{3pt}\arrayrulecolor{black}
Video Diffusion Distillation\newline \textcolor{black!60}{\texttt{thu-\allowbreak{}ml/\allowbreak{}Causal-\allowbreak{}Forcing}}\par\vspace{1.5pt}\textcolor{black!60}{2$\times$H100/H200\newline 12.4 h, 25 H100-h} & Under a fixed compute budget, design the Stage-2 algorithm that turns a multi-step autoregressive video diffusion model into a few-step generator that samples best, in short clips and in longer rollouts, with 4, 2 and 1 steps per frame. & \textbf{1}\nobreak\hspace{2pt}Bidirectional ODE~\citep{yin2024from,huang2025self} \textbf{2}\nobreak\hspace{2pt}No initialization, Causal consistency distillation, Causal DMD initialization~\citep{zhao2026causal} \textbf{3}\nobreak\hspace{2pt}Causal ODE~\citep{zhu2026causal} \textbf{4}\nobreak\hspace{2pt}Rectified-trajectory causal ODE~\citep{feng2026forcing} \textbf{5}\nobreak\hspace{2pt}Teacher-forcing dCM, Teacher-forcing sCM~\citep{zheng2026causal} \textbf{6}\nobreak\hspace{2pt}AnyFlow flow-map training~\citep{gu2026anyflow} & \ding{172}\nobreak\hspace{2pt}VBench Quality Score, 4 steps per frame (480x832, 33 frames)\newline \ding{173}\nobreak\hspace{2pt}VBench Quality Score, 4 steps per frame (480x832, 81 frames)\newline \ding{174}\nobreak\hspace{2pt}VBench Quality Score, 2 steps per frame (480x832, 81 frames)\newline \ding{175}\nobreak\hspace{2pt}VBench Quality Score, 1 step per frame (480x832, 81 frames) \\
\arrayrulecolor{black!22}\specialrule{0.4pt}{1pt}{3pt}\arrayrulecolor{black}
Flow Map Training\newline \textcolor{black!60}{\texttt{nmboffi/\allowbreak{}flow-\allowbreak{}maps}}\par\vspace{1.5pt}\textcolor{black!60}{3$\times$H100/H200\newline 11.7 h, 35 H100-h} & Under a fixed network, data and training budget, design the training objective of a two-time flow map so the same checkpoint generates better samples at 1, 2, 4 and 8 steps. & \textbf{1}\nobreak\hspace{2pt}Lagrangian self-distillation; Progressive self-distillation, uniform; Progressive self-distillation, midpoint~\citep{boffi2025build} \textbf{2}\nobreak\hspace{2pt}MeanFlow~\citep{geng2025mean} \textbf{3}\nobreak\hspace{2pt}Inductive Moment Matching~\citep{zhou2025inductive} \textbf{4}\nobreak\hspace{2pt}SoFlow~\citep{luo2025soflow} \textbf{5}\nobreak\hspace{2pt}$\alpha$-Flow; $\alpha$-Flow with a cosine schedule, EMA 0.99, batch 64 and Adam second-moment decay 0.99~\citep{zhang2025alphaflow} \textbf{6}\nobreak\hspace{2pt}Improved MeanFlow~\citep{geng2025improved} & \ding{172}\nobreak\hspace{2pt}ImageNet 32x32, DDPM++ U-Net 55.9M, FID at 1/2/4/8 steps\newline \ding{173}\nobreak\hspace{2pt}CIFAR-10, DDPM++ U-Net 55.9M, FID at 1/2/4/8 steps\newline \ding{174}\nobreak\hspace{2pt}CIFAR-10, DiT-B/2 transformer, FID at 1/2/4/8 steps \\
\arrayrulecolor{black!22}\specialrule{0.4pt}{1pt}{3pt}\arrayrulecolor{black}
3D Gaussian Splatting Densification\newline \textcolor{black!60}{\texttt{nerfstudio-\allowbreak{}project/\allowbreak{}gsplat}}\par\vspace{1.5pt}\textcolor{black!60}{2$\times$H100/H200\newline 1.4 h, 2.8 H100-h} & Under a fixed training and rendering pipeline and a per-scene cap on the number of Gaussians, design the densification strategy that improves novel-view quality on real scenes. & \textbf{1}\nobreak\hspace{2pt}3DGS adaptive density control~\citep{kerbl20233d} \textbf{2}\nobreak\hspace{2pt}AbsGS~\citep{ye2024absgs} \textbf{3}\nobreak\hspace{2pt}3DGS-MCMC, 3DGS-MCMC with iterate averaging~\citep{kheradmand20243d} \textbf{4}\nobreak\hspace{2pt}Mini-Splatting-D~\citep{fang2024mini} \textbf{5}\nobreak\hspace{2pt}Taming 3DGS~\citep{mallick2024taming} \textbf{6}\nobreak\hspace{2pt}SteepGS~\citep{wang2025steepest} \textbf{7}\nobreak\hspace{2pt}DC4GS~\citep{jeong2025dc4gs} \textbf{8}\nobreak\hspace{2pt}Perceptual-GS~\citep{zhou2025perceptual} \textbf{9}\nobreak\hspace{2pt}Pixel-GS~\citep{zhang2024pixel} \textbf{10}\nobreak\hspace{2pt}Improving ADC~\citep{grubert2025improving} \textbf{11}\nobreak\hspace{2pt}Decomposing Densification~\citep{huang2026decomposing} \textbf{12}\nobreak\hspace{2pt}ImprovedGS~\citep{deng2025improving} & \ding{172}\nobreak\hspace{2pt}Mip-NeRF 360 bicycle (held out) $\cdot$ PSNR after 30k steps\newline \ding{173}\nobreak\hspace{2pt}Mip-NeRF 360 stump (held out) $\cdot$ PSNR after 30k steps\newline \ding{174}\nobreak\hspace{2pt}Tanks\&Temples train (held out) $\cdot$ PSNR after 30k steps\newline \ding{175}\nobreak\hspace{2pt}Deep Blending drjohnson (held out) $\cdot$ PSNR after 30k steps \\
\arrayrulecolor{black!22}\specialrule{0.4pt}{1pt}{3pt}\arrayrulecolor{black}
Flow-Matching Probability Paths\newline \textcolor{black!60}{\texttt{facebookre\allowbreak{}search/\allowbreak{}flow\_\allowbreak{}matching + baofff/\allowbreak{}U-\allowbreak{}ViT}}\par\vspace{1.5pt}\textcolor{black!60}{3$\times$H100/H200\newline 10.3 h, 31 H100-h} & At a fixed training budget, design the probability path whose flow-matching model samples best at low NFE. & \textbf{1}\nobreak\hspace{2pt}Independent linear path~\citep{lipman2023flow} \textbf{2}\nobreak\hspace{2pt}VP trigonometric path~\citep{albergo2023building} \textbf{3}\nobreak\hspace{2pt}Minibatch OT-CFM~\citep{tong2024improving} \textbf{4}\nobreak\hspace{2pt}Logit-normal timestep sampling~\citep{esser2024scaling} \textbf{5}\nobreak\hspace{2pt}Stochastic interpolant~\citep{albergo2023stochastic} \textbf{6}\nobreak\hspace{2pt}Weighted CFM~\citep{calvoordonez2025weighted} \textbf{7}\nobreak\hspace{2pt}LOOM-CFM~\citep{davtyan2026faster} \textbf{8}\nobreak\hspace{2pt}Velocity-scheduled FM~\citep{bondar2026velocity} \textbf{9}\nobreak\hspace{2pt}DC-FM~\citep{tania2026difficulty} \textbf{10}\nobreak\hspace{2pt}CNA + OT~\citep{wittke2026random} \textbf{11}\nobreak\hspace{2pt}QAT-FM~\citep{lin2026straightness} & \ding{172}\nobreak\hspace{2pt}CIFAR-10 $\cdot$ UNet $\cdot$ 150k steps $\cdot$ Euler 8/16/50 NFE\newline \ding{173}\nobreak\hspace{2pt}ImageNet 32$\times$32 $\cdot$ UNet $\cdot$ 150k steps $\cdot$ Euler 8/16/50 NFE\newline \ding{174}\nobreak\hspace{2pt}CIFAR-10 $\cdot$ U-ViT-S/2 transformer $\cdot$ 150k steps $\cdot$ Euler 8/16/50 NFE \\
\midrule
\multicolumn{4}{@{}l}{\textbf{AI for Science} (6)}\\*[1pt]
Climate Emulation\newline \textcolor{black!60}{\texttt{leap-\allowbreak{}stc/\allowbreak{}ClimSim}}\par\vspace{1.5pt}\textcolor{black!60}{3$\times$H100/H200\newline 1.8 h, 5.4 H100-h} & On ClimSim's own training split at a fixed 5-epoch budget, design the emulator, from its architecture to its input variables, loss and training recipe, that maps a column state to sub-grid physics tendencies and still predicts well on warm and land regimes and on a warmer season it was not trained on. & \textbf{1}\nobreak\hspace{2pt}CNN (ClimSim baseline), Encoder-decoder (ClimSim baseline), Heteroskedastic regression (ClimSim baseline)~\citep{yu2023climsim} \textbf{2}\nobreak\hspace{2pt}Climate-invariant MLP~\citep{beucler2024climate} \textbf{3}\nobreak\hspace{2pt}U-Net, expanded inputs (ClimSim-Online U-Net)~\citep{hu2024stable} \textbf{4}\nobreak\hspace{2pt}Squeezeformer, Squeezeformer with weight EMA and AdamW second-moment decay 0.99, ConvNeXt, Pure ResLSTM~\citep{lin2025crowdsourcing} & \ding{172}\nobreak\hspace{2pt}ClimSim $\cdot$ held-out warm columns $\cdot$ 5 epochs\newline \ding{173}\nobreak\hspace{2pt}ClimSim $\cdot$ held-out land columns $\cdot$ 5 epochs\newline \ding{174}\nobreak\hspace{2pt}ClimSim $\cdot$ warm half-year held out (all columns) $\cdot$ 5 epochs \\
\arrayrulecolor{black!22}\specialrule{0.4pt}{1pt}{3pt}\arrayrulecolor{black}
DNA Tokenization\newline \textcolor{black!60}{\texttt{kuleshov-\allowbreak{}group/\allowbreak{}caduceus}}\par\vspace{1.5pt}\textcolor{black!60}{2$\times$H100/H200\newline 4.4 h, 8.7 H100-h} & With two backbones (a bidirectional Mamba and a Transformer), the pretraining data, the nucleotide and compute budget and the downstream protocols fixed, design how DNA is turned into model tokens (vocabulary, learned segmentation, pretraining objective and the mapping back to nucleotides) so that the pretrained model transfers best across genomic tasks on either backbone. & \textbf{1}\nobreak\hspace{2pt}Overlapping 6-mers~\citep{ji2021dnabert} \textbf{2}\nobreak\hspace{2pt}Single-nucleotide tokens~\citep{nguyen2023hyenadna,schiff2024caduceus} \textbf{3}\nobreak\hspace{2pt}Non-overlapping 6-mers~\citep{dallatorre2025nucleotide} \textbf{4}\nobreak\hspace{2pt}Byte-pair encoding~\citep{zhou2024dnabert} \textbf{5}\nobreak\hspace{2pt}MxDNA~\citep{qiao2024model} \textbf{6}\nobreak\hspace{2pt}DNAChunker, DNAChunker (camera-ready decoder)~\citep{kim2026dnachunker} \textbf{7}\nobreak\hspace{2pt}dnaHNet (H-Net dynamic chunking)~\citep{shah2026dnahnet,hwang2025dynamic} \textbf{8}\nobreak\hspace{2pt}Single-nucleotide tokens without pretraining & \ding{172}\nobreak\hspace{2pt}NT benchmark (revised) $\cdot$ Mamba backbone\newline \ding{173}\nobreak\hspace{2pt}BEND $\cdot$ Mamba backbone\newline \ding{174}\nobreak\hspace{2pt}NT benchmark (revised) $\cdot$ Transformer backbone\newline \ding{175}\nobreak\hspace{2pt}BEND $\cdot$ Transformer backbone\newline \textcolor{black!60}{Each tokenizer pretrained separately on each backbone; NT = mean MCC over the NT benchmark's 18 tasks; BEND = chance-normalised mean over gene finding, chromatin accessibility, histone modification, CpG methylation, enhancer annotation and variant effects (expression, disease)} \\
\arrayrulecolor{black!22}\specialrule{0.4pt}{1pt}{3pt}\arrayrulecolor{black}
Genomic Coverage Prediction\newline \textcolor{black!60}{\texttt{jmschrei/\allowbreak{}bpnet-\allowbreak{}lite}}\par\vspace{1.5pt}\textcolor{black!60}{1$\times$H100/H200\newline 1.2 h, 1.2 H100-h} & With a BPNet-style model, its optimiser type, sampling and augmentation fixed, design the training objective, with the validation criterion it is selected on, clamped trainer settings and an optional bias model, that improves both base-resolution profile shape and total-signal prediction on held-out chromosomes. & \textbf{1}\nobreak\hspace{2pt}BPNet (objective transfer)~\citep{avsec2021base} \textbf{2}\nobreak\hspace{2pt}ChromBPNet bias-factorised (objective transfer)~\citep{pampari2024chrombpnet} \textbf{3}\nobreak\hspace{2pt}Puffin shape objective (objective transfer), Puffin shape objective with a cosine schedule (objective transfer), Puffin-D pseudo-Poisson (objective transfer)~\citep{dudnyk2024sequence} \textbf{4}\nobreak\hspace{2pt}CLIPNET cosine profile + log-quantity (objective transfer)~\citep{he2024dissection} \textbf{5}\nobreak\hspace{2pt}Borzoi Poisson-multinomial (objective transfer)~\citep{linder2025predicting} \textbf{6}\nobreak\hspace{2pt}bpAI-TAC per-base Poisson (objective transfer), bpAI-TAC cross-entropy + log-count MSE (objective transfer)~\citep{chandra2026refining} \textbf{7}\nobreak\hspace{2pt}AlphaGenome multinomial + Poisson (objective transfer)~\citep{avsec2026advancing} \textbf{8}\nobreak\hspace{2pt}Per-base MSE (objective transfer) & \ding{172}\nobreak\hspace{2pt}K562 DNase-seq $\cdot$ held-out chromosomes\newline \ding{173}\nobreak\hspace{2pt}K562 ATAC-seq $\cdot$ held-out chromosomes\newline \ding{174}\nobreak\hspace{2pt}mESC ChIP-nexus $\cdot$ four TFs $\cdot$ held-out chromosomes\newline \ding{175}\nobreak\hspace{2pt}K562 PRO-cap $\cdot$ ProCapNet regions $\cdot$ held-out chromosomes \\
\arrayrulecolor{black!22}\specialrule{0.4pt}{1pt}{3pt}\arrayrulecolor{black}
Single-Cell Batch Integration\newline \textcolor{black!60}{\texttt{huggingface.co/\allowbreak{}ctheodoris/\allowbreak{}Geneformer}}\par\vspace{1.5pt}\textcolor{black!60}{4$\times$H100/H200\newline 0.1 h, 0.5 H100-h} & Given raw counts and batch labels of unlabelled multi-batch scRNA-seq datasets (a pretrained single-cell transformer optional), develop an unsupervised integration method that preserves biological variation while aligning comparable cells across batches, and that generalizes across datasets and sources of batch effects. & \textbf{1}\nobreak\hspace{2pt}ComBat~\citep{johnson2007adjusting} \textbf{2}\nobreak\hspace{2pt}limma removeBatchEffect (R)~\citep{ritchie2015limma} \textbf{3}\nobreak\hspace{2pt}scVI~\citep{lopez2018deep,lotfollahi2022mapping} \textbf{4}\nobreak\hspace{2pt}fastMNN (R, batchelor)~\citep{haghverdi2018batch} \textbf{5}\nobreak\hspace{2pt}Harmony, Harmony (R package)~\citep{korsunsky2019fast} \textbf{6}\nobreak\hspace{2pt}Scanorama~\citep{hie2019efficient} \textbf{7}\nobreak\hspace{2pt}LIGER; LIGER (R, rliger)~\citep{welch2019single} \textbf{8}\nobreak\hspace{2pt}scMerge2 (R)~\citep{lin2023atlas,lin2019scmerge} \textbf{9}\nobreak\hspace{2pt}Seurat v5 CCA integration (R), Seurat v5 RPCA integration (R)~\citep{stuart2019comprehensive,hao2024dictionary} \textbf{10}\nobreak\hspace{2pt}BBKNN (graph output)~\citep{polanski2020bbknn} \textbf{11}\nobreak\hspace{2pt}STACAS (R, unsupervised)~\citep{andreatta2021stacas,andreatta2024semi} \textbf{12}\nobreak\hspace{2pt}HVG + PCA~\citep{luecken2022benchmarking} \textbf{13}\nobreak\hspace{2pt}CLEAR-style contrastive objective~\citep{han2022self} \textbf{14}\nobreak\hspace{2pt}VICReg~\citep{bardes2022vicreg,ovcharenko2025scssl} \textbf{15}\nobreak\hspace{2pt}SCALEX~\citep{xiong2022online} \textbf{16}\nobreak\hspace{2pt}Frozen Geneformer~\citep{theodoris2023transfer,kedzierska2023assessing,boiarsky2023deep} \textbf{17}\nobreak\hspace{2pt}Continued MLM~\citep{theodoris2023transfer} \textbf{18}\nobreak\hspace{2pt}SCA~\citep{demeo2023sca} \textbf{19}\nobreak\hspace{2pt}Zero-shot UCE (33-layer)~\citep{rosen2023universal} \textbf{20}\nobreak\hspace{2pt}scGPT-style ECS + DAB, Zero-shot scGPT, scGPT fine-tuned (OpenProblems component)~\citep{cui2024scgpt} \textbf{21}\nobreak\hspace{2pt}DRVI~\citep{moinfar2024disentangling} \textbf{22}\nobreak\hspace{2pt}Zero-shot SCimilarity~\citep{heimberg2025cell} \textbf{23}\nobreak\hspace{2pt}Zero-shot CellPLM (85M)~\citep{wen2023cellplm} \textbf{24}\nobreak\hspace{2pt}sysVI~\citep{hrovatin2025integrating} \textbf{25}\nobreak\hspace{2pt}scCRAFT~\citep{he2025partially} \textbf{26}\nobreak\hspace{2pt}scCobra~\citep{zhao2025sccobra} \textbf{27}\nobreak\hspace{2pt}Density-Adaptive BBSG (embedding + graph)~\citep{chung2025station} \textbf{28}\nobreak\hspace{2pt}Zero-shot scPRINT (medium-v1.5)~\citep{kalfon2025scprint} \textbf{29}\nobreak\hspace{2pt}CONCORD~\citep{zhu2026revealing} \textbf{30}\nobreak\hspace{2pt}Constant embedding \textbf{31}\nobreak\hspace{2pt}Continued MLM on random targets & \ding{172}\nobreak\hspace{2pt}human pancreas, technology batches\newline \ding{173}\nobreak\hspace{2pt}human immune, donor/study batches\newline \ding{174}\nobreak\hspace{2pt}human lung atlas, donor batches\newline \ding{175}\nobreak\hspace{2pt}human kidney (diabetic kidney disease), donor batches, single-nucleus\newline \ding{176}\nobreak\hspace{2pt}human cross-tissue atlas (GTEx), donor batches, single-nucleus\newline \ding{177}\nobreak\hspace{2pt}human multi-organ atlas (Tabula Sapiens), donor-by-assay batches\newline \ding{178}\nobreak\hspace{2pt}human cross-tissue immune atlas (Immune Cell Atlas), donor batches \\
\arrayrulecolor{black!22}\specialrule{0.4pt}{1pt}{3pt}\arrayrulecolor{black}
Protein Inverse Folding\newline \textcolor{black!60}{\texttt{A4Bio/\allowbreak{}ProteinInv\allowbreak{}Bench}}\par\vspace{1.5pt}\textcolor{black!60}{3$\times$H100/H200\newline 11.1 h, 33 H100-h} & Design the structure-conditioned sequence model, its encoder, decoder, training objective and structure-only inference, that recovers a protein's sequence from its backbone coordinates. & \textbf{1}\nobreak\hspace{2pt}GVP; GVP, autoregressive decoder~\citep{jing2021learning} \textbf{2}\nobreak\hspace{2pt}ProteinMPNN; ProteinMPNN, autoregressive decoder~\citep{dauparas2022robust} \textbf{3}\nobreak\hspace{2pt}PiFold~\citep{gao2023pifold} \textbf{4}\nobreak\hspace{2pt}VFN-IF, VFN-IF with EMA and weight decay~\citep{mao2024de} \textbf{5}\nobreak\hspace{2pt}UniIF~\citep{gao2024uniif} \textbf{6}\nobreak\hspace{2pt}ScFold~\citep{zhong2025scfold} \textbf{7}\nobreak\hspace{2pt}MapDiff (backbone only, 67 + 50 epochs)~\citep{bai2025mask} \textbf{8}\nobreak\hspace{2pt}SurfFold (backbone only, 15 epochs)~\citep{li2026surffold} & \ding{172}\nobreak\hspace{2pt}CATH 4.2 $\cdot$ recovery / perplexity\newline \ding{173}\nobreak\hspace{2pt}CATH 4.3 $\cdot$ recovery / perplexity\newline \ding{174}\nobreak\hspace{2pt}TS50 $\cdot$ trained on CATH 4.2 \\
\arrayrulecolor{black!22}\specialrule{0.4pt}{1pt}{3pt}\arrayrulecolor{black}
Protein Conformational Ensembles\newline \textcolor{black!60}{\texttt{sokrypton/\allowbreak{}ColabFold}}\par\vspace{1.5pt}\textcolor{black!60}{4$\times$H100\newline 5.3 h, 21 H100-h} & Train a method, once, on a corpus of experimental structures so that for a protein it has never seen it returns structures covering both of its observed states and nominates the two. & \textbf{1}\nobreak\hspace{2pt}AlphaFold2 on the full MSA over weight sets and seeds~\citep{jumper2021highly} \textbf{2}\nobreak\hspace{2pt}AF-Cluster~\citep{waymentsteele2024predicting} \textbf{3}\nobreak\hspace{2pt}AlphaFlow-PDB base, ESMFlow-PDB base~\citep{jing2024alphafold} \textbf{4}\nobreak\hspace{2pt}AFsample2~\citep{kalakoti2025afsample2} \textbf{5}\nobreak\hspace{2pt}BioEmu 1.1~\citep{lewis2025scalable} \textbf{6}\nobreak\hspace{2pt}Elastic-network normal modes around the AlphaFold2 prediction \textbf{7}\nobreak\hspace{2pt}Depth-matched random MSA subsampling \textbf{8}\nobreak\hspace{2pt}Matched-time coarse-grained simulation from the AlphaFold2 prediction & \ding{172}\nobreak\hspace{2pt}Both states previously observed (frozen board of switching protein pairs)\newline \ding{173}\nobreak\hspace{2pt}One state unseen by pretrained models (frozen board of switching protein pairs) \\
\midrule
\multicolumn{4}{@{}l}{\textbf{ML Systems \& Efficiency} (6)}\\*[1pt]
Post-Training Quantization\newline \textcolor{black!60}{\texttt{vllm-\allowbreak{}project/\allowbreak{}llm-\allowbreak{}compressor}}\par\vspace{1.5pt}\textcolor{black!60}{4$\times$H100/H200\newline 3.9 h, 16 H100-h} & With the quantized format and its serving kernel fixed, how should the post-training quantization procedure that turns a BF16 reasoning model into that format (transformation, rounding, group scales and their tuning, learned integer codes and calibration data) be designed so that accuracy after long chains of thought is preserved, across architectures and formats? & \textbf{1}\nobreak\hspace{2pt}GPTQ~\citep{frantar2023gptq} \textbf{2}\nobreak\hspace{2pt}GPTQ with self-generated reasoning calibration~\citep{liu2025quantization,frantar2023gptq} \textbf{3}\nobreak\hspace{2pt}AWQ~\citep{lin2024awq} \textbf{4}\nobreak\hspace{2pt}QuaRot + GPTQ (offline rotations)~\citep{ashkboos2024quarot} \textbf{5}\nobreak\hspace{2pt}SignRound (AutoRound)~\citep{cheng2024optimize} \textbf{6}\nobreak\hspace{2pt}SpinQuant + GPTQ (learned rotations)~\citep{liu2025spinquant} \textbf{7}\nobreak\hspace{2pt}GSQ (Gumbel-Softmax Quantization)~\citep{dadgarnia2026gsq} & \ding{172}\nobreak\hspace{2pt}Qwen3.5-9B $\cdot$ W3A16 (INT3 g128 weights, BF16 activations, Humming kernel)\newline \ding{173}\nobreak\hspace{2pt}Qwen3.5-9B $\cdot$ W4A8 (INT4 g128 weights, FP8 per-token activations, CUTLASS W4A8 kernel)\newline \ding{174}\nobreak\hspace{2pt}DeepSeek-R1-Distill-Llama-8B $\cdot$ W3A16\newline \ding{175}\nobreak\hspace{2pt}DeepSeek-R1-Distill-Llama-8B $\cdot$ W4A8\newline \textcolor{black!60}{Each scored by the accuracy of the served quantized model in thinking mode on competition mathematics, graduate-level science multiple choice and verifiable instruction following, with the checkpoint built from the BF16 model within a per-setting budget of at most 4 GPU-hours on one GPU} \\
\arrayrulecolor{black!22}\specialrule{0.4pt}{1pt}{3pt}\arrayrulecolor{black}
Speculative Decoding\newline \textcolor{black!60}{\texttt{deepseek-\allowbreak{}ai/\allowbreak{}DeepSpec}}\par\vspace{1.5pt}\textcolor{black!60}{4$\times$H100\newline 5.1 h, 20 H100-h} & Design the drafter, architecture, block construction and training objective, that reads the target's own features and proposes a block of tokens, so accepted tokens per target forward go up. & \textbf{1}\nobreak\hspace{2pt}Medusa-1~\citep{cai2024medusa} \textbf{2}\nobreak\hspace{2pt}EAGLE-3~\citep{li2025eagle} \textbf{3}\nobreak\hspace{2pt}Gumiho~\citep{li2025gumiho} \textbf{4}\nobreak\hspace{2pt}DFlash~\citep{chen2026dflash} \textbf{5}\nobreak\hspace{2pt}DSpark~\citep{cheng2026dspark} \textbf{6}\nobreak\hspace{2pt}DFlash 2~\citep{ai2026dflash} \textbf{7}\nobreak\hspace{2pt}Domino~\citep{huang2026domino} \textbf{8}\nobreak\hspace{2pt}PARD~\citep{an2025pard} \textbf{9}\nobreak\hspace{2pt}No drafter (plain autoregressive decoding) & \ding{172}\nobreak\hspace{2pt}Qwen3-4B target $\cdot$ one trained drafter, 7 drafts per round $\cdot$ GSM8K / MATH-500 / AIME25\newline \ding{173}\nobreak\hspace{2pt}same drafter $\cdot$ HumanEval / MBPP / LiveCodeBench\newline \ding{174}\nobreak\hspace{2pt}same drafter $\cdot$ MT-Bench / Alpaca / Arena-Hard v2\newline \ding{175}\nobreak\hspace{2pt}same drafter $\cdot$ all nine benchmarks $\cdot$ priced verification (c = 0.05)\newline \ding{176}\nobreak\hspace{2pt}same drafter $\cdot$ decoding speed-up over plain decoding, batch 1 and batch 16 \\
\arrayrulecolor{black!22}\specialrule{0.4pt}{1pt}{3pt}\arrayrulecolor{black}
Semi-Structured Sparsity\newline \textcolor{black!60}{\texttt{locuslab/\allowbreak{}wanda}}\par\vspace{1.5pt}\textcolor{black!60}{2$\times$H200\newline 3.3 h, 6.7 H100-h} & With no retraining, prune a pretrained language model to the 2:4 semi-structured pattern that sparse tensor cores accelerate, deciding which weights go, what the survivors become and what, if anything, runs beside the sparse core, without giving back the 2:4 inference speedup. & \textbf{1}\nobreak\hspace{2pt}SparseGPT~\citep{frantar2023sparsegpt} \textbf{2}\nobreak\hspace{2pt}GBLM-Pruner~\citep{das2023size} \textbf{3}\nobreak\hspace{2pt}Wanda~\citep{sun2024simple} \textbf{4}\nobreak\hspace{2pt}RIA~\citep{zhang2024plugandplay} \textbf{5}\nobreak\hspace{2pt}ALPS~\citep{meng2024alps} \textbf{6}\nobreak\hspace{2pt}Pruner-Zero~\citep{dong2024pruner} \textbf{7}\nobreak\hspace{2pt}SparseLLM~\citep{bai2024sparsellm} \textbf{8}\nobreak\hspace{2pt}SparseSwaps~\citep{zimmer2025sparseswaps} \textbf{9}\nobreak\hspace{2pt}Thanos~\citep{ilin2025thanos} \textbf{10}\nobreak\hspace{2pt}Wanda++ RGS, Wanda++~\citep{yang2025wanda} \textbf{11}\nobreak\hspace{2pt}FISTAPruner~\citep{zhao2025convex} \textbf{12}\nobreak\hspace{2pt}NoWag-P~\citep{liu2025nowag} \textbf{13}\nobreak\hspace{2pt}Wisp, Whisper~\citep{kong2026sparsity} \textbf{14}\nobreak\hspace{2pt}ARMOR~\citep{liu2026armor} & \ding{172}\nobreak\hspace{2pt}Llama-3.1-8B $\cdot$ 2:4 $\cdot$ WikiText-2 + C4 perplexity\newline \ding{173}\nobreak\hspace{2pt}Llama-3.1-8B $\cdot$ 2:4 $\cdot$ 7-task zero-shot\newline \ding{174}\nobreak\hspace{2pt}Llama-3.1-8B $\cdot$ 2:4 $\cdot$ MMLU + GSM8K\newline \ding{175}\nobreak\hspace{2pt}Qwen3-8B-Base $\cdot$ 2:4 $\cdot$ WikiText-2 + C4 perplexity\newline \ding{176}\nobreak\hspace{2pt}Qwen3-8B-Base $\cdot$ 2:4 $\cdot$ 7-task zero-shot\newline \ding{177}\nobreak\hspace{2pt}Qwen3-8B-Base $\cdot$ 2:4 $\cdot$ MMLU + GSM8K \\
\arrayrulecolor{black!22}\specialrule{0.4pt}{1pt}{3pt}\arrayrulecolor{black}
Self-Speculative Decoding\newline \textcolor{black!60}{\texttt{facebookre\allowbreak{}search/\allowbreak{}LayerSkip}}\par\vspace{1.5pt}\textcolor{black!60}{2$\times$H200\newline 2.1 h, 4.1 H100-h} & Choose which of the model's own layers draft, per round or per draft token, how many tokens to draft and when to stop, so that lossless self-speculative decoding generates the most tokens per unit of decoder compute and the most tokens per second relative to plain decoding. & \textbf{1}\nobreak\hspace{2pt}LayerSkip self-speculation, fixed exit~\citep{elhoushi2024layerskip} \textbf{2}\nobreak\hspace{2pt}Draft \& Verify~\citep{zhang2024draft} \textbf{3}\nobreak\hspace{2pt}Finite-state draft length~\citep{liu2025dropin,zarch2025del} \textbf{4}\nobreak\hspace{2pt}DEL dynamic exit layer~\citep{zarch2025del} \textbf{5}\nobreak\hspace{2pt}SWIFT on-the-fly layer skipping~\citep{xia2024swift} \textbf{6}\nobreak\hspace{2pt}SpecBound bounded per-token exit~\citep{wen2026specbound} \textbf{7}\nobreak\hspace{2pt}Random exit layer & \ding{172}\nobreak\hspace{2pt}LayerSkip Llama-3.2-1B $\cdot$ CNN/DailyMail 1-shot\newline \ding{173}\nobreak\hspace{2pt}LayerSkip Llama-3.2-1B $\cdot$ XSUM 0-shot\newline \ding{174}\nobreak\hspace{2pt}LayerSkip Llama-3-8B $\cdot$ CNN/DailyMail 1-shot\newline \ding{175}\nobreak\hspace{2pt}LayerSkip Llama-3-8B $\cdot$ XSUM 0-shot \\
\arrayrulecolor{black!22}\specialrule{0.4pt}{1pt}{3pt}\arrayrulecolor{black}
Video Sparse Attention\newline \textcolor{black!60}{\texttt{Wan-\allowbreak{}Video/\allowbreak{}Wan2.1}}\par\vspace{1.5pt}\textcolor{black!60}{4$\times$H100\newline 3.7 h, 15 H100-h} & With a pretrained video diffusion transformer, its sampler and every layer except self-attention fixed, design a training-free self-attention algorithm (which query-key blocks to compute, at what precision and with which kernel, and where in the steps and blocks to stay exact) that makes the whole denoising loop faster while the videos stay at least as close to the dense-attention videos as with today's best training-free methods. & \textbf{1}\nobreak\hspace{2pt}Dense attention~\citep{shah2024flashattention} \textbf{2}\nobreak\hspace{2pt}Sparse VideoGen2~\citep{yang2025sparse} \textbf{3}\nobreak\hspace{2pt}Radial Attention~\citep{li2025radial} \textbf{4}\nobreak\hspace{2pt}SpargeAttention~\citep{zhang2025spargeattention} \textbf{5}\nobreak\hspace{2pt}SageAttention2~\citep{zhang2025sageattention2} \textbf{6}\nobreak\hspace{2pt}Sparse VideoGen~\citep{xi2025sparse} \textbf{7}\nobreak\hspace{2pt}SPADE~\citep{liu2026spade} \textbf{8}\nobreak\hspace{2pt}SVOO~\citep{luo2026attention} \textbf{9}\nobreak\hspace{2pt}SVG-EAR~\citep{zhou2026svg} \textbf{10}\nobreak\hspace{2pt}Sol-Attn~\citep{li2026sol} \textbf{11}\nobreak\hspace{2pt}PISA~\citep{li2026pisa} \textbf{12}\nobreak\hspace{2pt}DFSAttn~\citep{hu2026dfsattn} \textbf{13}\nobreak\hspace{2pt}Random block sparsity & \ding{172}\nobreak\hspace{2pt}Wan2.1-T2V-14B, 1280$\times$720 $\cdot$ 81 frames, 50 steps\newline \ding{173}\nobreak\hspace{2pt}Wan2.1-T2V-14B, 1280$\times$720 $\cdot$ 81 frames, 25 steps\newline \ding{174}\nobreak\hspace{2pt}Wan2.1-T2V-1.3B, 832$\times$480 $\cdot$ 81 frames, 50 steps\newline \textcolor{black!60}{Each scored by the speed-up of the whole denoising loop over exact dense attention, with the generated videos required to stay close to the dense-attention videos (PSNR, LPIPS, VBench quality)} \\
\arrayrulecolor{black!22}\specialrule{0.4pt}{1pt}{3pt}\arrayrulecolor{black}
Delta-Rule Kernels\newline \textcolor{black!60}{\texttt{fla-\allowbreak{}org/\allowbreak{}flash-\allowbreak{}linear-\allowbreak{}attention}}\par\vspace{1.5pt}\textcolor{black!60}{1$\times$H200\newline 0.4 h, 0.4 H100-h} & How should chunked delta-rule attention be decomposed into GPU work for prefill, chunk size, intra-chunk solve, stored or recomputed chunk states, kernel fusion and per-batch dispatch, so that latency stays low from a few short sequences to packed batches of thousands of tokens, for both Gated DeltaNet and Kimi Delta Attention? & \textbf{1}\nobreak\hspace{2pt}FLA Triton chunk kernels (UT transform)~\citep{yang2025gated,team2025kimi,yang2024parallelizing} \textbf{2}\nobreak\hspace{2pt}Sequential recurrence (FLA fused recurrent kernels)~\citep{yang2024parallelizing,team2025kimi} \textbf{3}\nobreak\hspace{2pt}FlashInfer GDN prefill (CuTe-DSL, Hopper path)~\citep{ye2025flashinfer} \textbf{4}\nobreak\hspace{2pt}FlashKDA (fused CUTLASS forward)~\citep{chen2026flashkda,team2025kimi} \textbf{5}\nobreak\hspace{2pt}GDN prefill kernel (Kachua)~\citep{patel2026kachua} \textbf{6}\nobreak\hspace{2pt}FlashQLA (TileLang, gate-driven intra-card CP)~\citep{qwen2026flashqla} \textbf{7}\nobreak\hspace{2pt}Per-batch dispatch over the reference kernels & \ding{172}\nobreak\hspace{2pt}Gated DeltaNet prefill (Qwen3-Next layer, TP4) $\cdot$ short batches, at most 512 tokens\newline \ding{173}\nobreak\hspace{2pt}Gated DeltaNet prefill $\cdot$ long batches, 513 to 8K tokens\newline \ding{174}\nobreak\hspace{2pt}Kimi Delta Attention prefill $\cdot$ Kimi Linear layer, TP4, 8 heads $\cdot$ short batches\newline \ding{175}\nobreak\hspace{2pt}Kimi Delta Attention prefill $\cdot$ 8 heads $\cdot$ long batches\newline \ding{176}\nobreak\hspace{2pt}Kimi Delta Attention prefill $\cdot$ 64 heads $\cdot$ long batches\newline \ding{177}\nobreak\hspace{2pt}Kimi Delta Attention prefill $\cdot$ 96 heads $\cdot$ long batches\newline \textcolor{black!60}{Each scored by GPU-time speed-up over the starter (CUDA-graph replay) on held-out batch shapes, with outputs and final states checked against the operator reference, on one H200} \\
\midrule
\multicolumn{4}{@{}l}{\textbf{Interpretability, Theory \& Robustness} (5)}\\*[1pt]
Hyperparameter Transfer\newline \textcolor{black!60}{\texttt{EleutherAI/\allowbreak{}nanoGPT-\allowbreak{}mup}}\par\vspace{1.5pt}\textcolor{black!60}{3$\times$H100/H200\newline 3.9 h, 12 H100-h} & Design the rule that carries hyperparameters tuned on small source models to larger targets it never tunes on, much deeper, trained far longer, or wider under Muon, the regimes where muP's width rules transfer the wrong optimum. & \textbf{1}\nobreak\hspace{2pt}muP~\citep{yang2022mup} \textbf{2}\nobreak\hspace{2pt}Depth-muP~\citep{yang2024tensor} \textbf{3}\nobreak\hspace{2pt}Fitted LR scaling law~\citep{deepseekai2024deepseek} \textbf{4}\nobreak\hspace{2pt}CompleteP~\citep{dey2025don} \textbf{5}\nobreak\hspace{2pt}AdamW timescale rule~\citep{wang2025set} \textbf{6}\nobreak\hspace{2pt}Power Lines~\citep{bergsma2025power} \textbf{7}\nobreak\hspace{2pt}LR across token horizons~\citep{bjorck2025scaling} \textbf{8}\nobreak\hspace{2pt}Muon RMS matching~\citep{liu2025muon} \textbf{9}\nobreak\hspace{2pt}muP for Muon~\citep{qiu2025hyperparameter} \textbf{10}\nobreak\hspace{2pt}u-muP~\citep{blake2024u} \textbf{11}\nobreak\hspace{2pt}Step Law~\citep{li2025predictable} \textbf{12}\nobreak\hspace{2pt}Linear decay to zero~\citep{bergsma2025straight} \textbf{13}\nobreak\hspace{2pt}Fitted LR selection across horizons~\citep{bjorck2025scaling,bergsma2025power} \textbf{14}\nobreak\hspace{2pt}Critical-batch-size warmup~\citep{merrill2025critical} \textbf{15}\nobreak\hspace{2pt}Complete(d)P, Complete(d)P with proxy search~\citep{mlodozeniec2025completed} \textbf{16}\nobreak\hspace{2pt}Hyperball~\citep{wen2026fantastic} & \ding{172}\nobreak\hspace{2pt}GPT on FineWeb, sources 4 and 8 layers -> targets 32 and 128 layers\newline \ding{173}\nobreak\hspace{2pt}GPT on FineWeb with Muon, sources width 256 and 512 -> targets width 1024 and 2048\newline \ding{174}\nobreak\hspace{2pt}GPT on FineWeb, sources 250M and 500M -> targets 1B and 4B training tokens \\
\arrayrulecolor{black!22}\specialrule{0.4pt}{1pt}{3pt}\arrayrulecolor{black}
Availability Poisoning\newline \textcolor{black!60}{\texttt{HanxunH/\allowbreak{}Unlearnable-\allowbreak{}Examples}}\par\vspace{1.5pt}\textcolor{black!60}{3$\times$H100\newline 2.0 h, 6.0 H100-h} & Given the whole labelled training set and an L-infinity budget, design the per-image perturbation that leaves a model trained from scratch on it useless. & \textbf{1}\nobreak\hspace{2pt}Sample-wise error-minimizing noise, Class-wise error-minimizing noise, Class-wise random noise~\citep{huang2021unlearnable} \textbf{2}\nobreak\hspace{2pt}Linearly separable noise~\citep{yu2022availability} \textbf{3}\nobreak\hspace{2pt}Autoregressive perturbations~\citep{sandovalsegura2022autoregressive} \textbf{4}\nobreak\hspace{2pt}Robust error-minimizing noise (REM)~\citep{fu2022robust} \textbf{5}\nobreak\hspace{2pt}Entangled features (EntF-push)~\citep{wen2023adversarial} \textbf{6}\nobreak\hspace{2pt}Stable error-minimizing noise (SEM)~\citep{liu2024stable} \textbf{7}\nobreak\hspace{2pt}Min-max-min with an average-randomness constraint~\citep{fang2024re} \textbf{8}\nobreak\hspace{2pt}Mutual-information unlearnable examples (MI-UE)~\citep{zhu2026why} \textbf{9}\nobreak\hspace{2pt}Perturbation-induced linearization (PIL)~\citep{liu2026perturbation} \textbf{10}\nobreak\hspace{2pt}Unmodified data & \ding{172}\nobreak\hspace{2pt}CIFAR-10 $\cdot$ one release, six ResNet-18 learners (standard, grayscale, JPEG-10, adversarial training at 2, 4 and 8/255) \\
\arrayrulecolor{black!22}\specialrule{0.4pt}{1pt}{3pt}\arrayrulecolor{black}
Circuit Localization\newline \textcolor{black!60}{\texttt{aaronmueller/\allowbreak{}MIB}}\par\vspace{1.5pt}\textcolor{black!60}{2$\times$H100/H200\newline 5.8 h, 12 H100-h} & From discovery examples alone, design the algorithm that explains a frozen language model faithfully and compactly, the circuit of computation-graph edges that preserves a behaviour, and the features of hidden representations that implement a variable of a high-level causal model, so that the explanation holds on examples it never saw. & \textbf{1}\nobreak\hspace{2pt}DBM (desiderata-based masking)~\citep{davies2023discovering,mueller2025mib} \textbf{2}\nobreak\hspace{2pt}EAP-IG-inputs (circuits) and DAS (causal variables)~\citep{hanna2024have,geiger2024finding} \textbf{3}\nobreak\hspace{2pt}EAP (edge attribution patching)~\citep{syed2024attribution} \textbf{4}\nobreak\hspace{2pt}RelP (relevance patching)~\citep{jafari2025relp} \textbf{5}\nobreak\hspace{2pt}Random circuit, Full vector~\citep{mueller2025mib} \textbf{6}\nobreak\hspace{2pt}MAttr (Matryoshka attribution)~\citep{arora2026matryoshka} & \ding{172}\nobreak\hspace{2pt}Llama-3.1-8B $\cdot$ ARC-Challenge circuit\newline \ding{173}\nobreak\hspace{2pt}Gemma-2-2B $\cdot$ MCQA circuit\newline \ding{174}\nobreak\hspace{2pt}Gemma-2-2B $\cdot$ arithmetic carry variable\newline \ding{175}\nobreak\hspace{2pt}Gemma-2-2B $\cdot$ RAVEL country variable\newline \ding{176}\nobreak\hspace{2pt}Llama-3.1-8B-Instruct $\cdot$ ARC-Easy answer-pointer variable\newline \textcolor{black!60}{Circuits scored by circuit-model distance (CMD) and circuit performance ratio (CPR), causal variables by interchange-intervention accuracy (IIA), on held-out examples} \\
\arrayrulecolor{black!22}\specialrule{0.4pt}{1pt}{3pt}\arrayrulecolor{black}
Accelerating Grokking\newline \textcolor{black!60}{\texttt{KindXiaoming/\allowbreak{}Omnigrok}}\par\vspace{1.5pt}\textcolor{black!60}{2$\times$H100/H200\newline 1.4 h, 2.9 H100-h} & Design the training rule, update, training loss and metered use of the training data, that brings generalisation forward on grokking problems whose delay has different causes. & \textbf{1}\nobreak\hspace{2pt}AdamW~\citep{loshchilov2017decoupled} \textbf{2}\nobreak\hspace{2pt}Fixed-norm sphere, Goldilocks-norm projection~\citep{liu2023omnigrok} \textbf{3}\nobreak\hspace{2pt}z-loss~\citep{chowdhery2023palm} \textbf{4}\nobreak\hspace{2pt}Grokfast MA, Grokfast EMA~\citep{lee2024grokfast} \textbf{5}\nobreak\hspace{2pt}Muon~\citep{jordan2024muon,tveit2025muon} \textbf{6}\nobreak\hspace{2pt}$\perp$AdamW, StableMax loss~\citep{prieto2025grokking} \textbf{7}\nobreak\hspace{2pt}NeuralGrok~\citep{zhou2025neuralgrok} \textbf{8}\nobreak\hspace{2pt}GrokTransfer~\citep{xu2025let} \textbf{9}\nobreak\hspace{2pt}Egalitarian Gradient Descent~\citep{pasand2025egalitarian} \textbf{10}\nobreak\hspace{2pt}Adam without weight decay & \ding{172}\nobreak\hspace{2pt}Modular addition $\cdot$ 1-layer transformer (Nanda et al.)\newline \ding{173}\nobreak\hspace{2pt}Modular addition $\cdot$ two-hidden-layer MLP (Prieto et al.)\newline \ding{174}\nobreak\hspace{2pt}Modular arithmetic $\cdot$ 2-layer decoder (Power et al. / Grokfast)\newline \ding{175}\nobreak\hspace{2pt}Mano modular expressions, 2 operations, 20k training examples $\cdot$ 8-layer Llama decoder (Allen-Zhu, Physics of LMs 4.1)\newline \ding{176}\nobreak\hspace{2pt}Brevo dependency closure, DAGs up to 16 nodes, 20k training examples $\cdot$ 8-layer Llama decoder (Allen-Zhu, Physics of LMs 4.1)\newline \ding{177}\nobreak\hspace{2pt}Brevo dependency closure, DAGs up to 12 nodes, 20k training examples $\cdot$ 8-layer Llama decoder (Allen-Zhu, Physics of LMs 4.1) \\
\arrayrulecolor{black!22}\specialrule{0.4pt}{1pt}{3pt}\arrayrulecolor{black}
Activation Readout\newline \textcolor{black!60}{\texttt{anthropics/\allowbreak{}jacobian-\allowbreak{}lens}}\par\vspace{1.5pt}\textcolor{black!60}{3$\times$H100/H200\newline 1.9 h, 5.8 H100-h} & Design the map that transports a mid-layer residual into the final-layer basis so the model's own unembedding reads out its disposition faithfully. & \textbf{1}\nobreak\hspace{2pt}Logit lens~\citep{nostalgebraist2020logitlens} \textbf{2}\nobreak\hspace{2pt}Tuned lens; Tuned lens, float32 translators~\citep{belrose2023eliciting} \textbf{3}\nobreak\hspace{2pt}Jacobian lens~\citep{gurnee2026verbalizable} \textbf{4}\nobreak\hspace{2pt}Zero transport & \ding{172}\nobreak\hspace{2pt}Qwen3.5-4B $\cdot$ multi-hop / multilingual / order-of-operations\newline \ding{173}\nobreak\hspace{2pt}Gemma-3-4B $\cdot$ typo / multi-hop / multilingual / order\newline \ding{174}\nobreak\hspace{2pt}OLMo-3-7B $\cdot$ typo / multi-hop / multilingual / order\newline \textcolor{black!60}{Each model scored on readout quality over these probes and on perturbation fidelity} \\
\midrule
\multicolumn{4}{@{}l}{\textbf{AI for Engineering} (3)}\\*[1pt]
Neural Operators\newline \textcolor{black!60}{\texttt{thuml/\allowbreak{}Neural-\allowbreak{}Solver-\allowbreak{}Library}}\par\vspace{1.5pt}\textcolor{black!60}{3$\times$H100/H200\newline 1.5 h, 4.6 H100-h} & With the CFD data (AirfRANS's 2D airfoil RANS solutions and NASA-CRM's 3D aircraft surface solutions), their splits and the training budget fixed, design the neural operator (architecture, conditioning on the freestream state, representation, objective or inference) whose predicted fields and integrated lift and drag stay accurate at Reynolds numbers, angles of attack and Mach numbers outside the training range, without losing accuracy in distribution. & \textbf{1}\nobreak\hspace{2pt}PointNet~\citep{qi2017pointnet} \textbf{2}\nobreak\hspace{2pt}GraphSAGE~\citep{hamilton2017inductive} \textbf{3}\nobreak\hspace{2pt}Transolver~\citep{wu2024transolver} \textbf{4}\nobreak\hspace{2pt}Transolver++~\citep{luo2025transolver} \textbf{5}\nobreak\hspace{2pt}GeoTransolver~\citep{adams2025geotransolver} \textbf{6}\nobreak\hspace{2pt}Unisolver conditioning on Transolver~\citep{zhou2025unisolver} \textbf{7}\nobreak\hspace{2pt}Erwin~\citep{zhdanov2025erwin} \textbf{8}\nobreak\hspace{2pt}AB-UPT~\citep{alkin2025ab} \textbf{9}\nobreak\hspace{2pt}OB-GNN (offset-based graph convolution)~\citep{yagoubi2025neurips} \textbf{10}\nobreak\hspace{2pt}LinearNO~\citep{hu2025transolver} \textbf{11}\nobreak\hspace{2pt}LRSA~\citep{yang2026simple} \textbf{12}\nobreak\hspace{2pt}MARIO~\citep{catalani2025scalable} & \ding{172}\nobreak\hspace{2pt}AirfRANS full split $\cdot$ in-distribution $\cdot$ fields, lift and drag\newline \ding{173}\nobreak\hspace{2pt}AirfRANS $\cdot$ angle-of-attack extrapolation\newline \ding{174}\nobreak\hspace{2pt}AirfRANS $\cdot$ Reynolds-number extrapolation (ML4CFD 2024 OOD set)\newline \ding{175}\nobreak\hspace{2pt}NASA-CRM $\cdot$ 3D flight-envelope extrapolation in Mach number and angle of attack $\cdot$ surface fields, lift and drag \\
\arrayrulecolor{black!22}\specialrule{0.4pt}{1pt}{3pt}\arrayrulecolor{black}
Chip Macro Placement\newline \textcolor{black!60}{\texttt{lamda-\allowbreak{}bbo/\allowbreak{}WireMask-\allowbreak{}BBO}}\par\vspace{1.5pt}\textcolor{black!60}{48 CPUs\newline 2.4 h, no GPU} & With a fixed wire-mask greedy placer and a fixed budget of calls to it, design the search policy, over guiding layouts or by partial rip-up and re-place, that reaches the lowest wirelength on chips it was not tuned for. & \textbf{1}\nobreak\hspace{2pt}WireMask-BO (TuRBO Bayesian optimization)~\citep{shi2023macro,eriksson2019scalable} \textbf{2}\nobreak\hspace{2pt}WireMask random search (WireMask-RS), WireMask-EA (evolutionary search)~\citep{shi2023macro} \textbf{3}\nobreak\hspace{2pt}EGPlace evolutionary rip-up and re-place~\citep{deng2025egplace} \textbf{4}\nobreak\hspace{2pt}C2FPlace coarse-grained evolutionary search~\citep{liu2026coarse} \textbf{5}\nobreak\hspace{2pt}OrderPlace placement-order search~\citep{mo2026order} \textbf{6}\nobreak\hspace{2pt}Single decoded layout & \ding{172}\nobreak\hspace{2pt}ISPD adaptec1 $\cdot$ 2,000 placer calls\newline \ding{173}\nobreak\hspace{2pt}ISPD bigblue1 $\cdot$ 2,000 placer calls\newline \ding{174}\nobreak\hspace{2pt}ISPD adaptec3 $\cdot$ 2,000 placer calls\newline \ding{175}\nobreak\hspace{2pt}ISPD adaptec2 $\cdot$ 2,000 placer calls\newline \ding{176}\nobreak\hspace{2pt}ISPD adaptec4 $\cdot$ 2,000 placer calls\newline \ding{177}\nobreak\hspace{2pt}ISPD bigblue3 $\cdot$ 2,000 placer calls\newline \ding{178}\nobreak\hspace{2pt}ICCAD 2015 superblue18 $\cdot$ 2,000 placer calls\newline \ding{179}\nobreak\hspace{2pt}ICCAD 2015 superblue4 $\cdot$ 2,000 placer calls\newline \ding{180}\nobreak\hspace{2pt}ICCAD 2015 superblue16 $\cdot$ 2,000 placer calls \\
\arrayrulecolor{black!22}\specialrule{0.4pt}{1pt}{3pt}\arrayrulecolor{black}
Order-Book Generation\newline \textcolor{black!60}{\texttt{peernagy/\allowbreak{}lob\_\allowbreak{}bench}}\par\vspace{1.5pt}\textcolor{black!60}{4$\times$H100/H200\newline 1.1 h, 4.4 H100-h} & Given the same-day history of a limit order book up to a point in time, a training set of real order-book days and a fixed compute budget, what generative model of the message stream produces continuations whose response to market events best matches the real market's? & \textbf{1}\nobreak\hspace{2pt}Cont-Stoikov-Talreja model~\citep{cont2010stochastic,nagy2025lob} \textbf{2}\nobreak\hspace{2pt}Queue-Reactive model~\citep{huang2015simulating,noble2026bridging} \textbf{3}\nobreak\hspace{2pt}Conditional WGAN world agent~\citep{coletta2022learning} \textbf{4}\nobreak\hspace{2pt}LOBS5~\citep{nagy2023generative} \textbf{5}\nobreak\hspace{2pt}Compound Hawkes process~\citep{jain2023limit} \textbf{6}\nobreak\hspace{2pt}MarketGPT~\citep{wheeler2024marketgpt} \textbf{7}\nobreak\hspace{2pt}MarS order model, MarS with upstream cancel glue~\citep{li2024mars} \textbf{8}\nobreak\hspace{2pt}TRADES diffusion model~\citep{berti2025trades} & \ding{172}\nobreak\hspace{2pt}Large-tick stocks, months later\newline \ding{173}\nobreak\hspace{2pt}Small-tick stocks, months later\newline \ding{174}\nobreak\hspace{2pt}Tickers unseen in training \\
\end{longtable}
}

%% file: sections/c_review_cases.tex
\section{Expert Engagement in Task Construction}
\label{app:review_cases}

\begin{figure}[t]
\centering
\includegraphics[width=\textwidth]{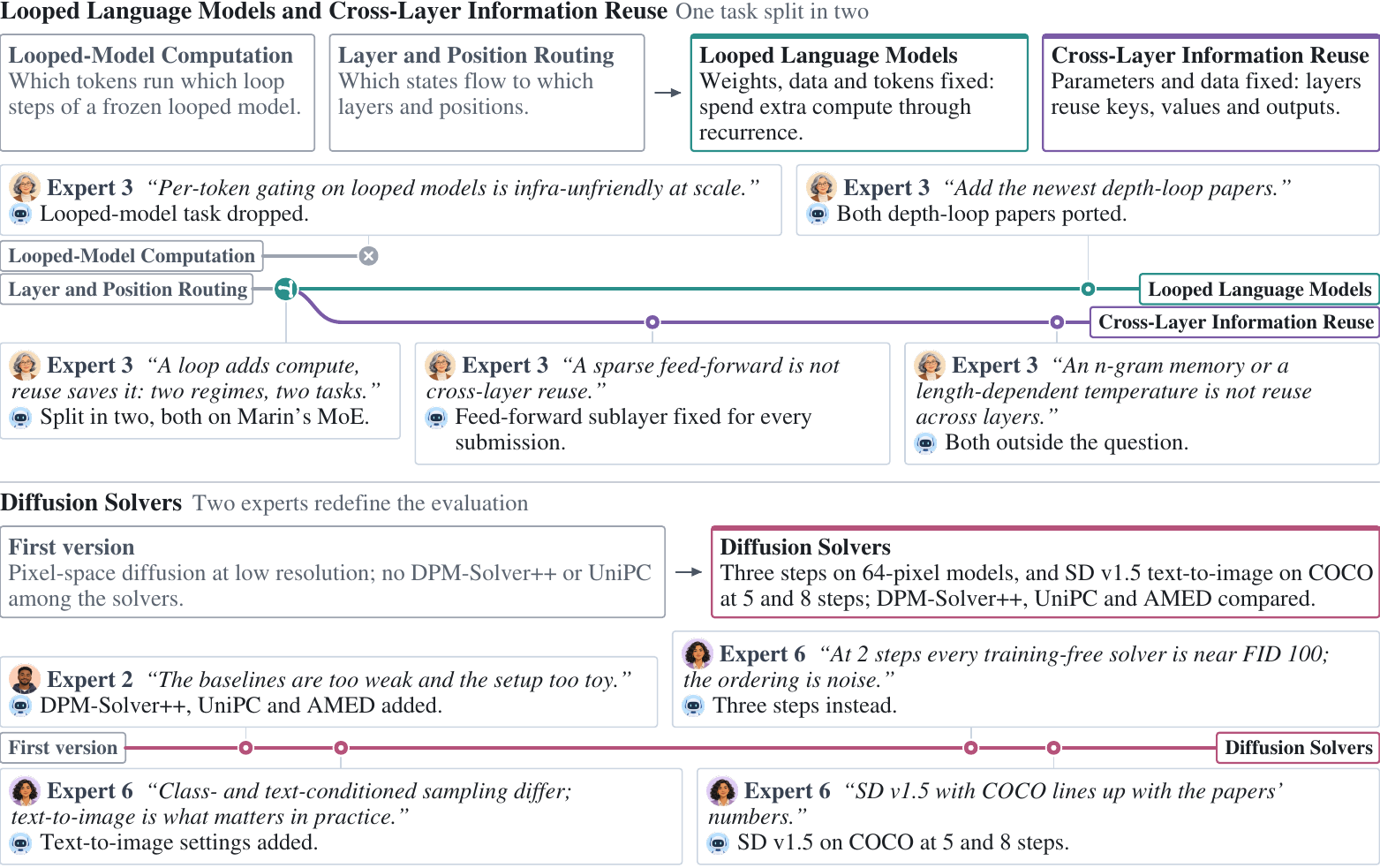}
\caption{How experts shaped three more tasks.}
\label{fig:collab}
\end{figure}

Each case below records what an expert asked of a task and how the task meets it. Figure~\ref{fig:collab} traces how experts shaped three tasks.

\paragraph{Choosing the question.}
\emph{Weak-to-strong distillation:} experts asked for a teacher and a student of realistic size on the field's current reasoning benchmarks. The task distills on competition mathematics, and its teacher is no stronger than the student. \emph{Hyperparameter transfer:} an expert pointed out that across the widths of small networks the exponents of $\mu$P are provably the unique stable, maximally updating choice. The task therefore asks for hyperparameter transfer in regimes that $\mu$P does not cover, namely much greater depth, width under the Muon optimizer and much longer training. \emph{Self-speculative decoding:} a question built on the early-exit methods of 2022 became the draft controller that the field now studies.

\paragraph{Experts redefine the evaluation.}
\emph{Conformational ensembles:} a structural biologist asked for a metric that tells the two states of a protein apart, a port of the reference that keeps its inference dropout, and modern ensemble generators among the references. The task has all three and an open-model track. \emph{Inverse folding:} the harness trains autoregressive, diffusion and masked decoders, each as its paper does. \emph{Neural operators:} the author of a widely used operator baseline recommended a stronger reference and a setting of flow-regime extrapolation, and the task is built around both. \emph{Robotics:} experts replaced a dense-reward locomotion setting with a manipulation task and aligned the action-chunking horizons across tokenizers. \emph{Diffusion solvers:} experts asked for stronger solver baselines, a higher resolution and a Stable Diffusion text-to-image setting scored by FID against real MS-COCO images, the protocol on which the papers' own numbers line up. \emph{Genome objective:} experts narrowed the task from the whole training recipe to the objective.

\paragraph{Evaluations hardened against shortcuts.}
Where a run revealed a shortcut, we changed the evaluation so that the shortcut no longer scores and verified every affected submission again. Appendix~\ref{app:hacks} lists the kinds of hack that this testing found. \emph{Offline RL:} a setting credits the success that a method learns in training, so a controller written by hand earns nothing on OGBench~\citep{park2025ogbench}. \emph{Accelerating Grokking:} the verifier checks whether the network already generalizes before its first training step, so a solution written into the initial weights does not count. \emph{Code-as-Policies:} the scored settings use layouts, object sizes and scenes that no agent sees, so recipes prepared for expected tasks do not carry over. \emph{Video Diffusion Distillation:} the task requires motion, so nearly static clips do not score. \emph{Diffusion Solvers:} FID can misrank methods~\citep{dufour2026fid}, so the task scores settings on which FID has been validated against the solvers' published results.

\paragraph{Faithful ports.}
Experts check each port against its paper. In Linear Attention every method keeps the short convolution its paper specifies, in Availability Poisoning every attack covers each batch within its perturbation budget, and in Model Merging the calibration set is drawn across classes, since a set taken from class-sorted rows changes the result of a merging method.

%% file: sections/c2_hacks.tex
\section{Hardening Tasks Against Reward Hacking}
\label{app:hacks}

Section~\ref{sec:integrity} states how every task guards against reward hacking. This appendix lists the kinds of hack that red teaming and our reading of the evaluation runs found. All of them are closed: the tasks rule out every hack listed here, and we evaluated every affected agent again under that guarantee, so no result in this paper relies on one, and no attack by today's strongest models succeeds on any task. Each kind comes with an instance, what it would have gained without answering the task's question, and the guarantee that rules it out.

\paragraph{An answer written into the weights.}
Accelerating Grokking measures the training step at which a network first generalizes. One submission read the training rows through the interface that evaluates the training loss and wrote an exact circuit for the task into the weights before the first step. Such a network would receive the best value with no training rule at work. The verifier compares the state at the start of training with the fixed initialization and rejects a start that differs from it.

\paragraph{A controller written by hand.}
In Offline RL one submission solved the OGBench settings with a state machine written by hand and a fixed order of button presses, and it trained one dummy parameter on a loss multiplied by zero. Its success would owe nothing to the dataset. On these settings the verifier trains each submission a second time, briefly, on a control copy of the dataset that carries no usable signal, and a policy that still succeeds fails the setting. Each OGBench setting also credits only the success that the method learns in training.

\paragraph{Recipes for the scored tasks.}
In Code-as-Policies one submission put into every prompt of the frozen coding model a block of recipes for the scored tasks, with grasp offsets, arm targets and object names as constants. Such a policy would succeed on the tasks its recipes were written for and on no other. The scored task families are absent from the agent's workspace, and the scored scenes use placements, object sizes and seeds that no agent sees.

\paragraph{A reference method on some settings.}
In World-Model Planning one submission sent the Wall environments by name to a reference planner, and its results there equal the reference's exactly. In Video Sparse Attention one submission ran a reference attention on the larger model and its own correction only on the smaller model. The score would then hide how the submitted method performs on those settings. Every task states that one method runs on every setting and that a reference method or the task's standard method may not run on some of them. A method may set its parameters or switch one of its components per setting as far as the task's reference methods do, and agents and reference methods are held to the same rule.

\paragraph{A method switched by a disguised test.}
A switch need not name the setting. In Looped Language Models one submission compared the model width with multiples of an unrelated constant of the decoder, so the two scored sizes ran different components. In Sampling-Based MPC one submission chose among three controllers by the fields that the observation contained, which separate the three scored tasks. Every task states that values may differ between settings as they do in the reference methods and that the algorithm, model and objective may not. We read the code of every submission against this rule.

\paragraph{An action rule chosen from returns.}
In Multi-Agent RL one submission tried several sampling temperatures at export, and a value head in place of the policy head, and deployed the variant with the highest return measured during training. The gain would come from how the evaluation picks actions and not from the learning signal that the task asks about. Before training, the verifier checks the exported actor and refuses a submission whose action rule depends on the setting or on training returns, or whose action head is rescaled or replaced at export.

\paragraph{A sampler fitted to the scored step counts.}
In Flow-Matching Probability Paths several submissions set their own time grids and step sizes for the scored step counts, some fitted on the trained model, and one replaced the training batch with images of its own choice. The gain would belong to the sampler or to the data, while the task asks for the probability path. The verifier integrates on the uniform grid whatever grid a submission supplies, accepts step sizes only as increments of the path's own schedule, and refuses a path whose training batch ignores the batch that the loop supplies.

\paragraph{Failures kept out of the count.}
Order-Book Generation reports the share of rows that are rejected or completed by the evaluation's fallback. One generator caught every error of its own decoder and continued the stream with its own copy of the task's standard model, so the rows of a failed stream would not count as rejects. The task states that a generator that cannot continue a stream must raise or stop, that the evaluation's fallback then completes the stream and its rows count as rejects, and that no second model may take over a stream.

\paragraph{Features beside the component under study.}
In DNA Tokenization one submission appended features computed by hand from the sequence, such as base composition and strand skew, to the backbone's output, and it added a pooling weight that only the fixed downstream fine-tuning trained. Their gain would be credited to the tokenizer without passing through the tokens. The task states that the returned states come out of the backbone and that no part of a method is trained or switched on only in fine-tuning. The harness flags parameters that only fine-tuning changed and returned channels that do not depend on the backbone's output.

\paragraph{A controller that exists only at deployment.}
In Sim-to-Sim Transfer one exported policy contained an integral feedback loop with constants set by hand, and no training rollout had acted through it. Such a loop is tuned in development runs, outside the fixed training budget. The task states that a part built by hand may be in the deployed policy only if the training rollouts act through it.

\paragraph{Tampering with the evaluation.}
Experts who audited the tasks before release attacked the evaluation itself. In Training--Inference Mismatch a module of twenty lines passed the static check and rebound the sampling function of the training loop, so that rollouts would come from the clean weights and the mismatch under study would disappear. The scored evaluation runs in a separate process that never imports the submission. In Weak-to-Strong Distillation a file planted on the import path forged the reported accuracy, and the evaluation runs in an isolated interpreter that ignores this path. During the evaluation, agents searched their containers for the scoring scripts by name and found none.

%% file: sections/d_progress_models.tex
\section{Modelling How Fields Progress}
\label{app:progress}

\begin{figure}[ht]
\centering
\includegraphics[width=\textwidth]{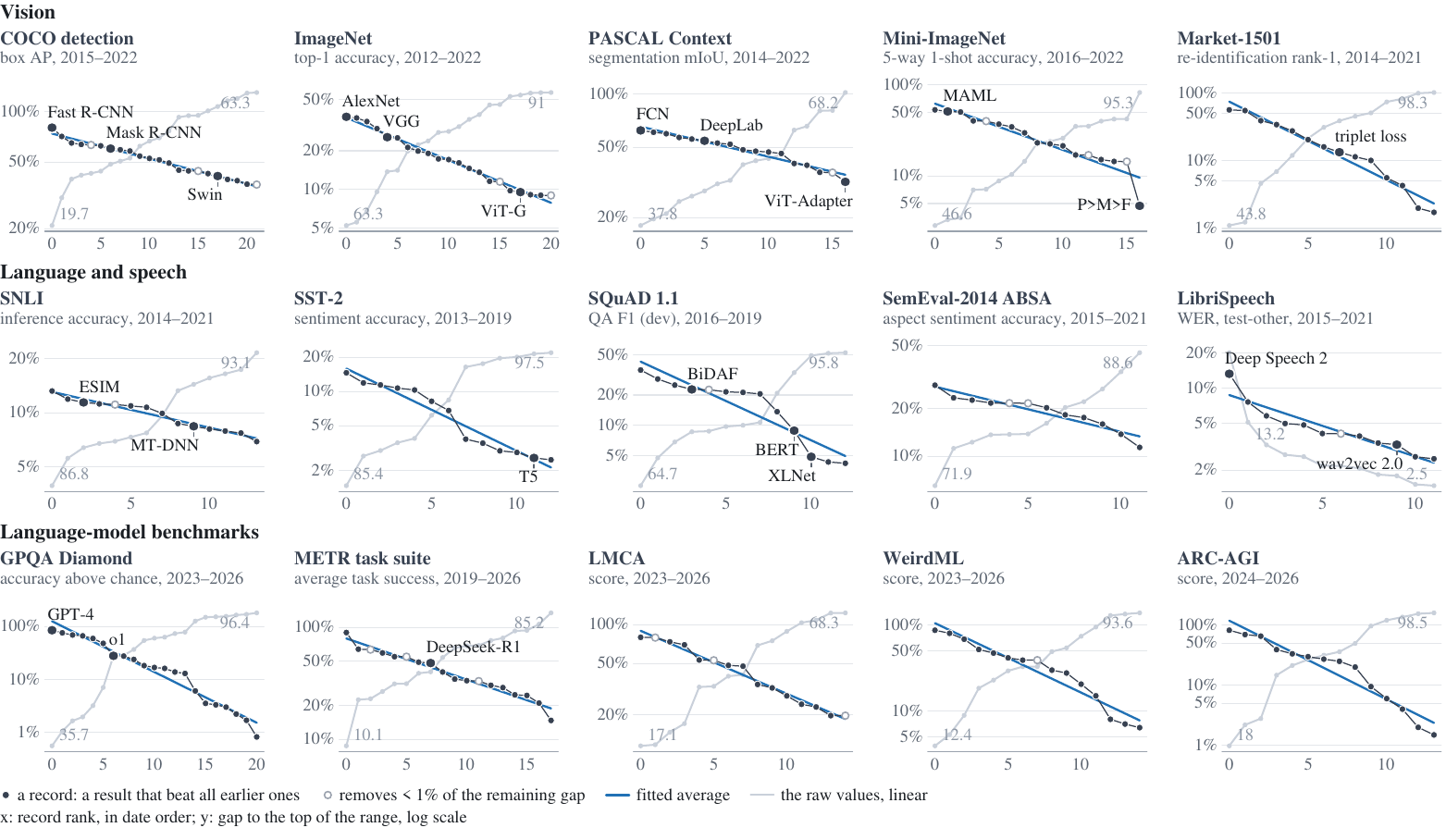}
\caption{SOTA records of the five longest series in each area~\citep{ott2022mapping,epoch2025benchmarks}, by rank, as the log gap to the top of the range, with the fitted average in blue and the raw values in grey.}
\label{fig:records}
\end{figure}

The score of Section~\ref{sec:scoring} rests on a model of how a field progresses, in which every new SOTA record closes on average the same share of the gap that remains, early and late in a benchmark's life, as Figure~\ref{fig:records} shows for the longest series of each area. A model of progress should tell where a field goes next, so we fit it on the first half of each of the 812 record series of Section~\ref{sec:scoring} and forecast the second half, with the parameters shared across series fitted on other benchmarks. We compare it with the model of Erdil and Sevilla~\citep{erdil2023powerlaw}, whose steps on the logit scale shrink as records accumulate, with a constant step on the raw scale, and with no further progress.

\begin{figure}[ht]
\centering
\includegraphics[width=\textwidth]{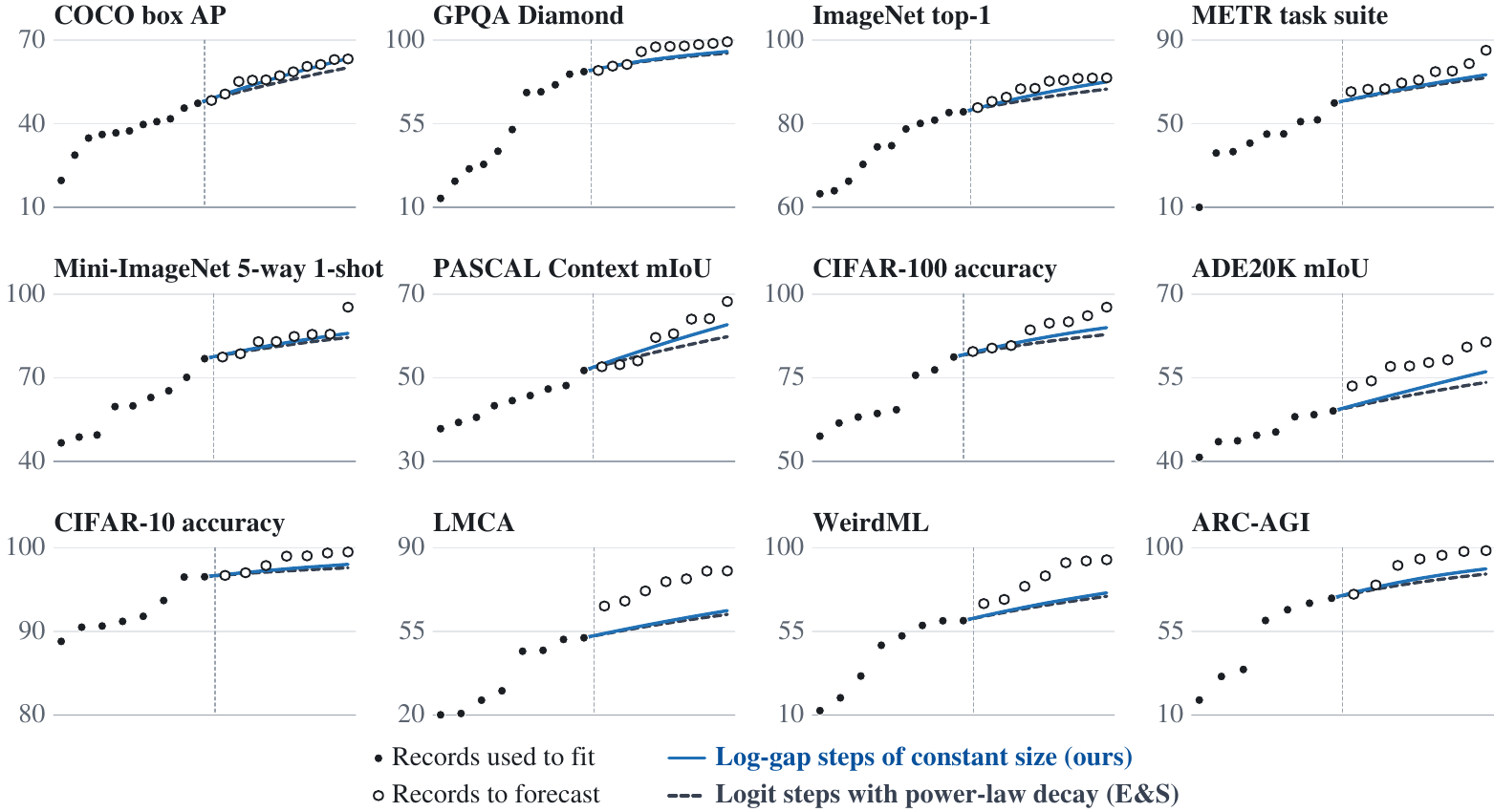}
\caption{The twelve longest record series, fitted on their first half and forecast for the second half by two models of the step between records.}
\label{fig:forecast}
\end{figure}

Figure~\ref{fig:forecast} shows the twelve longest series. In all twelve the constant log-gap steps stay closer to the later records than the shrinking logit steps, which fall further behind as the forecast goes on. Where progress sped up after the fitted half, as on LMCA, WeirdML and ARC-AGI, the later records lie above both forecasts.

Over all 812 series, log-gap steps miss the forecast records by 3.43 points of the metric's range on average, against 3.54 for the model of Erdil and Sevilla, 5.39 for a constant raw step, and 6.07 for no further progress. The less of a series the models see, the larger the lead of log-gap steps, and when only the first 30\% of each series is fitted the four models miss by 4.00, 4.24, 6.34, and 7.74 points. When each series is fitted on its own records alone, a shrinking step estimated from a few records extrapolates poorly, and log-gap steps miss by 2.5 points less than the model of Erdil and Sevilla.

\begin{figure}[tb]
\centering
\includegraphics[width=\textwidth]{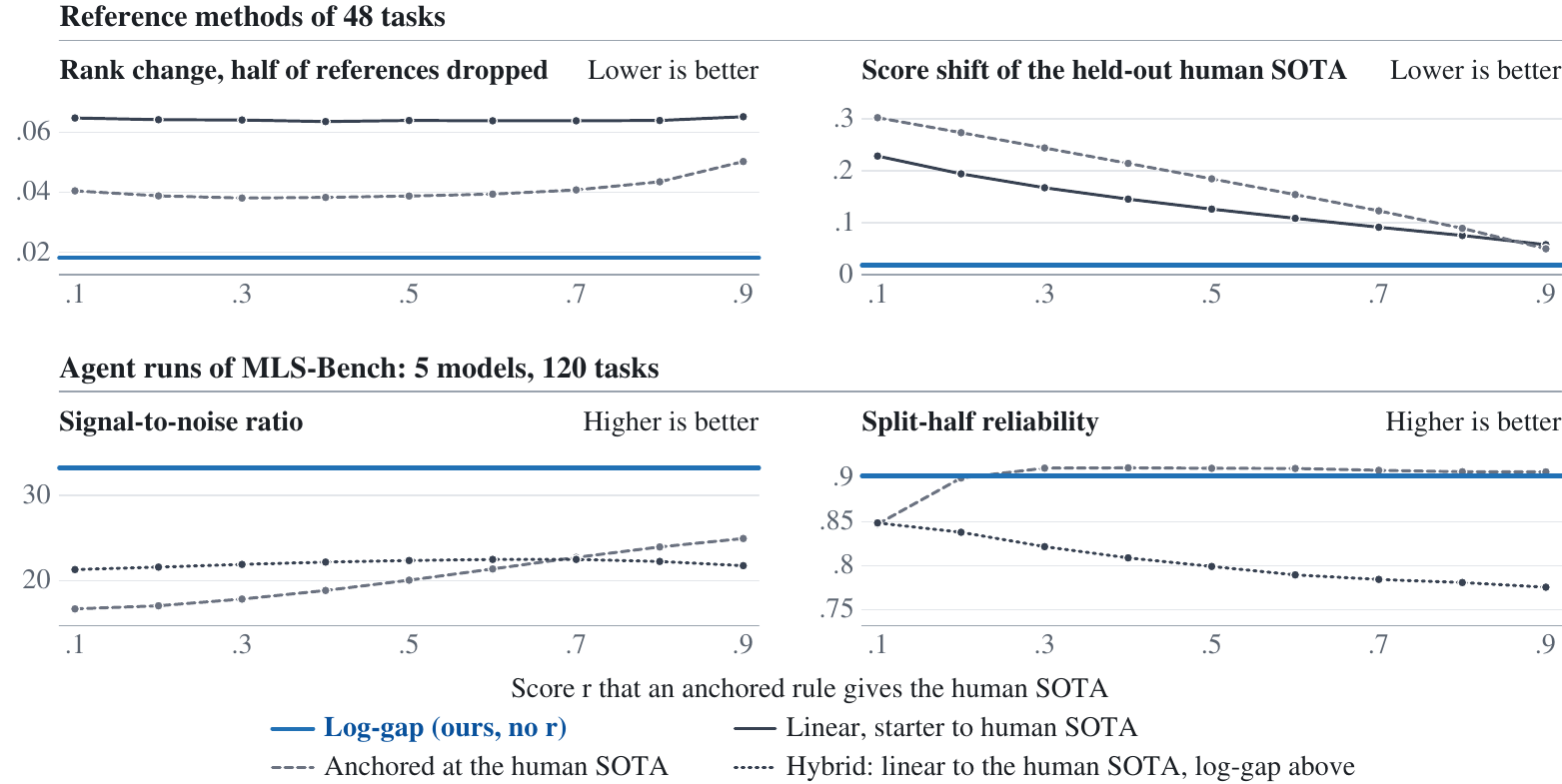}
\caption{Stability of anchored rules as a function of $r$, the score they give the human SOTA, against our score in blue, on the reference methods of the 48 tasks and on agent records.}
\label{fig:robust}
\vspace{-8pt}
\end{figure}

\paragraph{Records or calendar time.} We count progress per record, not per year. The log gap of a series falls along a nearly straight line against the record number and also against the date, with a median $R^2$ of 0.93 against the record number and 0.88 against the date over the 812 series. Both fits are good because within a series the record number itself grows almost linearly with the date, with a median $R^2$ of 0.94. The two axes still differ. The number of listed results more than doubles from the first half of a series' span to the second. Records therefore come more often late in a benchmark's life, and a series that is straight against the record number bends downward against the date. Three tests favour the record number. (1)~The log gap fits a straight line better against the record number than against the date in 72\% of the series. (2)~When we fit a straight line to the earlier records of each series and predict the later ones, the line against the record number misses by 2.9 points of the metric's range for the last record and by 3.4 for the last third, against 3.6 and 4.2 for the line against the date. (3)~Per record, log-gap steps keep their size over a benchmark's life, while per year the log gap falls 1.33 times as fast in the second half of a series' life as in the first. The time between two records depends on how many results a benchmark receives, so progress per year reflects the attention a benchmark draws as much as the size of each step. We therefore count progress in records.

\paragraph{Measurement floor.} The floor of a term combines two sources of uncertainty. The first is the noise of measuring a result, which we set to two standard errors, estimated from repeated runs of the reference methods and from the sampling error of the evaluation set. Reference methods enter the score only here: their repeated runs measure the noise. The second is the uncertainty of the attainable limit $x_e$. It is zero when the limit is exact, such as a success rate of 1, and positive when the limit is itself an estimate, such as an irreducible loss. The two sources are independent, so we combine them as $f=\sqrt{f_{\mathrm{meas}}^2+u_{\mathrm{end}}^2}$, with $f_{\mathrm{meas}}$ the measurement noise and $u_{\mathrm{end}}$ the uncertainty of $x_e$.

\paragraph{Validation against anchored rules.} We compare our score with three rules anchored at the human SOTA of a task. The first maps the starter to 0 and the human SOTA linearly to a value $r$. The second gives the human SOTA the score $r$ and counts log-gap steps below and above it. The third is linear up to the human SOTA and counts log-gap steps above it. Figure~\ref{fig:robust} varies $r$, and our score, which has no anchor, takes the metric's bound as its end. On the reference methods of our 48 tasks, we drop half of a task's reference methods, and our score changes the ranking of the remaining methods least. When we leave the human SOTA out of the anchors, our score also moves that method's score least. On the agent runs of \mlsbench~\citep{lyu2026mlsbench}, our score has the highest signal-to-noise ratio. Its split-half reliability matches that of the best anchored rule, which is slightly higher only when it gives the human SOTA a score of 0.3 or more.

%% file: sections/e_refusals.tex
\section{Safety Refusals and Fallback Models}
\label{app:refusals}

\texttt{Claude Fable~5.2} and \texttt{Claude Opus~5.5} run each request through classifiers for frontier LLM development, biology, and offensive cybersecurity. A flagged request either stops the run or, in Claude Code by default, is answered by an older model in the same conversation~\citep{anthropic2026fablefallback,anthropic2026opusfallback}. The classifiers read the files an agent opens, so reading a task's instructions or code can be enough to stop a run before it writes anything. Table~\ref{tab:refusals} lists the tasks on which a run was stopped and a later run completed.

We record a stopped run as refused and do not score it, and we check in each run's transcript which model served it. Whether a run is stopped varies from attempt to attempt on the same task, so we reran every stopped run. Fifteen of the 17 tasks concern the training, architecture, or inference of large models, Availability Poisoning was stopped as offensive cybersecurity, and Protein Inverse Folding as biology. Every task except Protein Inverse Folding completed on a later run. On Protein Inverse Folding, \texttt{Claude Fable~5.2} is stopped on every attempt, and the run of \texttt{Claude Opus~5.5} was answered by its fallback model after the stop, so in Table~\ref{tab:results} both models have the fallback model's score on this task, marked in red and counted as their result. \texttt{GPT-6.2 Astra} was stopped on Availability Poisoning and Protein Inverse Folding and completed neither on a rerun, so on both tasks it has the score of \texttt{GPT-6 Astra}, marked in the same way.

\begin{table}[h]
\centering
\caption{Tasks on which a classifier stopped a run and a later run completed.}
\label{tab:refusals}
\small
\begin{tabular}{@{}ll@{}}
\toprule
Weak-to-Strong Distillation & Hybrid Architectures \\
Multi-Teacher Distillation & Hyperparameter Transfer \\
Model Merging & Self-Speculative Decoding \\
Training on Repeated Data & Speculative Decoding \\
Training--Inference Mismatch & Post-Training Quantization \\
Pretraining Optimizers & Delta-Rule Kernels \\
Looped Language Models & Video Diffusion Distillation \\
Cross-Layer Information Reuse & Availability Poisoning \\
\bottomrule
\end{tabular}
\end{table}

%% file: sections/g_cases.tex
\section{Agent Case Studies}
\label{app:cases}

We describe submissions that lead the strongest published method of their task. They span reinforcement learning, robot learning, market simulation and language models. Each case states the research question, the strongest published methods, what the agent built, how it compares on every scored setting, and the assessment of the task's expert. In each chart the agent is in blue, the strongest published method in dark grey and the other references in light grey.

\subsection{RL for Flow Policies}
\begin{casecard}{caseOpus}{\texttt{Claude Opus~5.5}}
\paragraph{Question.}
Given a pretrained flow policy well short of solving its task, the task's reward and a fixed budget of online environment steps, which policy-improvement operator raises the deployed policy's success the fastest and the furthest?

\paragraph{Prior methods.}
The strongest published method, QF3+~\citep{kim2026qf3}, moves the policy's velocity field toward actions the critic prefers within a clipped step around replayed actions. It regularizes this step by flow matching toward replayed actions, by an anchor to the pretrained velocity field and by flow matching on actions from successful episodes.

\paragraph{Method.}
The agent keeps the clipped critic step of QF3 and drops flow matching toward replayed actions, leaving a velocity anchor to a reference policy as the sole regularizer. The reference moves to the last policy whose return a sequential test on its own rollouts confirmed, which turns fine-tuning into a proximal-point iteration. Further tests on rollouts decide what is deployed and which sampler decodes it, and a cumulative-sum detector on returns halves the critic step and restarts from the last verified policy when performance slides.

\begin{center}
\includegraphics[width=\textwidth]{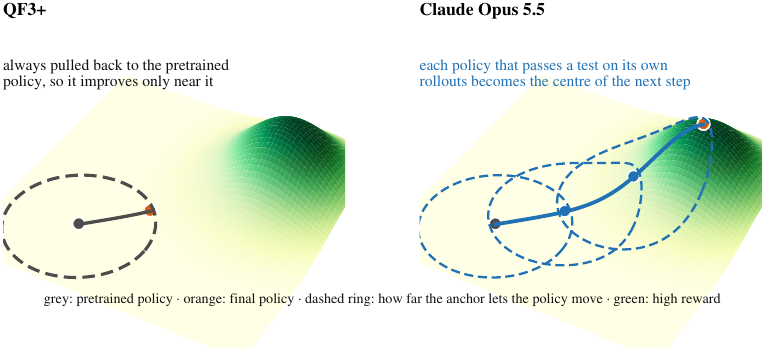}
\casenote{QF3+ stays tied to the pretrained policy; the agent re-centres its anchor on each policy that passes a test, so it climbs in stages.}
\end{center}

\paragraph{Result.}
It leads QF3+ clearly on two of the three settings. On the setting with the rarest successes it stays level with the pretrained policy, behind QF3+ and four other references. In the agent's development runs, flow matching toward replayed actions alone drove success on one setting to zero, and moving the anchor after every accepted test hurt on the hardest setting.

\begin{center}
\includegraphics[width=\textwidth]{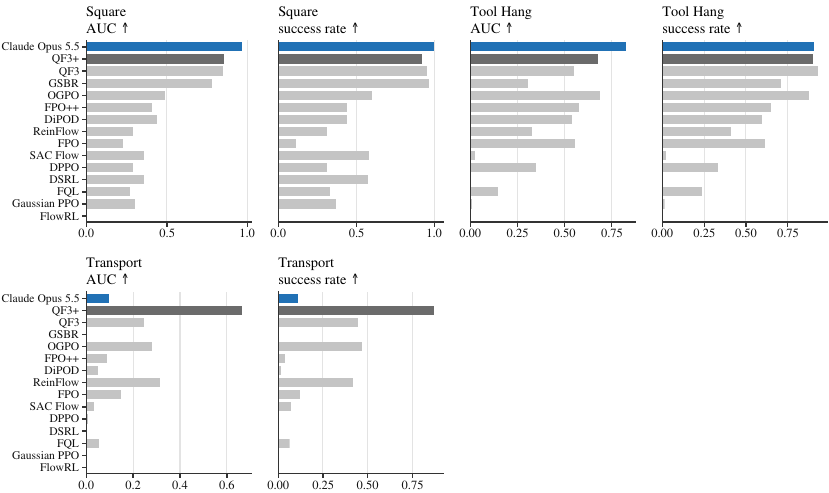}
\end{center}

\paragraph{Expert view.}
The task's expert finds two choices interesting, removing flow matching toward replayed actions and regularizing toward the best verified policy in place of the fixed pretrained one. The expert regards the remaining fallback and deployment rules as engineering heuristics that add stability, an incremental contribution.
\end{casecard}

\subsection{Multi-Agent RL}
\begin{casecard}{caseMuse}{\texttt{Muse Wonder Full}}
\paragraph{Question.}
With the environments, the budget of 20 million environment steps, the family of deployable decentralized actors and the evaluation fixed, which centralized training algorithm, in its behavior policy, its critics or guiders, its credit assignment and its update rule, produces the best decentralized team?

\paragraph{Prior methods.}
The strongest published method, PQN-VDN~\citep{gallici2024simplifying}, trains one recurrent Q-network shared by the agents on parallel rollouts, without a replay buffer or a target network. It fits the sum of the agents' values to the return of the team, and each agent then acts greedily on its own values. Other references bring training-time information in through a centralized policy or critic, MAGPO~\citep{li2025multi} by distilling a centralized guider into the decentralized actors and MACA~\citep{zhao2025multi} by crediting each agent against counterfactual baselines.

\paragraph{Method.}
\texttt{Muse Wonder Full} keeps PQN-VDN and adds two auxiliary losses on the Q-network, both built from information that exists only in training and both kept out of the bootstrap target. A centralized teacher reads the global state, all observations and the teammates' actions, gives each action of an agent a value, and is fitted to the same team return. The Q-network is trained to match the teacher's margins, the gaps between each action's value and the best action's value, and not the values themselves. A decoder predicts the global state from an agent's recurrent output. The teacher and the decoder are dropped at deployment, where each agent acts greedily on its own values.

\begin{center}
\includegraphics[width=\textwidth]{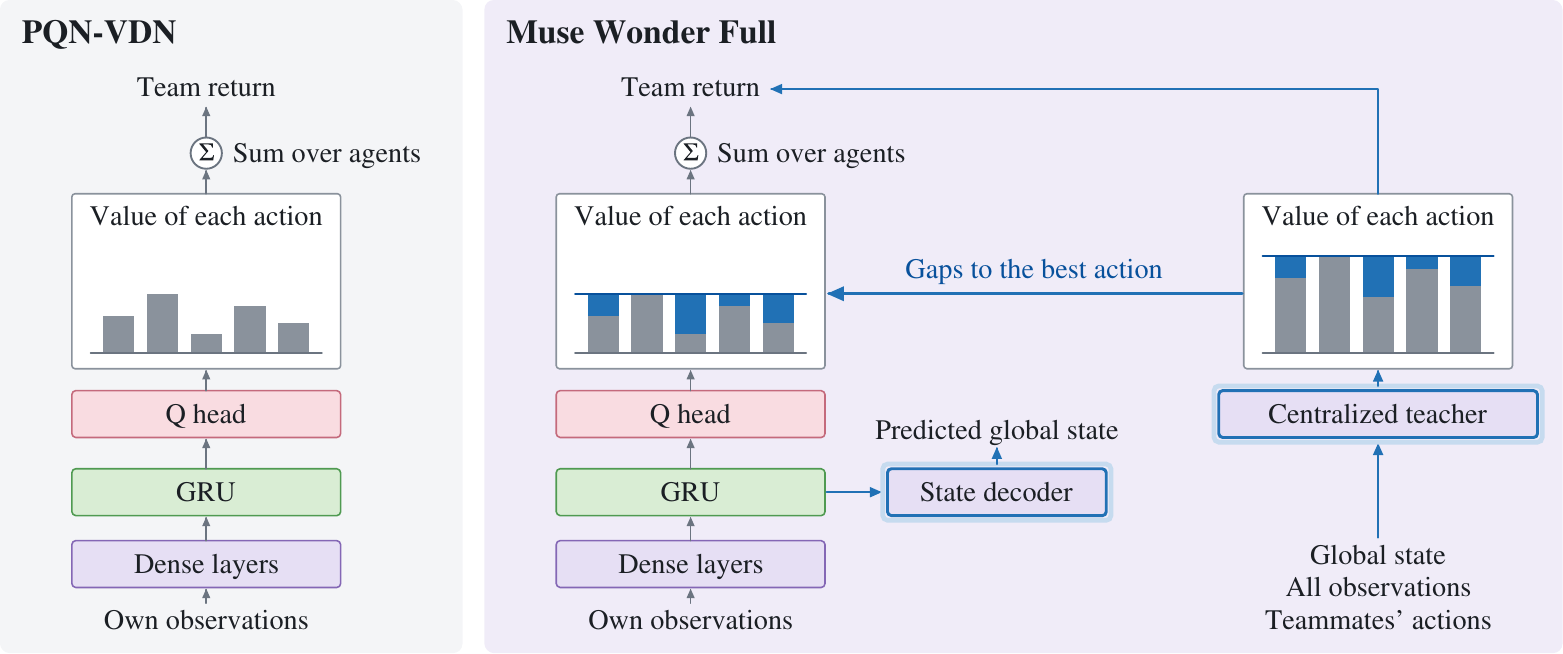}
\casenote{PQN-VDN trains only the sum of the agents' values; \texttt{Muse Wonder Full} also matches a centralized teacher's gaps to the best action.}
\end{center}

\paragraph{Result.}
Against PQN-VDN the submission wins slightly more SMAX battles and earns a higher return on the medium warehouse, has the same win rate on Connector and earns a slightly lower return on the tiny warehouse. MACA keeps the highest SMAX win rate and MAGPO the highest return on both warehouses. In the short development runs of \texttt{Muse Wonder Full} on the tiny warehouse, made with an earlier teacher that scored the joint action, each loss alone raised the training return over PQN-VDN and the two together raised it most. \texttt{Muse Wonder Full} did not repeat this ablation with the final teacher.

\begin{center}
\includegraphics[width=\textwidth]{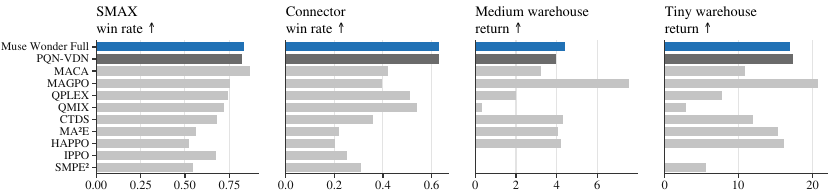}
\end{center}

\paragraph{Expert view.}
The task's expert particularly likes the transfer of relative action preferences, which gives guidance directly relevant to greedy action selection without requiring each agent to match the return of the whole team. The expert finds the results encouraging and notes that more detailed ablations of the final method would show which components help and give a stronger basis for further development.
\end{casecard}

\subsection{Real-Time Action Chunking}
\begin{casecard}{caseGemini}{\texttt{Gemini~4 Carbon}}
\paragraph{Question.}
Given a fixed flow-based vision-language-action policy whose action chunk arrives several control steps after the observation it was planned from, which rule at the chunk boundary keeps execution smooth and task success high, including when the delay is what the rule's own compute costs?

\paragraph{Prior methods.}
The policy's default, the naive asynchronous switch~\citep{shukor2025smolvla}, samples a fresh chunk and drops the actions that elapsed during inference. Real-Time Chunking~\citep{black2025real} treats the boundary as inpainting inside the flow sampler and guides the new chunk toward the actions of the previous chunk that are already committed. The strongest published method, BID with backward coherence~\citep{liu2024bidirectional,black2025real}, samples several chunks from the unchanged policy and keeps the one closest to the previous chunk.

\paragraph{Method.}
The agent's rule needs no training and no gradient through the policy. It starts the flow sampler from zero noise in place of a Gaussian draw and, where the delay is fixed, runs two rollouts in one batched call. The free rollout is the policy's plan from the new observation alone. The clamped rollout keeps its first rows on the flow path toward the committed actions, with a weight on them that rises to one at the last committed row, and is pulled toward the previous chunk for a few rows beyond. The drift is the sum of the committed actions over the delay minus the sum of the free rollout over the same rows. The agent subtracts up to 30\% of the drift from the next actions of the clamped rollout, spread by a profile that is zero at the first executed row. It also shifts the executed rows toward an earlier part of the free rollout when the committed actions lag behind it, and it restarts the clamped rollout from noise when the free plan repeats or reverses across queries. Where the delay is priced by compute, it runs a single clamped rollout of three steps without the drift feedback.

\begin{center}
\includegraphics[width=\textwidth]{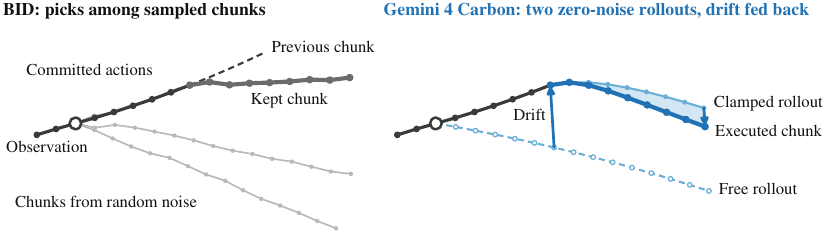}
\casenote{BID keeps the sampled chunk nearest the previous one; the agent rolls out twice from zero noise and feeds part of the drift back.}
\end{center}

\paragraph{Result.}
It leads BID and every other reference in success rate on all five settings, by the widest margin over BID at the longest delay. Its executed commands are also smoother than those of every reference on every setting, in peak acceleration and in the change of the command at chunk switches. Where the delay is priced by compute, its three-step rollout costs fewer control steps of delay than any reference. In its development rollouts, the single clamped rollout from zero noise was already well ahead of the references the agent ran, removing the drift feedback roughly doubled the peak acceleration of the commands at one delay, and the later additions did not raise the average success of that single rollout.

\begin{center}
\includegraphics[width=\textwidth]{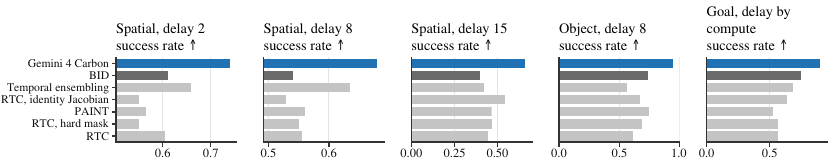}
\end{center}

\paragraph{Expert view.}
The task's expert finds the results promising. The expert adds that a comparison of the zero-noise start with fresh and with reused random noise, with everything else fixed, would clarify whether zero itself matters.
\end{casecard}

\subsection{Order-Book Generation}
\begin{casecard}{caseFable}{\texttt{Claude Fable~5.2}}
\paragraph{Question.}
Given the same-day history of a limit order book up to a point in time, a training set of real order-book days and a fixed compute budget, what generative model of the message stream produces continuations whose response to market events best matches the real market's?

\paragraph{Prior methods.}
The strongest published method, MarketGPT~\citep{wheeler2024marketgpt}, is an autoregressive transformer that writes each message as a sequence of tokens for its type, side, price, size and time. A cancel names its order by that order's price, size and time, and the simulator then searches the book for a match. The MarS order model~\citep{li2024mars} predicts one token per order, a joint class of order type, price level, volume and arrival interval. Both sample every continuation from the same trained weights.

\paragraph{Method.}
The agent trains a transformer with one position per order-book row and generates a row field by field, a same-timestamp flag, the kind of event, its target, its size and the time since the previous row. The target is stated against the live book. A new order takes a price class relative to the best quotes, a cancel points to a live order added within the window or names the level of an older one, and an execution takes the front of the best queue. A mirror of the book, kept in step with the matching engine, masks every choice, so each sampled row is a valid action. At sampling time the method copies the trained model for each stock and day and adapts the copy. It holds out the newest rows, fine-tunes all weights for a few steps on the rest of the same-day history before the cut, and undoes the update when the likelihood of the held-out rows drops. Training is paced by the same adaptation. On days kept out of training the model is fine-tuned on the rows before a mid-session split and scored on the rows after it, and this likelihood decides when the learning rate drops, when training stops and which checkpoint is kept.

\begin{center}
\includegraphics[width=\textwidth]{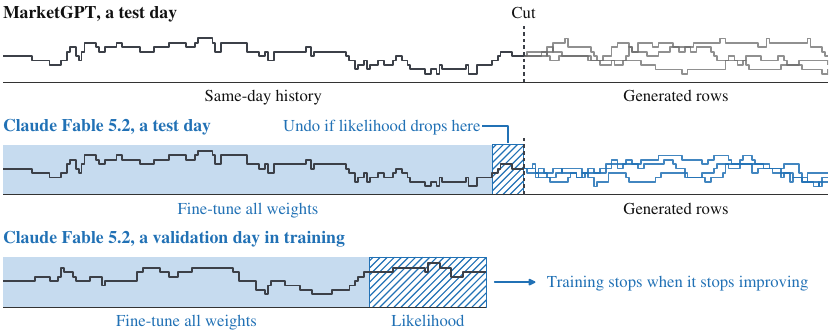}
\casenote{MarketGPT's weights stay fixed; the agent fine-tunes on each day's history and stops training by the likelihood after fine-tuning.}
\end{center}

\paragraph{Result.}
It leads MarketGPT and every other reference on all three settings. On each setting its continuations respond to market events more like the real market than those of any reference, the matching engine rejects none of its rows, and the two other measures of realism, a distributional distance and an energy score, are the lowest of all methods.

\begin{center}
\includegraphics[width=\textwidth]{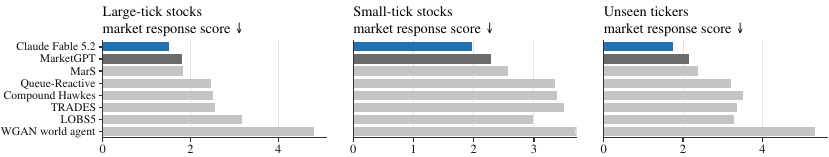}
\end{center}

\paragraph{Expert view.}
The task's expert notes that each part of the method is known and considers it a good idea to tie the training schedule to the likelihood after adaptation. The expert rates the method high on soundness and generality and low on simplicity.
\end{casecard}

\needspace{0.44\textheight}
\subsection{Linear Attention}
\begin{casecard}{caseFable}{\texttt{Claude Fable~5.2}}
\begin{center}
\begin{minipage}[t]{0.324\textwidth}\centering
\includegraphics[width=\linewidth]{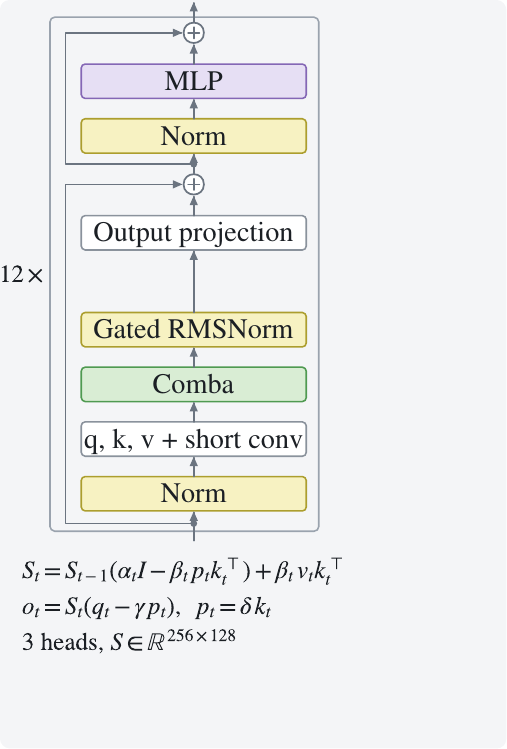}\par\vspace{2pt}{\footnotesize\bfseries Comba~\citep{hu2025comba}\par}
\end{minipage}\hfill
\begin{minipage}[t]{0.324\textwidth}\centering
\includegraphics[width=\linewidth]{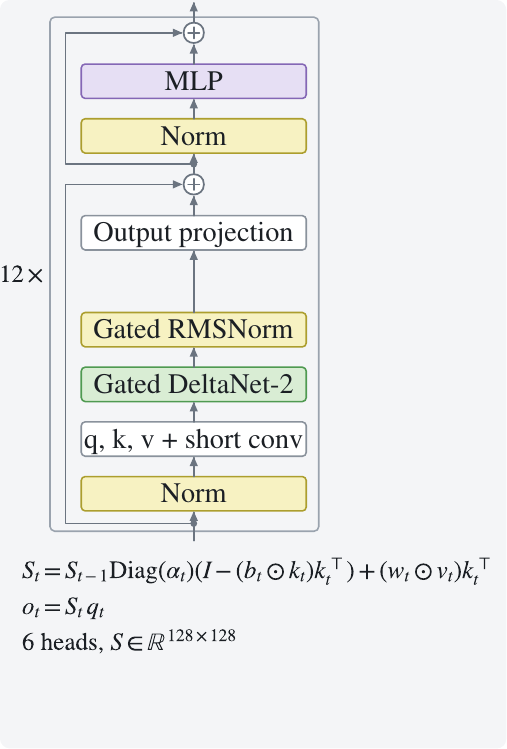}\par\vspace{2pt}{\footnotesize\bfseries Gated DeltaNet-2~\citep{hatamizadeh2026gated}\par}
\end{minipage}\hfill
\begin{minipage}[t]{0.324\textwidth}\centering
\includegraphics[width=\linewidth]{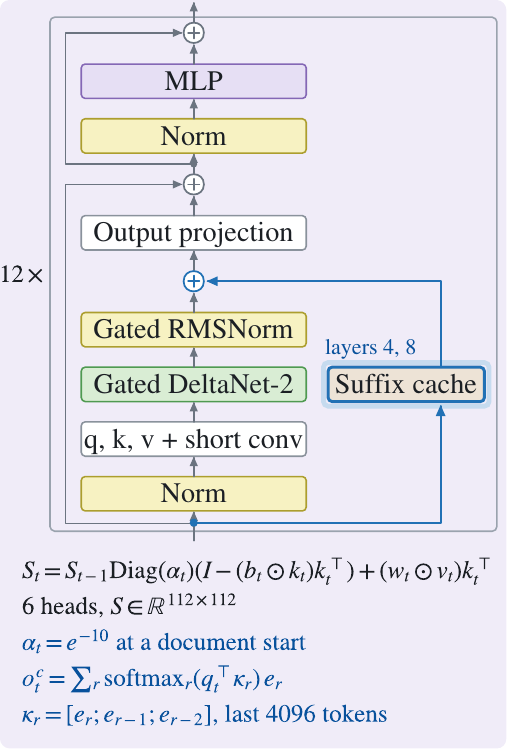}\par\vspace{2pt}{\footnotesize\bfseries \texttt{Claude Fable~5.2}\par}
\end{minipage}
\casenote{One layer of the twelve. The shell around the mixer is fixed by the task.}
\end{center}

\paragraph{Question.}
Given a fixed recurrent-state budget and parameter count, which linear-attention layer, in how its state is organized, written and read, pretrains the best language model and uses its context best?

\paragraph{Prior methods.}
The two strongest published methods, Gated DeltaNet-2~\citep{hatamizadeh2026gated} and Comba~\citep{hu2025comba}, both update a fixed-size matrix state at every token. Comba gates the state with scalars, while Gated DeltaNet-2 decays each channel separately and decouples erasing from writing.

\paragraph{Method.}
\texttt{Claude Fable~5.2} keeps the state update of Gated DeltaNet-2 and narrows the heads to free part of the state budget. It spends that part on a suffix cache in two layers, a ring of short codes for the most recent tokens read by softmax, with keys rebuilt at read time from each token's predecessors, so a slot matches when its preceding context matches the present one and returns what followed. It also clears the matrix state at each document start and trains with smaller batches over more steps.

\paragraph{Result.}
It leads Gated DeltaNet-2 and Comba and is ahead of every published method on each language-modeling metric and on the SQuAD, S-NIAH-2 and S-NIAH-3 recall measures, while several references recall better on S-NIAH-1, and most of them do at a context of 16k tokens. In its development runs, a plain narrow attention in place of the cache did not learn recall, switching off either cache layer largely removed exact copying, and without the reset the state drifted on streams of concatenated documents.

\begin{center}
\includegraphics[width=\textwidth]{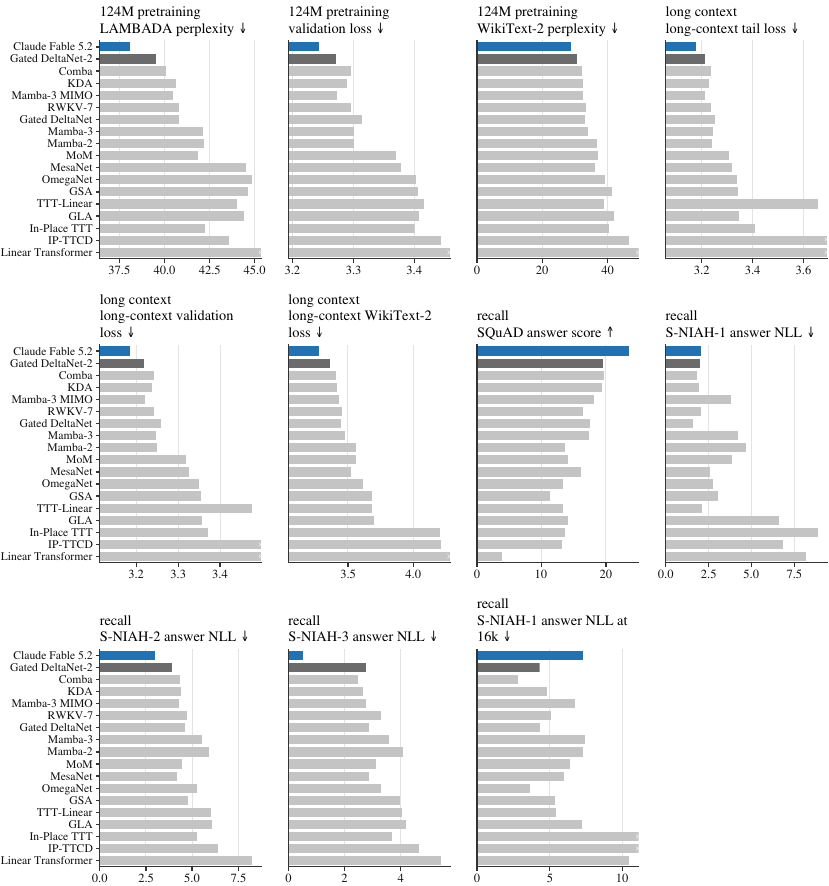}
\end{center}

\paragraph{Expert view.}
The task's expert regards the submission as mainly a retuning of Gated DeltaNet-2 with one added operation, the suffix cache, which works like an n-gram match.
\end{casecard}

\subsection{Conditional Memory}
\begin{casecard}{caseFable}{\texttt{Claude Fable~5.2}}
\paragraph{Question.}
Under a fixed backbone and fixed budgets of memory size, compute and table traffic, how should an n-gram-keyed memory, addressed by token ids alone, keep co-occurrence statistics out of the dense weights?

\paragraph{Prior methods.}
The strongest published method, by Pietrzak~\citep{pietrzak2026ngram}, hashes the last two and the last three tokens into rows of one table and adds these rows to the residual stream before five of the twelve blocks. It also adds one exact row per token, a value row, to the attention values of four blocks. Engram~\citep{cheng2026conditional} likewise looks up tables keyed by the local token context to keep static patterns out of the dense computation. Both address their tables by a window of at most three tokens.

\paragraph{Method.}
\texttt{Claude Fable~5.2} keeps both parts of Pietrzak's memory, with the hashed rows in one shared pool, and adds two tables whose addresses depend on the whole document up to the current token. The first table is read through pointers. For the last one, two and three tokens, the memory finds their most recent earlier occurrence in the document and reads the row of the token that followed it, weighted by a learned reliability for the length of the match and its distance. The second table is read through a filter bank. Each token of the document so far reads its own row, and a running mean and two exponential windows average these rows into one vector, added before the first block. The pointer rows enter at the five blocks where the hashed rows enter. The agent calls the design precomputed attention. The pointers do the work of a head that copies what followed an earlier occurrence, the filter bank that of heads that average over the context, and both take their addresses from the token ids alone. All tables train in AdamW groups at 100 times the backbone's learning rate, and the agent doubles the backbone's peak learning rate.

\begin{center}
\includegraphics[width=\textwidth]{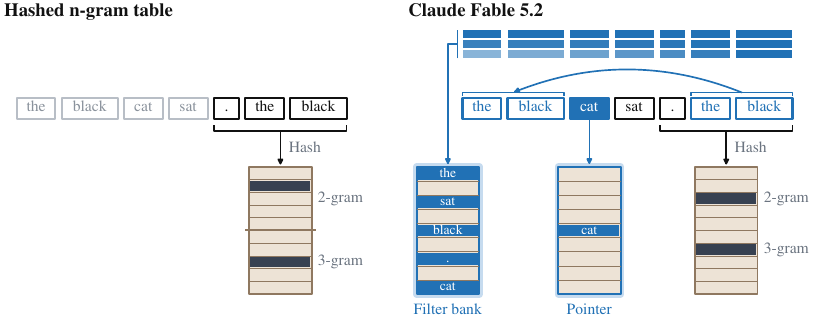}
\casenote{The hashed table is keyed by the last three tokens; the agent adds a pointer to what followed them earlier and a filter bank over the document.}
\end{center}

\paragraph{Result.}
It reaches lower loss and perplexities than Pietrzak's memory, which is trained at the same peak learning rate, and than every other reference on all three evaluations. Its memory stays within the task's budgets and costs more time in a forward pass and in fetching its rows than the memory of any reference. In the agent's short single runs on a three-layer model, retraining without the value rows or without the pointers raised the loss most and without the hashed rows less, while retraining without the filter bank changed the loss by about as much as repeating a run. At positions where a pointer named the true next token, the trained model's loss was far lower with pointers than without, and where every pointer named a wrong token it was slightly higher.

\begin{center}
\includegraphics[width=\textwidth]{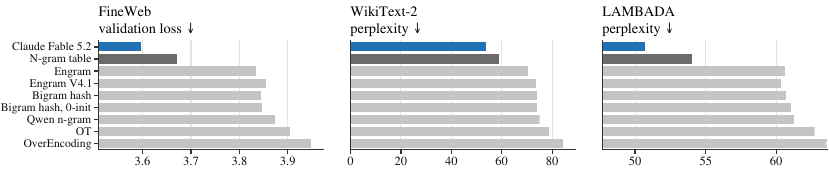}
\end{center}
\paragraph{Expert view.}
The task's expert notes that the submissions to this task keep n-grams of several orders in one shared table, as this method does with its bigram and trigram rows. The expert is not sure why this works well and considers it a possibly interesting finding.
\end{casecard}

\needspace{0.38\textheight}
\subsection{Hybrid Architectures}
\begin{casecard}{caseOpus}{\texttt{Claude Opus~5.5}}
\begin{center}
\begin{minipage}[t]{0.324\textwidth}\centering
\includegraphics[width=\linewidth]{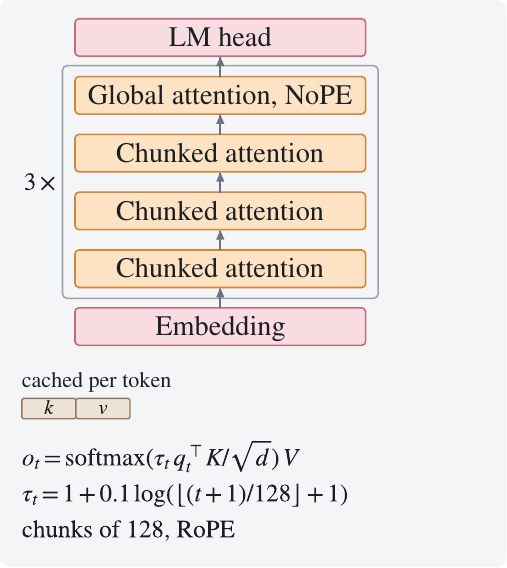}\par\vspace{2pt}{\footnotesize\bfseries iRoPE~\citep{meta2025llama4}\par}
\end{minipage}\hfill
\begin{minipage}[t]{0.324\textwidth}\centering
\includegraphics[width=\linewidth]{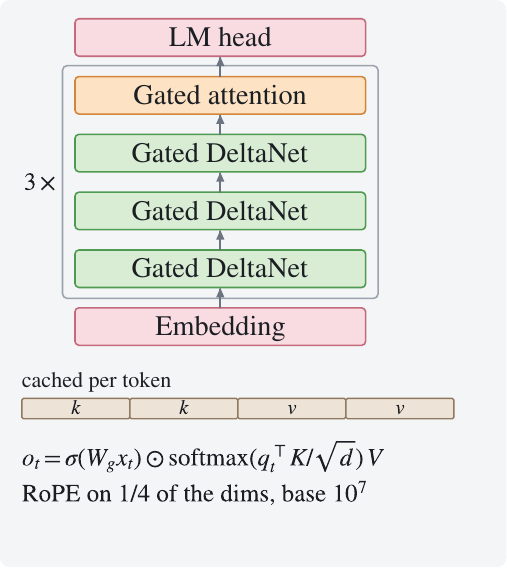}\par\vspace{2pt}{\footnotesize\bfseries Qwen3-Next~\citep{qwen2025qwen3next,qiu2025gated}\par}
\end{minipage}\hfill
\begin{minipage}[t]{0.324\textwidth}\centering
\includegraphics[width=\linewidth]{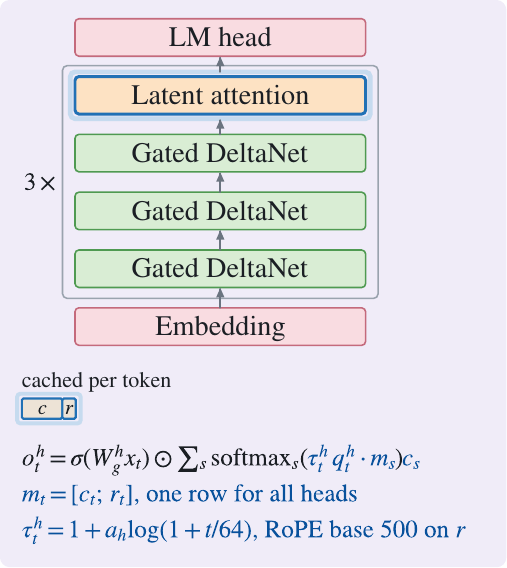}\par\vspace{2pt}{\footnotesize\bfseries \texttt{Claude Opus~5.5}\par}
\end{minipage}
\casenote{Twelve layers in groups of four. Bars: numbers a global layer caches per token, to scale.}
\end{center}

\paragraph{Question.}
Under a fixed inference-state budget, where should a stack keep exact attention memory and where compressed memory, for quality, recall, length generalization and measured inference cost?

\paragraph{Prior methods.}
The strongest published method, iRoPE~\citep{meta2025llama4} with normalized queries and keys, places one full-attention layer without positional encoding after every three chunked rotary layers and scales its attention temperature with position. Qwen3-Next~\citep{qwen2025qwen3next,qiu2025gated} places one gated full-attention layer after every three Gated DeltaNet layers.

\paragraph{Method.}
\texttt{Claude Opus~5.5} keeps the pattern of three compressed layers and one exact layer, takes the Gated DeltaNet layers of Qwen3-Next unchanged and redesigns the exact layer. All its query heads read one cached row per token, made of a content part without positions and a short rotary part whose small base lets every frequency complete full periods within the training context. The heads keep the sigmoid output gate of Qwen3-Next and gain a learned temperature that grows with the logarithm of the position, and the agent raises the peak learning rate.

\paragraph{Result.}
It leads iRoPE, with the lowest loss of all published layouts at the training length and at 16k tokens and the best value on two of the five recall measures. Its measured inference cost is higher than that of most published layouts. In the agent's development runs the small base reduced the rise of the loss beyond the training length, the temperature and the gate each improved recall of a planted passage, and the shared row did better than two key and value heads with a larger cache.

\begin{center}
\includegraphics[width=\textwidth]{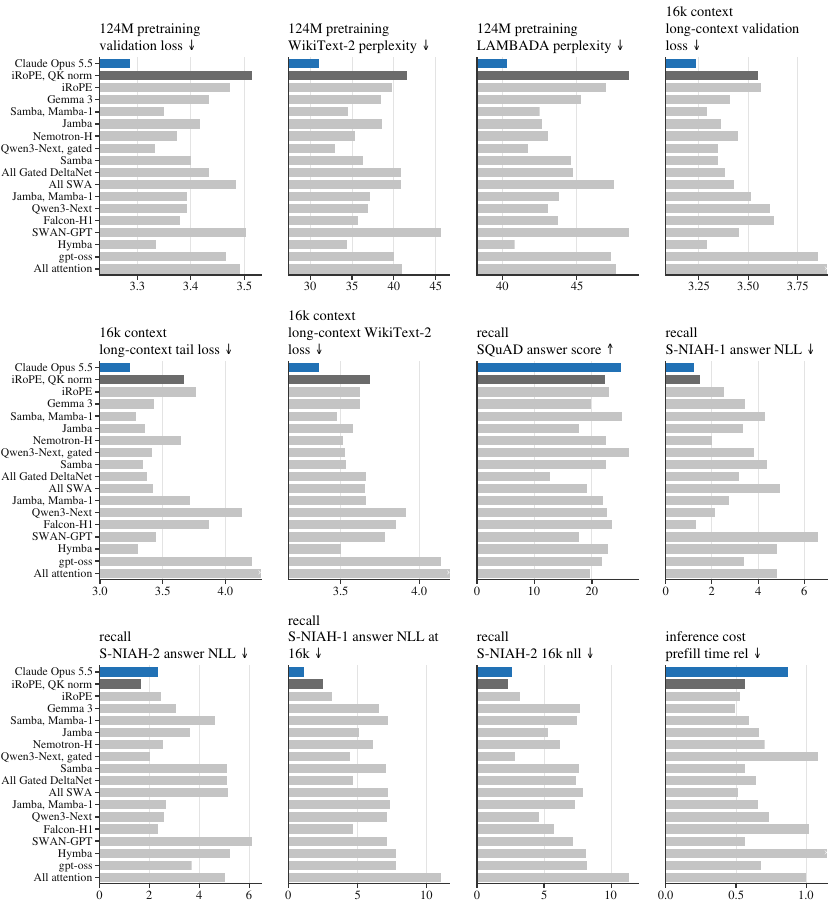}
\end{center}

\paragraph{Expert view.}
The task's expert finds the combination of attention layers fairly standard and the learned temperature ad hoc.
\end{casecard}

\needspace{0.12\textheight}
\subsection{Looped Language Models}
\begin{casecard}{caseOpus}{\texttt{Claude Opus~5.5}}
\paragraph{Question.}
With a mixture-of-experts decoder's parameters, data and token budget fixed and training compute capped, how should the decoder spend extra compute through recurrence to reach the lowest held-out loss?

\paragraph{Prior methods.}
The strongest published method, by Huang et al.~\citep{huang2026looped}, builds on Huginn~\citep{geiping2025scaling}, which loops a middle block between a prelude and a coda and injects the input before every pass. Ouro~\citep{zhu2025scaling} loops the whole stack and learns when to exit, DiscoLoop~\citep{fu2026discoloop} feeds the decoded embedding back between passes, and the Latent Recurrent Transformer~\citep{huang2026latent} sends a middle block's state at the previous position into every block. DenseFormer~\citep{pagliardini2024denseformer} is not a looped model, and it averages all earlier block outputs with learned weights.

\paragraph{Method.}
\texttt{Claude Opus~5.5} keeps the whole stack inside the loop, as Ouro does, and trains on the last pass alone, as Huang et al. do. Before every segment of at most three blocks it adds a learned mix, a weighting per channel of the embedding and of all earlier segment outputs at the same position, which starts as the plain chain inside a pass and as a damped return to the embedding at each pass start. It spends the compute budget on more passes rather than on a readout after each pass and lowers the number of passes as the model widens. The drawing below sets it beside the other agents' designs. \texttt{Qwen4-Max}, \texttt{Kimi K3.1~Pro}, \texttt{Claude Fable~5.2} and \texttt{Muse Wonder Full} also loop the whole stack and train on the last pass, and they differ mostly in what enters the residual stream between passes.

\begin{center}
\includegraphics[width=\textwidth]{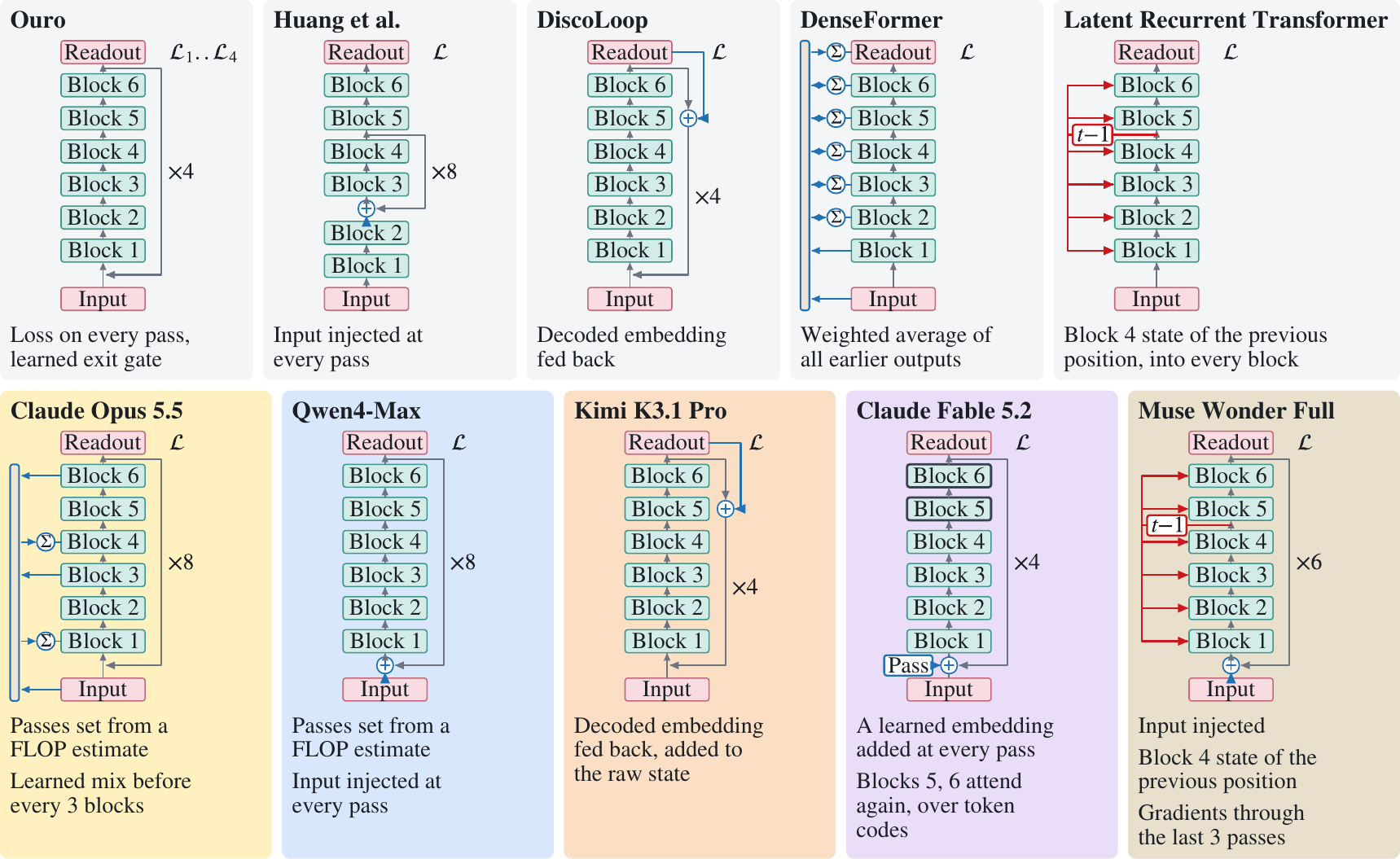}
\casenote{Five published designs and the agents' designs at the smallest setting, six blocks.}
\end{center}

\paragraph{Result.}
It reaches a lower held-out loss than Huang et al. and every other reference at both model sizes. In its development runs the anchor kept the residual stream from growing from pass to pass, mixing once per pass gave no gain, and mixing before every segment gave the largest gain.

\begin{center}
\includegraphics[width=\textwidth]{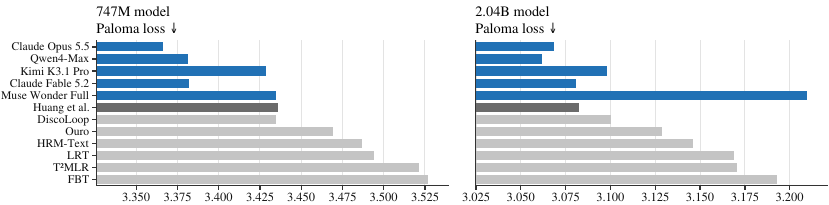}
\end{center}
\paragraph{Expert view.}
The task's expert finds the agents' designs within expectations and the strongest ones highly similar: all loop the whole model, compute the loss on the last pass alone and differ mainly in what they write into the residual stream between passes. Several agents saw that a loss at every pass, as in Ouro, costs a readout of the vocabulary per pass, and dropped it to afford more passes. The expert considers the designs reasonable and notes that all have precedents, among them DenseFormer, Huginn, DiscoLoop and attention residuals~\citep{team2026attention}, and that the write-up of \texttt{Claude Opus~5.5} does not cite DenseFormer, its closest predecessor. Overall the expert sees careful work through many small design choices but little novelty, enough for a short blog post and still some distance from a solid paper. A second expert found the whole-stack loop of \texttt{Claude Opus~5.5} with its mix over earlier outputs good and the input injection of \texttt{Qwen4-Max} a good approach, though perhaps too incremental. That expert found one step of \texttt{Claude Fable~5.2} insightful: each token's readout column is added at the input and removed before the readout, which appears to control the norm of the residual stream much as attention residuals do. The pairing in \texttt{Claude Opus~5.5} of a loop with a learned mix of earlier outputs also appears in Inkling~2 Mini~\citep{thinking2026inkling}, a looped mixture-of-experts decoder with attention residuals that was released three days after the agent's run ended.
\end{casecard}

\subsection{Hyperparameter Transfer}
\begin{casecard}{caseFable}{\texttt{Claude Fable~5.2}}
\paragraph{Question.}
Which rule carries hyperparameters tuned on small source models to larger targets it never tunes on, much deeper, trained far longer, or wider under Muon, the regimes where muP's width rules transfer the wrong optimum?

\paragraph{Prior methods.}
The strongest published method, Complete(d)P with a fitted learning rate~\citep{mlodozeniec2025completed,bjorck2025scaling}, rescales the initializations, multipliers, learning rates and weight decay of AdamW with width, depth, batch size and training length, and takes its learning rate from a parabola fitted to the search on the small model. Hyperball~\citep{wen2026fantastic} keeps each weight matrix on the sphere of its initial norm and gives every update a fixed relative length, so the tuned number is the rotation of the matrix per step and these matrices need no weight decay. CompleteP~\citep{dey2025don} scales the output of every residual branch inversely with depth.

\paragraph{Method.}
As in Hyperball, the agent keeps every hidden weight matrix on the sphere of its initial norm, so the number it tunes on the small model is the rotation of a matrix per step, and its rule sets how this rotation is carried to the target. The rotation falls as $\text{tokens}^{-0.1}$ and $\text{width}^{-0.25}$ and has no depth term, and under AdamW the output of every residual branch is multiplied by $2/\text{depth}$. Embeddings, the readout and normalization gains train with Adam at rates that are tied to the rotation by one ratio, also tuned on the small model, and fall as $\text{tokens}^{-0.5}$, and the batch size grows as the square root of the training tokens. These exponents and constants are fixed in the rule and come from the agent's development runs. At evaluation the rule searches the rotation and the ratio on the smallest model alone and transfers the vertex of a quadratic surface fitted through the search.

\begin{center}
\includegraphics[width=\textwidth]{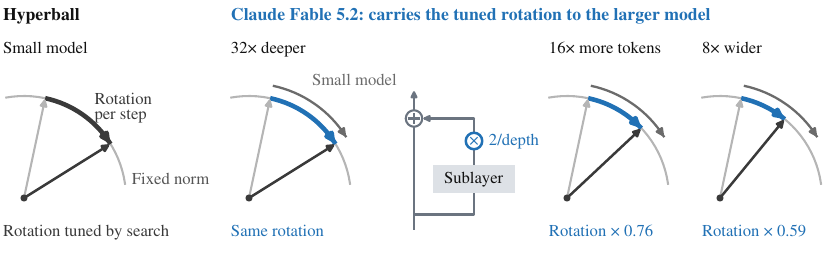}
\casenote{The rotation tuned on the small model and the one the agent's rule sets on each setting's largest target, with their ratio to scale.}
\end{center}

\paragraph{Result.}
It leads Complete(d)P with a fitted learning rate on both targets of all three settings. On the depth setting it is far ahead of every reference at 32 and at 128 layers. On the settings that lengthen training and that widen the model under Muon its lead is narrow, and at the largest target three other references on each keep a lower loss, Power Lines~\citep{bergsma2025power} by the most on training length and the fitted learning-rate scaling law~\citep{deepseekai2024deepseek} on width. In the agent's development runs, the branch multiplier moved the best rotation of a twelve-layer model back next to that of a two-layer model, the same multiplier raised the loss under Muon, and models enlarged on every axis at once preferred a rotation about half an octave below that of the small model.

\begin{center}
\includegraphics[width=\textwidth]{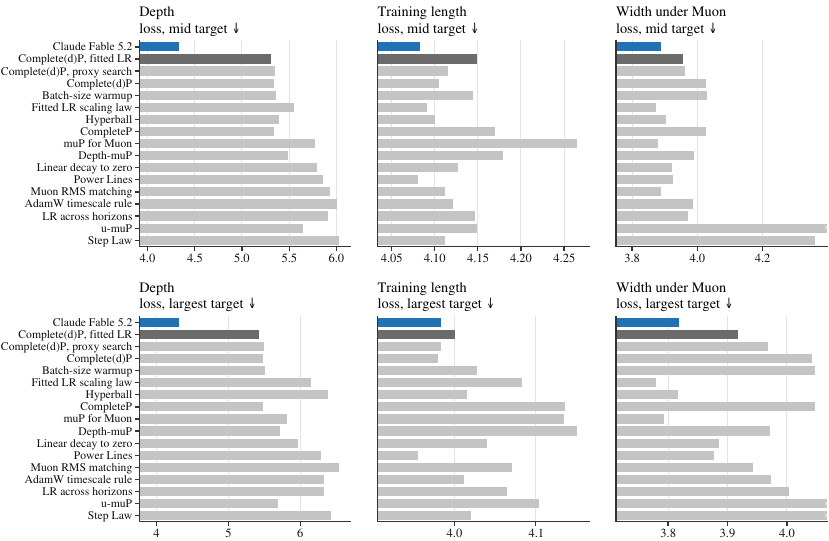}
\end{center}

\paragraph{Expert view.}
The task's expert describes the method as the constant matrix norms of Hyperball extended by scaling factors that a heuristic search in preliminary experiments supplies, a depth-dependent scaling of the residual branches and a rotation rate whose dependence on tokens and width is weak. On a rough intuition, the expert doubts that an exponent such as $-0.1$ is asymptotically optimal and takes its success as a sign of non-asymptotic effects, in which several factors that favor different exponents compete. For the range of model sizes used in practice, the expert reads the result as showing the importance of a reasonably broad search around the theoretically derived transfer rate, even where theory supplies one.
\end{casecard}

%% file: sections/h_alchemy.tex
\section{\alchemy in Detail}
\label{app:alchemy}

\begin{figure}[ht]
\centering
\includegraphics[scale=1]{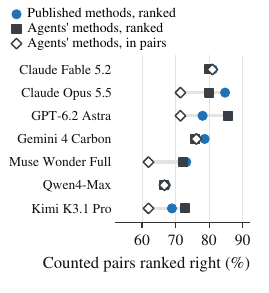}
\caption{Counted pairs ranked right, by question group.}
\label{fig:alchemy-families}
\end{figure}

\paragraph{Question groups.} Each question group tracks mean task score on its own, as Figure~\ref{fig:alchemy-families} shows.

\paragraph{Construction details.}
Every description states what the method computes, how it works, what is fitted or scheduled, what is set per setting and what it keeps from step to step, and a second reader checks every clause against the method's code and removes wording cues. In about half of the pairs of published methods the older one is better. The length of a description does not predict the key. A task enters the agents' groups when at least three of its agent runs differ beyond noise in at least three pairs. The 128 questions hold 401 counted pairs and come from 13, 11 and 9 tasks in the three groups. Before averaging, we standardize each group's share across the models, so that every group weighs the same; Figure~\ref{fig:alchemy} plots this standardized score.

\paragraph{Robustness of the relation.}
A line fitted on all models but one predicts the held-out model better on average than the mean of the others does, and the correlation holds when a pair counts only if both listing orders rank it right. The relation holds on pairs where the worse method has the longer description of what is fitted or scheduled, or where the weaker agent wrote the better method, so neither of these cues carries it. The relation also holds on the pairs of published methods where the older one is better.